\documentclass[11pt]{article}
\usepackage[margin=1in]{geometry}
\usepackage[T1]{fontenc}
\usepackage{lmodern}
\usepackage{amsmath,amssymb}
\usepackage{booktabs,makecell}
\usepackage{graphicx}
\usepackage{float}
\usepackage[section]{placeins}
\usepackage{needspace}
\usepackage{xcolor}
\usepackage{tikz}
\usetikzlibrary{arrows.meta,positioning,calc,fit}
\usepackage[numbers]{natbib}
\usepackage{caption}
\usepackage[hidelinks]{hyperref}
\usepackage{cleveref}

\graphicspath{{figures/}}
\newcommand{\genfig}[2][\linewidth]{\includegraphics[width=#1]{#2}}

\title{Many Sites, Rich Gates: Scaling LLMs with Per-Layer N-gram Embeddings}
\author{David Tarjan\thanks{Contact: \texttt{dtarjan@nvidia.com}} \\ NVIDIA}
\date{}

\begin{document}
\maketitle

\begin{abstract}
The number of parameters an LLM can hold is limited by the memory capacity of the accelerators it runs on. Structures that allow parameters to be off-loaded from accelerator memory are thus valuable and have been extensively studied~\cite{lample2019pkm,he2024peer,huang2024ultramem,huang2025ultramemv2,berges2025memory}.
Among these, the work on adding embeddings to modern LLM architectures~\cite{cheng2026engram,yang2026jtok,sadhukhan2026stem,liu2026longcat} has reached production models.
Here we introduce N-gram PLE, a per-layer embedding that indexes its tables by local n-grams and reads them through per-layer, context-dependent gates. We show that it is more scalable than prior solutions,
raising the 11-task downstream average by 5.4 points over a dense 1B-parameter base model vs.\ only 0.7 points for an equally sized Engram module. On a 1B MoE model with 4B of tables, N-gram PLE raises the average by 3.5 points vs.\ 1.3 for Engram with the same table size.
Controlled ablations show that three choices matter: reading the tables at many layers, gating them channel by channel with the hidden state, and keying them by n-grams.
A prototype serving implementation suggests the tables can live on SSD: the table lookups overlap with the first layers of the forward pass and use only a small fraction of SSD bandwidth.

\end{abstract}

\section{Introduction}
\label{sec:intro}

\begin{figure}[t]
\centering
\genfig[0.9\linewidth]{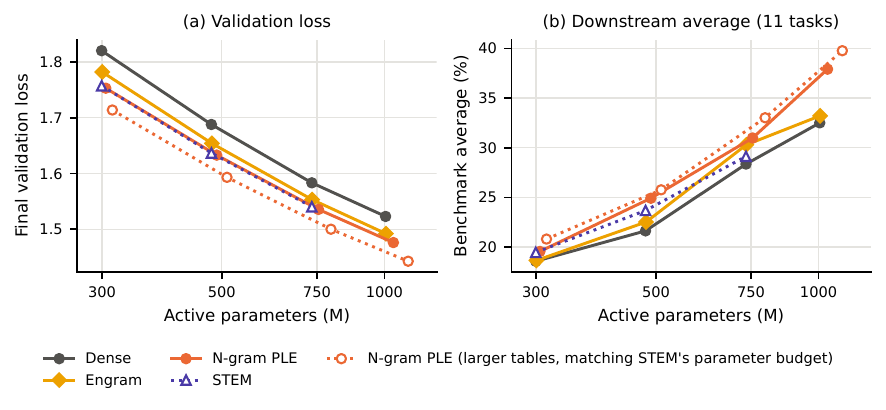}
\caption{(a) Final validation loss and (b) average over 11 downstream tasks vs.\ active parameters, for dense models, Engram and N-gram PLE. Engram and N-gram PLE have the same total parameters at each size (0.6B at 299M to 2.0B at 1B). Dotted: STEM (1.5B at 299M to 4.1B at 733M) and N-gram PLE with larger tables (1.5B at 299M to 5.1B at 1B). All methods are compared in \cref{tab:main_val_loss,tab:main_bench_avg}.}
\label{fig:headline}
\end{figure}
\begin{figure}[t]
\centering
\genfig[0.75\linewidth]{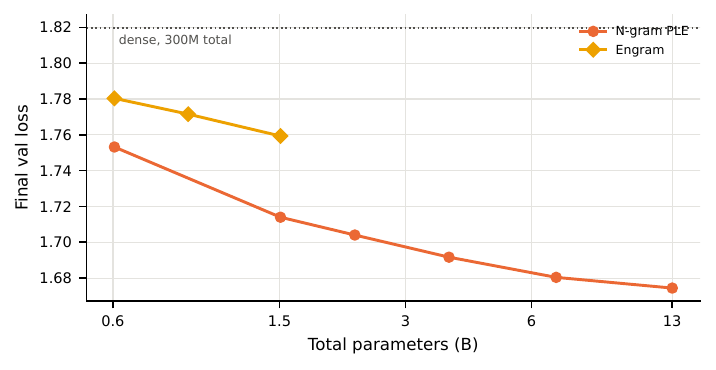}
\caption{Final validation loss vs.\ total parameters on the 299M backbone as the tables grow. Engram uses its published configuration. All methods are compared in \cref{fig:scaling299}.}
\label{fig:scaling299-headline}
\end{figure}
Large language models scale by adding parameters, but every parameter that is used on every token costs compute and fast memory.
Mixture-of-Experts (MoE) layers relax the first constraint: each token activates only a few experts~\cite{shazeer2017moe,fedus2022switch,dai2024deepseekmoe}.
They do not relax the second. Which experts a token needs is only known once its hidden state has been computed, so all expert weights must stay in fast memory.
A second form of sparsity avoids this. 
Embedding tables indexed by token ids can be accessed early, and each token reads only a few of their rows.
The amount of data read from such token-indexed tables per forward pass is orders of magnitude smaller (KBs vs.\ MBs) than even for the most fine-grained MoE configuration.
These parameters can therefore live in host memory or on an SSD and be fetched ahead of time.
Such token-indexed embedding tables have recently moved from research~\cite{huang2025overtokenized,gemma3n,sadhukhan2026stem,cheng2026engram,yang2026jtok,liu2026longcat,ding2026meki,chen2026xgram} 
into frontier production models~\cite{deepseek2026v41flash,longcat2026v2,qwen2026qwen38next,gemma2026gemma4}.

Existing designs differ mainly in \emph{where} this memory enters the network and \emph{how} the network reads it.
\begin{itemize}
\item Input-layer designs average n-gram embeddings into the token embedding~\cite{huang2025overtokenized,liu2026longcat}.
\item Engram reads hashed bigram and trigram memories at one or two layers, through a scalar gate~\cite{cheng2026engram}.
\item Production models follow these one- or two-site templates~\cite{deepseek2026v41flash,longcat2026v2,qwen2026qwen38next}. One of them reports that a single site is sufficient~\cite{qwen2026qwen38next}.
\end{itemize}
In parallel, per-layer embeddings (PLE) in Gemma~3n give every layer its own table, read through a small gated projection~\cite{gemma3n}. Those tables are keyed only by the current token.

In this paper we ask how token- and n-gram-indexed memory should be read, and answer with \emph{N-gram per-layer embeddings} (N-gram PLE).
\begin{itemize}
\item \textbf{Read-out:} as in PLE, every layer receives its own slice of the tables, gated channel by channel by the layer's hidden state.
\item \textbf{Keys:} we key the tables by hashed bigrams and trigrams in addition to an exact unigram slot.
\item \textbf{Storage:} all layers share one hash, so the rows that a key needs from one table, for all layers, form a single contiguous record. These records can be prefetched from host memory or SSD with parallel reads as soon as the current token is known.
\end{itemize} 

At equal total parameters, N-gram PLE reaches a lower validation loss than prior embeddings at every model size we trained (\cref{fig:headline}).

Through controlled ablations we find that three ingredients matter for the improvements in validation loss.

\paragraph{Reading the tables at many layers matters.}
Collapsing the same tables onto one layer keeps only about two-thirds of the gain over a dense model. Two layers keep 86\%, and sites at every second layer recover essentially all of it (\cref{sec:abl-sites}).

\paragraph{Context-dependent gating matters.}
Removing the hidden-state gate from the read-out costs about a quarter of the gain. Replacing it with Engram's single scalar gate recovers only a small part of that loss (\cref{sec:abl-form}).
The same n-gram tables can also be placed in the feed-forward up-projection, as in LongCat's per-layer variant. In our experiments that placement is less parameter-efficient (\cref{sec:abl-site}). Its entries are also as wide as the feed-forward layer, so every lookup moves more bytes. Because lookup bandwidth limits serving from host memory or SSD, we use PLE's organization, with narrower entries at every layer.

\paragraph{N-gram keys matter.}
At the same table size, keying per-layer tables by n-grams instead of single tokens lowers loss at every scale we trained, from 299M to 1B parameters (\cref{sec:results,sec:abl-keys}).
N-gram keys also let the tables grow by rows, at fixed active parameters and fixed bytes read per token, where token-keyed tables can only grow wider (\cref{sec:abl-keys}).

\paragraph{Results.}
\begin{itemize}
\item \textbf{Dense backbones (299M--1B):} at matched table parameters, N-gram PLE has lower validation loss than PLE, Engram and STEM at every scale. At 1B its downstream average is 5.4 points above the dense model, against 0.7 for Engram (\cref{sec:dense-results}).
\item \textbf{Table size:} at 299M, N-gram PLE keeps improving as its tables grow from 0.6B to 13B total parameters, while Engram at 1.51B is still behind N-gram PLE at 605M (\cref{fig:scaling299-headline}). We achieve a good fit with a single scaling law for both dense and MoE backbones (\cref{sec:scaling-law}).
\item \textbf{MoE:} on a 1B MoE, 4B of n-gram tables added on top of all experts lower loss by 0.053, against 0.033 for Engram, with no extra accelerator memory, and raise the downstream average by 3.5 points, against 1.3. At fixed total parameters, moving a quarter of the routed-expert parameters into N-gram PLE tables lowers loss by 0.004 below the all-expert model at equal training compute and raises the downstream average by 1.2 points (\cref{fig:moe_scale}). Engram trails N-gram PLE at every allocation (\cref{sec:abl-moe}).
\item \textbf{Serving:} on an H100 with NVMe storage, serving a 108B-parameter table for a 27B model from SSD costs 3\% prefill throughput and 1.3\,ms per decode step. 
The lookup is hidden behind the first two layers, so the cost is the GPU compute of the read-outs. 
On a Windows PC the same table needs only about 70\,MB/s of SSD bandwidth, about 2\% of what a consumer PCIe Gen3 drive delivers (\cref{sec:inference}).
\end{itemize}

{}
\section{N-gram Per-Layer Embeddings}
\label{sec:method}
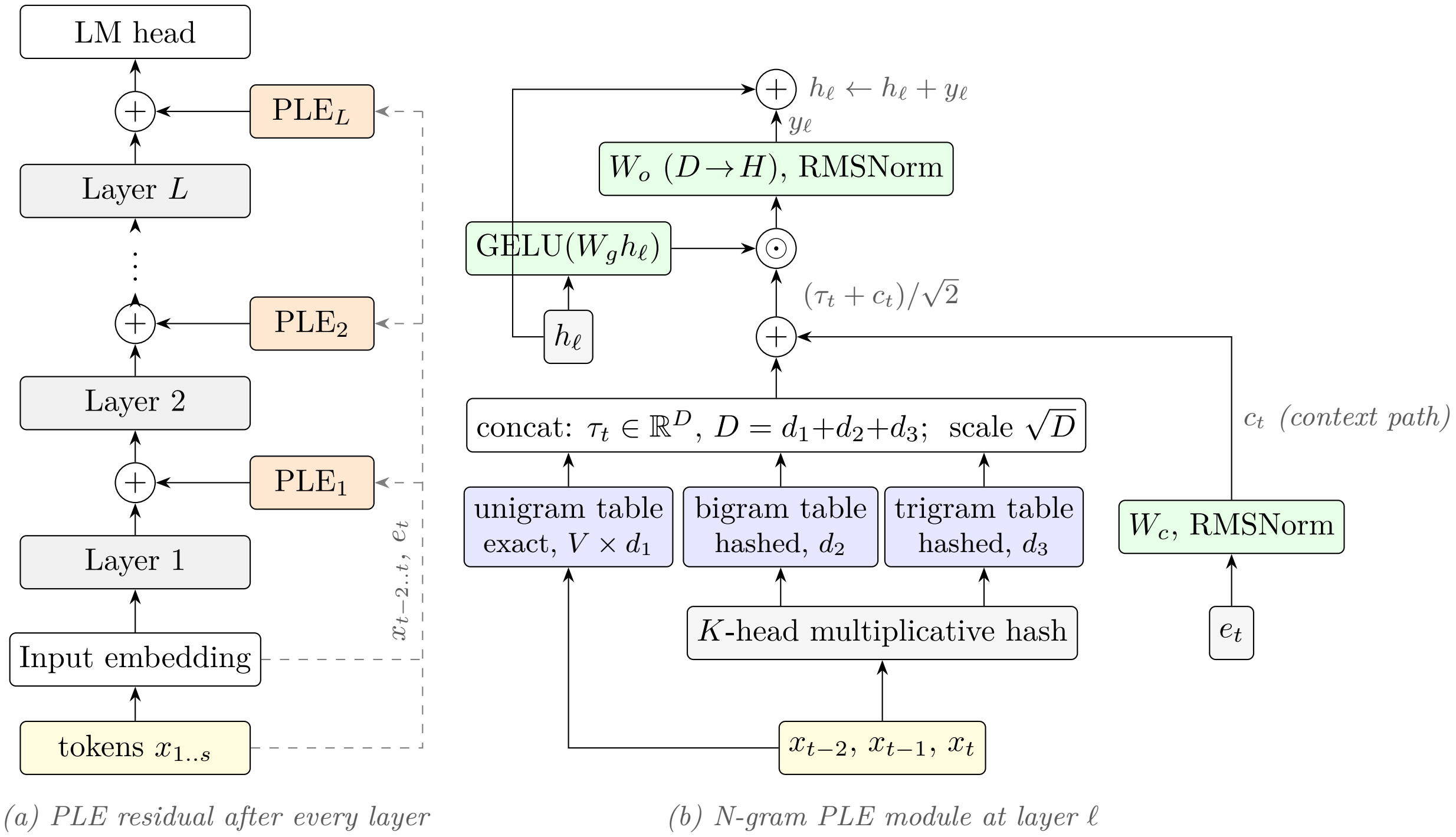
\begin{figure*}[t]
\centering
\resizebox{\linewidth}{!}{%
\begin{tikzpicture}[
  font=\small,
  >=Stealth,
  blk/.style={draw, rounded corners=2pt, minimum height=6mm, inner sep=3pt, align=center},
  layer/.style={blk, fill=gray!12, minimum width=26mm},
  ple/.style={blk, fill=orange!18, minimum width=14mm},
  tab/.style={blk, fill=blue!10, minimum width=22mm},
  op/.style={draw, circle, inner sep=0.5pt, minimum size=4.5mm},
  lin/.style={blk, fill=green!10},
  lab/.style={font=\footnotesize\itshape, text=gray!70!black},
]
\node[blk, fill=yellow!15, minimum width=26mm] (ids) at (0,-1.0) {tokens $x_{1..s}$};
\node[blk, minimum width=26mm] (emb) at (0,0) {Input embedding};
\node[layer] (l1) at (0,1.1) {Layer $1$};
\node[op] (a1) at (0,2.0) {$+$};
\node[ple] (p1) at (2.0,2.0) {PLE$_1$};
\node[layer] (l2) at (0,2.9) {Layer $2$};
\node[op] (a2) at (0,3.8) {$+$};
\node[ple] (p2) at (2.0,3.8) {PLE$_2$};
\node (dots) at (0,4.55) {$\vdots$};
\node[layer] (lL) at (0,5.3) {Layer $L$};
\node[op] (aL) at (0,6.2) {$+$};
\node[ple] (pL) at (2.0,6.2) {PLE$_L$};
\node[blk, minimum width=26mm] (head) at (0,7.1) {LM head};
\draw[->] (ids) -- (emb);
\draw[->] (emb) -- (l1);
\draw[->] (l1) -- (a1);
\draw[->] (a1) -- (l2);
\draw[->] (l2) -- (a2);
\draw[->] (a2) -- (dots);
\draw[->] (dots) -- (lL);
\draw[->] (lL) -- (aL);
\draw[->] (aL) -- (head);
\foreach \i in {1,2,L} {\draw[->] (p\i) -- (a\i);}
\draw[dashed, gray] (ids.east) -| (3.25,6.2);
\draw[dashed, gray] (emb.east) -- (3.25,0);
\foreach \i in {1,2,L} {\draw[->, dashed, gray] (3.25,0 |- p\i) -- (p\i.east);}
\node[lab, rotate=90, anchor=south] at (3.25,0.9) {$x_{t-2..t}$,\ $e_t$};
\node[lab, anchor=north] at (0.9,-1.5) {(a) PLE residual after every layer};

\begin{scope}[xshift=6.3cm]
\node[blk, fill=yellow!15] (tok) at (2.15,-1.0) {$x_{t-2},\,x_{t-1},\,x_t$};
\node[blk, fill=gray!8, minimum width=34mm] (hash) at (2.15,0.3) {$K$-head multiplicative hash};
\node[tab] (uni) at (-1.4,1.5) {unigram table\\[-1pt]{\footnotesize exact, $V\times d_1$}};
\node[tab] (bi) at (1.0,1.5) {bigram table\\[-1pt]{\footnotesize hashed, $d_2$}};
\node[tab] (tri) at (3.3,1.5) {trigram table\\[-1pt]{\footnotesize hashed, $d_3$}};
\node[blk, minimum width=70mm] (cat) at (0.95,2.65) {concat: $\tau_t\in\mathbb{R}^{D}$,\ $D=d_1{+}d_2{+}d_3$;\ \ scale $\sqrt{D}$};
\node[blk, fill=gray!8] (e) at (6.1,0.3) {$e_t$};
\node[lin] (wc) at (6.1,1.5) {$W_c$, RMSNorm};
\node[op] (sum) at (0.95,3.65) {$+$};
\node[lab, anchor=south west] at (sum.north east) {$(\tau_t + c_t)/\sqrt{2}$};
\node[blk, fill=gray!8] (h) at (-1.4,3.65) {$h_\ell$};
\node[lin] (wg) at (-1.4,4.65) {$\mathrm{GELU}(W_g h_\ell)$};
\node[op] (mul) at (0.95,4.65) {$\odot$};
\node[lin] (wo) at (0.95,5.55) {$W_o$\ ($D\!\to\!H$), RMSNorm};
\node[op] (out) at (0.95,6.45) {$+$};
\node[lab, anchor=west] at (out.east) {$h_\ell \leftarrow h_\ell + y_\ell$};
\draw[->] (tok.west) -| (uni.south);
\draw[->] (tok) -- (hash);
\draw[->] (hash.north -| bi) -- (bi);
\draw[->] (hash.north -| tri) -- (tri);
\draw[->] (uni) -- (uni |- cat.south);
\draw[->] (bi) -- (bi |- cat.south);
\draw[->] (tri) -- (tri |- cat.south);
\draw[->] (cat.north -| sum) -- (sum);
\draw[->] (e) -- (wc);
\draw[->] (wc.north) |- node[lab, pos=0.25, right] {$c_t$ (context path)} (sum.east);
\draw[->] (sum) -- (mul);
\draw[->] (h) -- (wg);
\draw[->] (h.west) -- ++(-0.35,0) |- (out.west);
\draw[->] (wg) -- (mul);
\draw[->] (mul) -- (wo);
\draw[->] (wo) -- node[lab, right] {$y_\ell$} (out);
\node[lab, anchor=north] at (2.15,-1.5) {(b) N-gram PLE module at layer $\ell$};
\end{scope}
\end{tikzpicture}}
\caption{N-gram per-layer embeddings. (a) Each layer's output is followed by a PLE residual. (b) At layer $\ell$, the exact unigram row and the hashed bigram and trigram rows of the current token are concatenated into $\tau_t$ and combined with the context path $c_t$; the result is gated channel by channel by $\mathrm{GELU}(W_g h_\ell)$, projected by $W_o$, normalized and added to the residual stream.}
\label{fig:arch}
\end{figure*}
{}
\begin{figure*}[t]
\centering
\begin{tikzpicture}[
  font=\small,
  >=Stealth,
  blk/.style={draw, rounded corners=2pt, minimum height=6mm, inner sep=3pt, align=center},
  layer/.style={blk, fill=gray!12, minimum width=26mm},
  eng/.style={blk, fill=violet!12, minimum width=14mm},
  tab/.style={blk, fill=blue!10, minimum width=22mm},
  op/.style={draw, circle, inner sep=0.5pt, minimum size=4.5mm},
  lin/.style={blk, fill=green!10},
  lab/.style={font=\footnotesize\itshape, text=gray!70!black},
]
\node[blk, fill=yellow!15, minimum width=26mm] (ids) at (0,-1.0) {tokens $x_{1..s}$};
\node[blk, minimum width=26mm] (emb) at (0,0) {Input embedding};
\node[layer] (l1) at (0,1.0) {Layer $1$};
\node[op] (a2) at (0,2.25) {$+$};
\node[eng] (e2) at (2.0,2.25) {Engram};
\node[layer] (l2) at (0,3.05) {Attention, MoE};
\node (d1) at (0,3.95) {$\vdots$};
\node[op] (a15) at (0,5.0) {$+$};
\node[eng] (e15) at (2.0,5.0) {Engram};
\node[layer] (l15) at (0,5.8) {Attention, MoE};
\node (d2) at (0,6.65) {$\vdots$};
\node[layer] (lL) at (0,7.35) {Layer $L$};
\node[blk, minimum width=26mm] (head) at (0,8.25) {LM head};
\draw[->] (ids) -- (emb);
\draw[->] (emb) -- (l1);
\draw[->] (l1) -- (a2);
\draw[->] (a2) -- (l2);
\draw[->] (l2) -- (d1);
\draw[->] (d1) -- (a15);
\draw[->] (a15) -- (l15);
\draw[->] (l15) -- (d2);
\draw[->] (d2) -- (lL);
\draw[->] (lL) -- (head);
\foreach \i/\y in {2/1.6, 15/4.35} {
  \fill (0,\y) circle (1pt);
  \draw[->] (0,\y) -| node[lab, pos=0.25, above] {$h_\ell$} (e\i.south);
  \draw[->] (e\i) -- node[lab, above] {$Y$} (a\i);
  \node[draw, dashed, gray, rounded corners=3pt, inner sep=3pt, fit={(a\i)(l\i)(e\i)(0,\y)}] (f\i) {};
  \node[lab, rotate=90, anchor=south] at (f\i.west) {Layer \i};
}
\draw[dashed, gray] (ids.east) -| (3.25,5.0);
\foreach \i in {2,15} {\draw[->, dashed, gray] (3.25,0 |- e\i) -- (e\i.east);}
\node[lab, rotate=90, anchor=south] at (3.25,0.5) {$x_{t-2..t}$};
\node[lab, anchor=north] at (0.9,-1.5) {(a) Engram at two layers};

\begin{scope}[xshift=7.0cm]
\node[blk, fill=yellow!15] (tok) at (-1.1,-1.0) {$x_{t-2},\,x_{t-1},\,x_t$};
\node[blk, fill=gray!8] (cmp) at (2.6,-1.0) {compress $\mathcal{P}\colon V\!\to\!V'$};
\node[blk, fill=gray!8, minimum width=34mm] (hash) at (1.2,0.0) {$K$-head multiplicative-XOR hash on $x'$};
\node[tab] (bi) at (-0.2,1.05) {2-gram tables\\[-1pt]{\footnotesize $E_{2,k}$, $k=1..K$}};
\node[tab] (tri) at (2.6,1.05) {3-gram tables\\[-1pt]{\footnotesize $E_{3,k}$, $k=1..K$}};
\node[blk, minimum width=56mm] (cat) at (1.2,2.15) {concat: $e_t\in\mathbb{R}^{d_\mathrm{mem}}$};
\node[lin] (wk) at (-0.2,3.05) {$k_t=W_K e_t$};
\node[lin] (wv) at (2.6,3.05) {$v_t=W_V e_t$};
\node[blk, fill=gray!8] (h) at (-2.3,3.05) {$h_\ell$};
\node[lin] (gate) at (-0.9,4.0) {$\alpha_t=\sigma\big(\bar h_\ell^{\top}\bar k_t/\sqrt{H}\big)$};
\node[lab, anchor=south] at (-0.9,4.35) {$\bar x=\mathrm{RMSNorm}(x)$};
\node[op] (mul) at (2.6,4.0) {$\cdot$};
\node[lin] (conv) at (2.6,5.25) {RMSNorm, causal depthwise\\[-1pt]Conv1D ($w{=}4$, $\delta{=}3$), SiLU};
\node[op] (skip) at (2.6,6.2) {$+$};
\node[op] (out) at (2.6,6.95) {$+$};
\node[lab, anchor=west] at (out.east) {$h_\ell \leftarrow h_\ell + Y$};
\draw[->] (tok) -- (cmp);
\draw[->] (cmp.north) -- node[lab, right] {$x'$} (cmp.north |- hash.south);
\draw[->] (hash.north -| bi) -- (bi);
\draw[->] (hash.north -| tri) -- (tri);
\draw[->] (bi) -- (bi |- cat.south);
\draw[->] (tri) -- (tri |- cat.south);
\draw[->] (cat.north -| wk) -- (wk);
\draw[->] (cat.north -| wv) -- (wv);
\draw[->] (h.north) -- (h.north |- gate.south);
\draw[->] (wk) -- (wk |- gate.south);
\draw[->] (gate) -- node[lab, below] {scalar} (mul);
\draw[->] (wv) -- (mul);
\coordinate (br) at ($(mul.north)!0.75!(conv.south)$);
\draw[->] (mul) -- node[lab, left, pos=0.4] {$\tilde v_t=\alpha_t v_t$} (conv);
\draw[->] (br) -- ++(2.35,0) |- (skip.east);
\fill (br) circle (1pt);
\draw[->] (conv) -- (skip);
\draw[->] (skip) -- node[lab, right] {$Y_t$} (out);
\draw[->] (h.west) -- ++(-0.3,0) |- (out.west);
\node[lab, anchor=north, align=center] at (1.2,-1.5) {(b) Engram module at layer $\ell$};
\end{scope}
\end{tikzpicture}
\caption{Engram~\cite{cheng2026engram}. (a) The module is applied at two layers, before attention and MoE. (b) Bigrams and trigrams over the compressed vocabulary index $K$ hashed tables per order; a scalar gate computed from $h_\ell$ and the key scales the value, which then passes through a short causal convolution with a residual branch. With $M$ residual streams (mHC), $E$ and $W_V$ are shared and each stream has its own $W_K^{(m)}$ and gate.}
\label{fig:engram_arch}
\end{figure*}
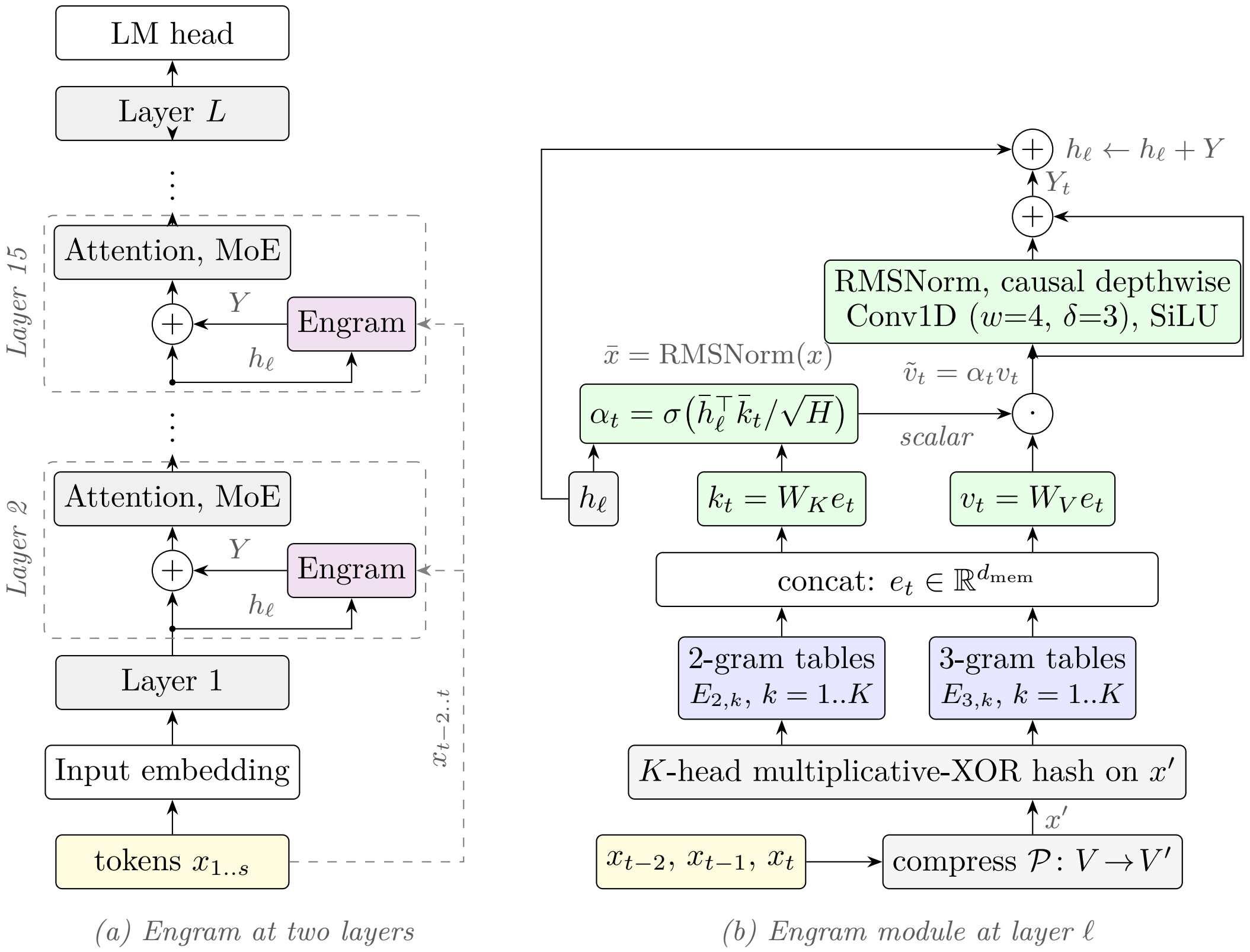
{}
\subsection{Architecture}
As shown in \cref{fig:arch}, N-gram PLE is a set of per-layer tables, read at each layer of the LLM. Given a sequence of tokens $X = (x_1,x_2,\dots,x_s)$ of length $s$, we create tuples of token ids for each n-gram order. For orders 2 and up, hashing and hash-table indexing follow Engram~\cite{cheng2026engram}.
\Cref{fig:engram_arch} shows Engram in the same notation for comparison.
For bigrams and trigrams we first map token ids through Engram's vocabulary compression~\cite{cheng2026engram}. This surjective map normalizes each token's text (Unicode NFKC and NFD normalization, accent removal, lower-casing and whitespace collapsing) and merges tokens that become identical, reducing our 131{,}072-token vocabulary to 94{,}478 ids (28\%; Engram reports 23\% for its tokenizer). For unigrams, we use normal tokenization, without tokenizer compression. We reason that n-grams hashed to a fixed-size lookup table already experience some amount of interference, and a clean mapping at the unigram level can help anchor the meaning of each entry.
 All layers share the same indexing for each n-gram order. The rows of all layers are concatenated and laid out contiguously for each order and hash table. 
Each layer's slice is the concatenation of its per-order rows, unigram first. 

\subsection{Read-out}
\label{sec:readout}
At layer $\ell$ and position $t$, the entries of all orders are concatenated into a slice $\tau_{t,\ell}\in\mathbb{R}^{D}$ with $D=d_1+d_2+d_3$, scaled by $\sqrt{D}$. N-gram PLE reads it out as PLE does~\cite{gemma3n}:
\[
y_{t,\ell} = \mathrm{RMSNorm}\Big(W_o\big[\mathrm{GELU}(W_g h_{t,\ell}) \odot \tfrac{1}{\sqrt{2}}(\tau_{t,\ell} + c_{t,\ell})\big]\Big),
\qquad h_{t,\ell} \leftarrow h_{t,\ell} + y_{t,\ell}.
\]
Here $h_{t,\ell}\in\mathbb{R}^{H}$ is the hidden state after layer $\ell$, $W_g\in\mathbb{R}^{D\times H}$ computes one gate per table channel from it, and $W_o\in\mathbb{R}^{H\times D}$ maps the gated slice back to the residual stream.
The \emph{context path} $c_{t,\ell} = \mathrm{RMSNorm}(W_c e_t)$ adds a projection of the input embedding $e_t$ to the slice. It can be removed at little cost (\cref{app:context}).
$W_g$, $W_o$ and $W_c$ are separate for every layer.
We call a layer with a read-out a \emph{site}, $D$ the \emph{width} of the read-out, and the unigram part of the slice the \emph{unigram slot}.

\subsection{Parameter Accounting}
\label{sec:accounting}
We report every model as active : total parameters.
\begin{itemize}
\item \textbf{Active} parameters are all parameters outside the per-layer tables: the backbone, the input embedding and output head, and the read-out projections, $3HD$ per site with the context path. In MoE backbones only the experts a token is routed to count as active.
\item \textbf{Table} parameters are the per-layer tables. They add no matrix multiplications; each token reads one row per order and hash head.
\item \textbf{Total} parameters are the sum of both, plus the inactive experts of an MoE.
\end{itemize}

\subsection{Optimization of Sparse Tables}
\label{sec:abl-opt}
The hashed bigram and trigram tables are trained with Lion at 5$\times$ the backbone learning rate and no weight decay, the multipliers Engram uses for its tables; the exact unigram slot uses the backbone settings (\cref{sec:recipe}).
A learning rate of 0.9$\times$ instead of 5$\times$ the backbone's for the hashed tables, lazy Lion (which updates only rows that were looked up) and Sinkhorn-normalized updates all land within 0.002 of this default (\cref{tab:optimizers}).
SGD is 0.012 worse.
\subsection{Inference System Considerations}
\label{sec:systems}
\paragraph{Packed layout.}
Because every layer indexes its tables with the same hash for a given order and head, the rows of one key for all $L$ layers can be stored contiguously.
A lookup then returns one record holding the whole stack's rows for that key, rather than $L$ independent rows.
For a 64-layer model with three orders and four hash heads, this reduces the work from 576 row lookups per token to 9 records occupying 14 page reads: 6 pages for the unigram record, one page for each of the four bigram heads, and one page for each of the four trigram heads (a trigram record is half a page, so two share a page, but only one of them is needed).
In training the same property is obtained with a hash shared across layers. At 299M it is within noise of independent per-layer hashes (val loss of 1.7157 vs.\ 1.7140).
The dense models of \cref{sec:dense-results} use per-layer hashes; the MoE models and the serving prototype use the shared hash.

\paragraph{Host-tiered tables.}
All row addresses depend only on the input token ids, so they can be computed before the forward pass.
Our inference store keeps the tables on SSD behind a DRAM page cache (CLOCK eviction).
Each step, it resolves the step's keys, reads the missing pages with O\_DIRECT random 4\,KiB reads, gathers the rows into a pinned staging buffer, and copies them to a static GPU buffer, which keeps the forward pass CUDA-graphable.
Prompt pages are prefetched when a request is admitted, overlapping prefill I/O with the compute of earlier requests.
Decode keys depend on the token sampled in the previous step, so decode reads cannot be prefetched and are issued as soon as that token is known.
{}
\section{Experimental Setup}
\label{sec:setup}
\subsection{Model Ladder}
\label{sec:ladder}
Our dense backbones are hybrid Mamba-2~\cite{dao2024mamba2} / attention models at four sizes, 299M to 1B parameters (\cref{tab:ladder}).
The layers alternate between Mamba-2 mixers and squared-ReLU MLPs~\cite{so2021primer}, and three grouped-query attention layers (four at 1B), with 128-dimensional heads and two KV groups, are spread through the depth, one after roughly every third or fourth Mamba-2 layer. \Cref{tab:ladder} gives the number of layers of each type.
Every layer normalizes its input with RMSNorm, and no layer has biases.
The models use no positional embeddings: position information comes from the Mamba-2 layers.
The input embedding and the output head are untied and use a 131{,}072-token BPE vocabulary.
The N-gram PLE, PLE, Engram and STEM variants of each rung add their modules to the same backbone. \Cref{app:configs} lists their table and active parameters.
\begin{table}[t]
\centering
\small
\caption{Dense model ladder. Layers are Mamba / MLP / attention. Input embedding and output head are untied (vocabulary 131{,}072); ``backbone'' is everything else. All rungs use sequence length 8192 and 6.29M tokens per step.}
\label{tab:ladder}
\resizebox{\linewidth}{!}{
\begin{tabular}{lcrrrrrrrrrr}
\toprule
& & & & & \multicolumn{4}{c}{Parameters (M)} & & & \\
\cmidrule(lr){6-9}
Rung & Layers & $H$ & FFN & Heads (KV) & Input emb. & Output head & Backbone & Total & Steps & Tokens & Peak LR \\
\midrule
299M & 22 (9/10/3) & 768 & 3072 & 6 (2) & 100.7 & 100.7 & 98.3 & 299.6 & 13{,}375 & 84B & $1.96\times10^{-3}$ \\
478M & 27 (12/12/3) & 1024 & 4096 & 8 (2) & 134.2 & 134.2 & 209.9 & 478.3 & 21{,}250 & 134B & $1.21\times10^{-3}$ \\
733M & 33 (15/15/3) & 1280 & 5120 & 12 (2) & 167.8 & 167.8 & 398.4 & 733.9 & 32{,}625 & 205B & $7.94\times10^{-4}$ \\
1B & 36 (16/16/4) & 1536 & 6144 & 12 (2) & 201.3 & 201.3 & 602.5 & 1005.2 & 44{,}750 & 282B & $5.66\times10^{-4}$ \\
\bottomrule
\end{tabular}}
\end{table}
{}

\subsection{MoE Backbones}
\label{sec:moe-backbones}
Our MoE baselines are hybrid Mamba-2 / attention models as well and share most characteristics with the dense models of \cref{sec:ladder}: the same layer patterns, normalization, absence of biases and positional embeddings, vocabulary, and untied input embedding and output head.
The difference is that every MLP layer is an MoE layer with 128 routed squared-ReLU experts, of which each token uses six, and one shared expert. The router scores experts with a sigmoid, balances load with a per-expert bias, and adds a small sequence-level auxiliary loss.
We train three sizes, which reuse the depth and width of the dense 299M, 478M and 1B models: the 1B MoE (315M active : 1.27B total, 88B tokens), the 2B MoE (505M : 2.42B, 140B tokens) and the 7B MoE (1.1B : 7.2B, 310B tokens).
All three train on about 280 tokens per active parameter, as the dense ladder does.

\subsection{Data and Training Recipe}
\label{sec:recipe}
\begin{itemize}
\item \textbf{Data:} all models train on the same pretraining mixture of web text, code, mathematics, multilingual text, books and papers, and instruction-style data. Training uses sequences of 8192 tokens and a global batch of 768 sequences (6.29M tokens per step).
\item \textbf{Token budget:} 84B tokens at 299M, rising to 282B at 1B. That is about 280 tokens per parameter for the dense baseline at every rung, well beyond the compute-optimal ratio~\cite{hoffmann2022chinchilla}.
\item \textbf{Backbone optimizer:} two-dimensional weight matrices outside the embeddings use Muon~\cite{jordan2024muon,liu2025muon} with momentum 0.9 and 16 Newton--Schulz iterations (Polar Express coefficients~\cite{amsel2025polar}). All other parameters use Lion~\cite{chen2023lion} ($\beta = 0.95, 0.98$): the input embedding, output head, norms, convolution weights and per-layer tables.
\item \textbf{Learning-rate schedule:} the peak learning rate falls with model size (\cref{tab:ladder}). It warms up over the first 1{,}333 steps and is then held constant. Over the final 15\% of training it decays to 1\% of the peak along a $1-\sqrt{\cdot}$ shape (warmup--stable--decay~\cite{hu2024minicpm,hagele2024scaling}).
\item \textbf{Regularization and precision:} decoupled weight decay is 0.1 and is not applied to one-dimensional parameters. Gradients are clipped at norm 1.0, and training runs in bf16 with Megatron-LM~\cite{shoeybi2019megatron}.
\end{itemize}

\paragraph{Embedding tables.}
\begin{itemize}
\item \textbf{Initialization and gradients:} every table is initialized from the same normal distribution as the backbone. Tables receive dense gradients: Lion updates every row, including rows that were not looked up in a step (\cref{sec:abl-opt}).
\item \textbf{Hashed n-gram tables:} the bigram and trigram tables of N-gram PLE use Lion at 5$\times$ the backbone learning rate with no weight decay. We took these multipliers from Engram's table recipe~\cite{cheng2026engram} and applied them to our table optimizer.
\item \textbf{Unigram slot and plain PLE:} the exact unigram slot of N-gram PLE and the tables of plain PLE use the backbone learning rate and weight decay.
\item \textbf{Engram and STEM:} Engram's tables use the same Lion settings (5$\times$ learning rate, no weight decay) at every size. STEM's use the backbone settings.
\item \textbf{Keys:} unless a caption states otherwise, hashed n-gram keys of both N-gram PLE and Engram are computed over a compressed vocabulary of 94{,}478 ids (\cref{sec:method}).
\end{itemize}

\subsection{Baselines and Parameter Matching}
\label{sec:baselines}
Each method is compared with N-gram PLE at the same total parameters, at one of two table sizes (\cref{tab:params}).
\begin{itemize}
\item \textbf{Smaller tables:} the total is twice the dense model's parameters, 605M at 299M to 2.0B at 1B. PLE, Engram and N-gram PLE are compared at this size.
\item \textbf{Larger tables:} the total is about that of STEM, five to six times the dense model's parameters (1.51B at 299M to about 4.1B at 733M). STEM, STEM with n-gram keys and N-gram PLE are compared at this size.
\end{itemize}
The baselines are:
\begin{itemize}
\item \textbf{PLE:} the read-out of \cref{sec:readout} with tables keyed by the current token only~\cite{gemma3n}.
\item \textbf{Engram:} hashed bigram and trigram tables read through a scalar gate~\cite{cheng2026engram}. It reads one site, after the first layer, with bigram and trigram tables (at 1B: four hash heads per order and a 256-dimensional memory per order), and grows its tables by rows to the parameter budget.
\item \textbf{STEM:} a token-indexed table replaces the feed-forward up-projection at a subset of layers~\cite{sadhukhan2026stem}. STEM with n-gram keys adds hashed bigram and trigram entries in the same place, as LongCat's per-layer variant does at every layer~\cite{liu2026longcat}.
\end{itemize}
Active parameters differ slightly between methods at the same total, because their read-outs differ in size. Our tables state both.

\subsection{Evaluation}
\label{sec:eval}
\paragraph{Downstream benchmarks.}
\begin{itemize}
\item \textbf{Harness:} downstream accuracy is measured on LM Evaluation Harness~\cite{gao2024lmeval} on twelve tasks.
\item \textbf{Knowledge:} MMLU (5-shot)~\cite{hendrycks2021mmlu} and MMLU-Pro (5-shot, chain of thought)~\cite{wang2024mmlupro}.
\item \textbf{Mathematics:} GSM8K (8-shot, chain of thought)~\cite{cobbe2021gsm8k} and MATH-500 (4-shot)~\cite{hendrycks2021math,lightman2024verify}.
\item \textbf{Reasoning and reading:} ARC-Challenge (25-shot)~\cite{clark2018arc}, HellaSwag~\cite{zellers2019hellaswag}, WinoGrande~\cite{sakaguchi2020winogrande} and RACE~\cite{lai2017race}, the last three zero-shot.
\item \textbf{Code:} HumanEval and HumanEval+~\cite{chen2021codex,liu2023evalplus}, MBPP (3-shot) and MBPP+~\cite{austin2021mbpp,liu2023evalplus}.
\item \textbf{Scoring:} mathematics and MMLU-Pro decode greedily and score exact match. Code tasks report pass@1 over 20 samples at temperature 0.6. Multiple-choice tasks use accuracy, length-normalized for ARC and HellaSwag.
\item \textbf{Average:} the benchmark average in our tables is the mean over eleven tasks. It excludes MBPP+, whose grader gave anomalous scores in our setup. \Cref{app:benchmarks} gives per-task results.
\end{itemize}
{}
\section{Results}
\label{sec:results}
We first compare N-gram PLE with prior work at equal parameter budgets for both dense and MoE backbones.
Prior approaches already worked well when sized to a fraction of the backbone network. We show that N-gram PLE usefully scales well past that, to integer multiples of the backbone network, and does so better than prior approaches. 
While our primary focus is on augmenting models that already use up all the accelerator memory, we also investigate how N-gram PLE fares when expert parameters are traded off for table parameters. We then show that our findings hold even for a larger MoE with a larger token budget, and close by asking what a scaling law fit to these runs tells a model designer.

\FloatBarrier
\subsection{Dense Backbones}
\label{sec:dense-results}
We show the impact of adding different embeddings to a dense baseline network in \cref{tab:main_val_loss} for a configuration where the different embeddings have the same number of parameters as the dense network.
N-gram PLE has the lowest validation losses among all embeddings. In a second group of rows we show a comparison with STEM, which inherently needs a larger parameter budget. Here the ratio of dense network to embeddings is 1:4. 
Again, N-gram PLE provides the lowest validation loss.

Downstream benchmark results for the same training runs are shown in \cref{tab:main_bench_avg}. Here N-gram PLE gains 3.3, 2.6 and 5.4 points over the dense model at 478M, 733M and 1B, against 0.9, 1.9 and 0.7 for Engram.
Against PLE, whose tables are keyed by single tokens, the downstream difference is smaller and not consistent across sizes: N-gram PLE leads by 1.6 points at 478M (24.91 vs.\ 23.27) and by 1.0 at 1B (37.90 vs.\ 36.88), while at 733M the two are tied (a paired comparison gives PLE $+0.2$ points, 95\% interval [$-0.5$, 1.0]), although N-gram PLE's validation loss is lower at every size.
\Cref{tab:dense-1b} breaks the 1B results down by task: N-gram PLE scores highest on every task, with the largest gains over the dense model on GSM8K, MATH-500, ARC-Challenge and RACE.
\begin{table}[htbp]
\centering
\small
\caption{Downstream results at 1B (dense backbone), in \%, for the dense model and for Engram and N-gram PLE at the same total parameters. Bold marks the best model. The average excludes MBPP+$^\dagger$, whose grader gave anomalous scores in our setup (\cref{sec:eval}).}
\label{tab:dense-1b}
\begin{tabular}{lrrr}
\toprule
 & Dense & Engram & N-gram PLE \\
\midrule
Active / total parameters & 1.01B / 1.01B & 1.01B / 2.00B & 1.04B / 2.00B \\
Validation loss & 1.5229 & 1.4920 & \textbf{1.4760} \\
\midrule
\multicolumn{4}{l}{\textit{Knowledge}} \\
\quad MMLU & 35.5 & 38.2 & \textbf{39.5} \\
\quad MMLU-Pro & 13.6 & 14.0 & \textbf{15.9} \\
\multicolumn{4}{l}{\textit{Reasoning}} \\
\quad ARC-Challenge & 36.9 & 37.2 & \textbf{44.6} \\
\quad HellaSwag & 58.8 & 60.6 & \textbf{62.1} \\
\quad WinoGrande & 59.2 & 57.2 & \textbf{59.6} \\
\quad RACE & 47.8 & 44.7 & \textbf{55.2} \\
\multicolumn{4}{l}{\textit{Math}} \\
\quad GSM8K & 20.9 & 28.6 & \textbf{33.7} \\
\quad MATH-500 & 16.8 & 12.2 & \textbf{26.2} \\
\multicolumn{4}{l}{\textit{Code}} \\
\quad HumanEval & 20.9 & 20.6 & \textbf{24.6} \\
\quad HumanEval+ & 17.9 & 20.1 & \textbf{21.7} \\
\quad MBPP & 29.2 & 31.9 & \textbf{33.9} \\
\quad MBPP+$^\dagger$ & 17.7 & 9.5 & \textbf{20.0} \\
\midrule
Average (11 tasks) & 32.50 & 33.21 & \textbf{37.90} \\
\bottomrule
\end{tabular}
{}
\end{table}
\begin{table}[htbp]
\centering
\small
\caption{Validation loss across the model ladder.}
\label{tab:main_val_loss}
\begin{tabular}{lcccc}
\toprule
Method & 299M & 478M & 733M & 1B \\
\midrule
Dense & 1.8205 & 1.6880 & 1.5833 & 1.5229 \\
\midrule
{\scriptsize\emph{Active : total params}} & {\scriptsize 305M : 605M} & {\scriptsize 479--489M : 956M} & {\scriptsize 735--755M : 1.47B} & {\scriptsize 1.01--1.04B : 2.00B} \\
PLE & 1.7745 & 1.6521 & 1.5511 & 1.4923 \\
Engram & 1.7822 & 1.6541 & 1.5531 & 1.4920 \\
N-gram PLE & \textbf{1.7532} & \textbf{1.6330} & \textbf{1.5356} & \textbf{1.4760} \\
\midrule
{\scriptsize\emph{Active : total params}} & {\scriptsize 300--314M : 1.51B} & {\scriptsize 478--511M : 2.66B} & {\scriptsize 734--796M : 4.15B} & {\scriptsize 1.11B : 5.13B} \\
STEM & 1.7575 & 1.6368 & 1.5403 & -- \\
STEM + n-gram keys & 1.7356 & -- & 1.5215 & -- \\
N-gram PLE & \textbf{1.7140} & \textbf{1.5932} & \textbf{1.5000} & \textbf{1.4425} \\
\bottomrule
\end{tabular}
\par\smallskip{\footnotesize Final validation loss (nats/token), 500-batch evaluation at the end of training. Rows are grouped by parameter count; each group's header row gives active : total parameters (range over the methods in the group). Bold: best within a group.}
\end{table}
{}
\begin{table}[htbp]
\centering
\small
\caption{Downstream benchmark average (\%).}
\label{tab:main_bench_avg}
\begin{tabular}{lcccc}
\toprule
Method & 299M & 478M & 733M & 1B \\
\midrule
Dense & 18.57 & 21.63 & 28.35 & 32.50 \\
\midrule
{\scriptsize\emph{Active : total params}} & {\scriptsize 305M : 605M} & {\scriptsize 479--489M : 956M} & {\scriptsize 735--755M : 1.47B} & {\scriptsize 1.01--1.04B : 2.00B} \\
PLE & -- & 23.27 & \textbf{31.27} & 36.88 \\
Engram & 18.65 & 22.52 & 30.29 & 33.21 \\
N-gram PLE & \textbf{19.55} & \textbf{24.91} & 30.98 & \textbf{37.90} \\
\midrule
{\scriptsize\emph{Active : total params}} & {\scriptsize 300--314M : 1.51B} & {\scriptsize 478--511M : 2.66B} & {\scriptsize 734--796M : 4.15B} & {\scriptsize 1.11B : 5.13B} \\
STEM & 19.46 & 23.67 & 29.13 & -- \\
STEM + n-gram keys & 19.92 & -- & 31.00 & -- \\
N-gram PLE & \textbf{20.80} & \textbf{25.76} & \textbf{33.01} & \textbf{39.76} \\
\bottomrule
\end{tabular}
\par\smallskip{\footnotesize Unweighted mean over 11 tasks (ARC-Challenge, GSM8K, HellaSwag, HumanEval, HumanEval+, MATH-500, MBPP, MMLU, MMLU-Pro, RACE, WinoGrande); MBPP+ excluded.}
\end{table}
{}
\paragraph{Engram with its published configuration.}
To rule out a weak baseline, we also trained Engram with its published configuration: two sites, eight hash heads, memory width $H/2$ and vocabulary compression (\cref{tab:engram_published}).
Its loss is within 0.002 of the Engram baseline in our main results (\cref{tab:main_val_loss}) at both 299M and 478M.
N-gram PLE leads it by 0.021--0.027 at the smaller table budget and by 0.041--0.045 at the larger one, so the gap grows with table size.
Downstream at 478M, N-gram PLE (956M total) leads the published-configuration Engram at the same total parameters by 2.5 points on the 11-task average (95\% interval [1.8, 3.2]). The same N-gram PLE model also leads the published-configuration Engram with 2.66B total parameters, almost three times as many, by 1.6 points ([0.9, 2.3]). At equal total parameters, the published-configuration Engram is no better downstream than the Engram of our main results ($-0.3$ points, [$-1.0$, 0.4]).
\begin{table}[htbp]
\centering
\small
\caption{Engram with its published configuration (two sites, eight hash heads, memory width $H/2$, vocabulary compression) against N-gram PLE at the same total parameters (dense backbones; $\Delta$ vs.\ N-gram PLE in parentheses).}
\label{tab:engram_published}
\begin{tabular}{lrll}
\toprule
Backbone & Total & Engram (published config) & N-gram PLE \\
\midrule
299M & 605M & 1.7804 (+0.0272) & 1.7532 \\
299M & 908M & 1.7715 & -- \\
299M & 1.51B & 1.7593 (+0.0453) & 1.7140 \\
478M & 956M & 1.6545 (+0.0214) & 1.6330 \\
478M & 2.66B & 1.6341 (+0.0409) & 1.5932 \\
\bottomrule
\end{tabular}
\end{table}
{}
\FloatBarrier
\subsection{MoE Backbones}
\label{sec:moe-equal}
\begin{figure}[htbp]
\centering
\genfig[0.75\linewidth]{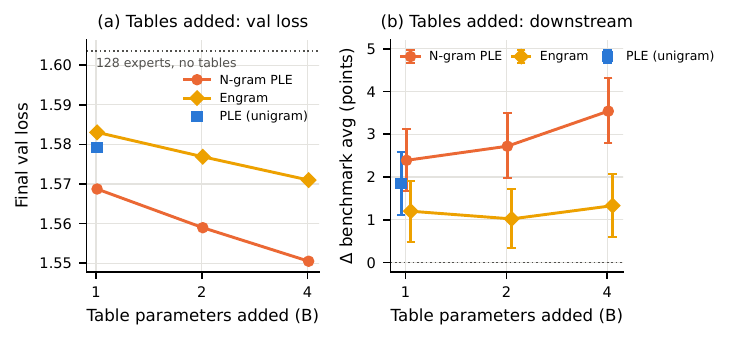}
\caption{N-gram PLE in a 1B MoE (315M active), with tables added on top of all 128 experts: (a) validation loss, and (b) change in the 11-task downstream average vs.\ no tables with paired-bootstrap 95\% intervals. The N-gram PLE runs hash raw token ids; Engram hashes the compressed vocabulary.}
\label{fig:moe}
\end{figure}

Since most recently released large LLMs are MoE models, we also implemented N-gram PLE on top of an MoE backbone.
All MoE runs use the 1B MoE of \cref{sec:moe-backbones} (315M active, 1.27B total) unless otherwise stated.
We add tables on top of all 128 experts (\cref{tab:moe_tables}, \cref{fig:moe}).
With 1B of table parameters, N-gram PLE lowers loss by 0.035 and Engram by 0.021.
For our downstream benchmarks, N-gram PLE raises the 11-task average by 2.4 points and Engram by 1.2; plain unigram PLE with the same tables gains 1.9 (per-task results in \cref{tab:moe-bench-tables}).
\begin{table}[htbp]
\centering
\small
\caption{Tables added to the 128-expert 1B MoE (315M active : 1.27B total without tables), at equal tokens. Read-out width is fixed as tables grow (PLE $D{=}384$ at 20 sites, 333M active; Engram $d_\mathrm{mem}{=}384$ at two sites, 318M active). In these runs N-gram PLE's n-gram keys are raw token ids; Engram's use the compressed vocabulary. $\Delta$ vs.\ no tables in parentheses.}
\label{tab:moe_tables}
\begin{tabular}{rlll}
\toprule
Table params & PLE (unigram keys) & N-gram PLE & Engram \\
\midrule
none & 1.6037 & 1.6037 & 1.6037 \\
1B & 1.5793 ($-$0.0244) & 1.5687 ($-$0.0349) & 1.5830 ($-$0.0206) \\
2B & -- & 1.5590 ($-$0.0447) & 1.5769 ($-$0.0268) \\
4B & -- & 1.5505 ($-$0.0532) & 1.5710 ($-$0.0327) \\
\bottomrule
\end{tabular}
\end{table}
{}

\FloatBarrier
\subsection{Scaling the Tables}
\label{sec:scaling299}
\subsubsection{Table Scaling with Dense Backbones}
\label{sec:scaling-dense}
\begin{figure}[htbp]
\centering
\genfig[0.75\linewidth]{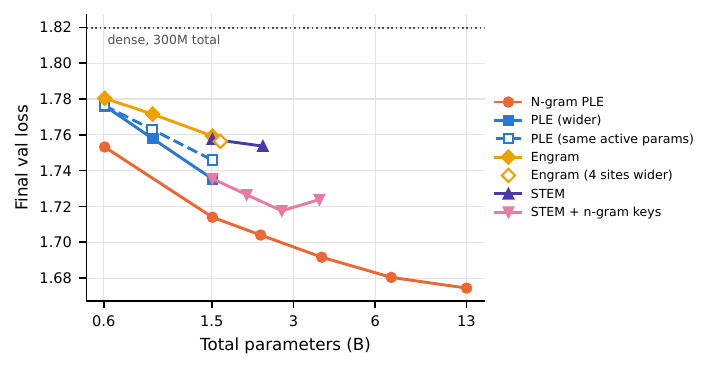}
\caption{Validation loss vs.\ total parameters at 299M (about 300--320M active). N-gram PLE above 1.51B grows its tables by rows at $D{=}276$. Plain PLE grows by width, either with a wider read-out (solid) or with a low-rank read-out at the smallest model's 305M active parameters (dashed). Engram uses its published configuration and grows by rows at fixed width. The hollow Engram marker (four sites, twice the memory width) has 1.51B total parameters and is drawn slightly to the right.}
\label{fig:scaling299}
\end{figure}

To investigate the scalability of N-gram PLE, we train multiple models with the same base dense network, varying only the tables.
\Cref{fig:scaling299} compares how the methods use additional table parameters when added to a 299M dense network.
N-gram PLE keeps improving as its tables grow from 1$\times$ to 42$\times$ the parameters of the base network (0.6B to 13B total parameters). Engram, scaled by adding hash rows at fixed width, improves more slowly: with tables 4$\times$ the base network (1.51B total) it is still behind N-gram PLE with tables 1$\times$ the base network (605M total).
Giving Engram four sites and twice the memory width at the same table size improves it by only 0.003 (1.7564).

Plain PLE keys its tables by the current token alone, so each table has one row per vocabulary entry and can grow only in width.
We grew it in two ways: by widening each layer's table and read-out, which adds active parameters, and by storing wider rows behind a low-rank read-out that keeps active parameters at the smallest model's 305M.
These runs, and an N-gram PLE reference at 1.51B, were trained together as a later batch, so we compare them with each other rather than with \cref{tab:main_val_loss}.
From 0.6B to 1.51B total parameters, plain PLE improves by 0.041 when widened (from 1.7762 to 1.7354, with 320M active at 1.51B) and by 0.030 at fixed active parameters (to 1.7459).
At 1.51B it is still 0.020 and 0.031 behind the retrained N-gram PLE reference (1.7151, against 1.7140 for the main-table run), and N-gram PLE keeps improving beyond 1.51B by adding rows, at fixed active parameters.

\subsubsection{Table Scaling with MoE Backbones}
\label{sec:scaling-moe}
We also scaled N-gram PLE and Engram on top of a 1B MoE backbone. Each doubling of the n-gram tables from 1B to 4B buys about 0.009 more, with no sign of saturation, against about 0.006 for Engram (\cref{fig:moe}a).
Downstream, N-gram PLE's gain grows to 2.7 and 3.5 points at 2B and 4B of tables (4B vs.\ 1B: +1.2 points, 95\% interval [0.4, 1.9]), while Engram's stays at 1.0--1.3 points, so N-gram PLE leads it by 1.2--2.2 points at every size (\cref{fig:moe}b, \cref{tab:moe-bench-tables}).

\FloatBarrier
\subsection{Trading Experts for Tables}
\label{sec:abl-moe}
Up to now we have added tables on top of a fixed network configuration, under the assumption that tables would be stored in a lower layer of the memory hierarchy and would not compete with the main backbone for GPU memory. 
Now we investigate if we can trade off some amount of active network backbone for table parameters.

\begin{table}[htbp]
\centering
\small
\caption{Experts vs.\ tables on a 1B MoE at a fixed 1.27B total parameters. A fraction $\rho$ of the routed-expert parameters is kept and the rest moved to tables. The read-out width is the same in every run (N-gram PLE $D{=}104$; Engram $d_\mathrm{mem}{=}384$), so tables grow by rows only. N-gram PLE runs stop at the all-expert model's training FLOPs; Engram runs use the same tokens (1--2\% more FLOPs). Both hash their n-gram keys through the compressed vocabulary; N-gram PLE's unigram slot is an exact token-id lookup. $\Delta$ vs.\ all experts in parentheses.}
\label{tab:moe_alloc}
\begin{tabular}{rlll}
\toprule
$\rho$ & Experts & N-gram PLE & Engram \\
\midrule
0.25 & 32 & 1.6462 (+0.0425) & 1.6631 (+0.0595) \\
0.5 & 64 & 1.6137 (+0.0100) & 1.6265 (+0.0228) \\
0.75 & 96 & 1.5996 ($-$0.0041) & 1.6076 (+0.0040) \\
1 & 128, no tables & 1.6037 & 1.6037 \\
\midrule
-- & 64, no tables (771M total) & 1.6511 (+0.0475) & -- \\
\bottomrule
\end{tabular}
\end{table}
{}

\begin{figure}[htbp]
\centering
\genfig[0.9\linewidth]{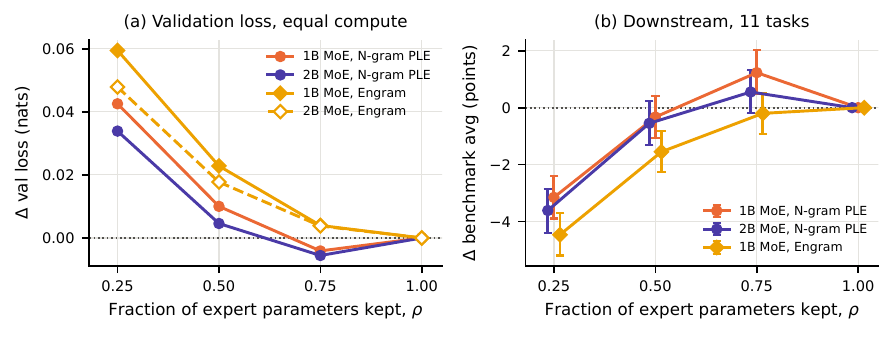}
\caption{Experts vs.\ N-gram PLE tables at fixed total parameters, on MoE models with about 315M (1B total) and 500M (2B total) active parameters. A fraction $\rho$ of the routed-expert parameters is kept and the rest is moved into tables. (a) Final validation loss relative to keeping all experts, at equal training compute and with the read-out width fixed in every run, except the 1B Engram runs, which use equal tokens and so get 1--2\% more compute than the all-expert model. (b) 11-task downstream average relative to all experts, with paired-bootstrap 95\% intervals, for N-gram PLE at both sizes with the runs of (a), and for Engram at 1B at equal tokens.}
\label{fig:moe_scale}
\end{figure}

We keep a fraction $\rho$ of the routed-expert parameters and move the rest into tables, so total parameters stay fixed, on both 1B and 2B MoE networks (\cref{tab:moe_alloc,tab:moe_2b}, \cref{fig:moe_scale}).
At both sizes the read-out width is held constant across runs,
 so the tables grow by rows only and active parameters stay within 2\% of the all-expert model's. 
The width is the same fraction of the hidden size at both sizes ($D{=}104$ at 1B, $D{=}136$ at 2B). 

At both sizes, loss is U-shaped in $\rho$, with its minimum at $\rho=0.75$, as in Engram's sweep~\cite{cheng2026engram}. 
There N-gram PLE is below the all-expert model at equal compute, by 0.004 at 1B (1.5996 vs.\ 1.6037) and 0.006 at 2B (1.4926 vs.\ 1.4982). 
On downstream benchmarks, at $\rho=0.75$ the 11-task average is 1.2 points above the all-expert model's at 1B (95\% interval [0.5, 2.0]) and 0.6 points above at 2B ([$-0.2$, 1.3]). 
At $\rho=0.5$ both sizes are within noise of the all-expert model ($-0.3$ points, [$-1.1$, 0.4], at 1B; $-0.6$, [$-1.3$, 0.2], at 2B), and at $\rho=0.25$ they fall 3.1 and 3.6 points behind ([$-3.9$, $-2.4$] and [$-4.4$, $-2.8$]; per-task results in \cref{tab:moe-bench-alloc-1b,tab:moe-bench-alloc-2b}).

Engram does not beat the all-expert model at any $\rho$ at either size, which differs from~\cite{cheng2026engram}. We speculate this might be because our base network does not use mHC~\cite{xie2025mhc}.

\begin{table}[htbp]
\centering
\small
\caption{Experts vs.\ tables on the 2B MoE (505M active : 2.42B total) at equal training compute: each run with tables stops when it matches the all-expert model's training FLOPs, so the step counts differ between N-gram PLE and Engram. The read-out width is the same in every run (N-gram PLE $D{=}136$; Engram $d_\mathrm{mem}{=}512$), so tables grow by rows only, and the n-gram keys use the compressed vocabulary. The 64-expert control stops at 22{,}252 steps, 0.3\% short of equal compute. $\Delta$ vs.\ all experts in parentheses.}
\label{tab:moe_2b}
\begin{tabular}{rlrlrl}
\toprule
 & & \multicolumn{2}{c}{N-gram PLE} & \multicolumn{2}{c}{Engram} \\
\cmidrule(lr){3-4}\cmidrule(lr){5-6}
$\rho$ & Experts & Steps & Val loss & Steps & Val loss \\
\midrule
1 & 128 & 22{,}252 & 1.4982 & 22{,}252 & 1.4982 \\
0.75 & 96 & 21{,}342 & 1.4926 ($-$0.0056) & 21{,}899 & 1.5020 (+0.0038) \\
0.5 & 64 & 21{,}377 & 1.5028 (+0.0046) & 21{,}935 & 1.5159 (+0.0177) \\
0.25 & 32 & 21{,}411 & 1.5321 (+0.0339) & 21{,}971 & 1.5460 (+0.0478) \\
\midrule
-- & 64, no tables & 22{,}252 & 1.5381 (+0.0399) & -- & -- \\
\bottomrule
\end{tabular}
\end{table}
{}

\FloatBarrier
\subsection{A Larger MoE with More Tokens}
\label{sec:moe-7b}
To check that these findings hold for a larger model trained on more tokens, we train a 7B MoE (1.1B active, 7.2B total) for 310B tokens, to the end of its learning-rate decay, with a quarter of its routed-expert parameters moved into N-gram PLE tables at the same total parameters and tokens. \Cref{tab:moe-7b-bench} gives validation loss and per-task downstream results for all 7B models.
The model with tables reaches a validation loss of 1.3404, against 1.3487 for the all-expert model, 0.008 lower.
Downstream, its 11-task average is 0.6 points higher (51.7 vs.\ 51.1; 95\% interval [$-0.2$, 1.3]). Averaged over four few-shot prompt orders, both its GSM8K gain (+2.2, 95\% interval [0.0, 4.3]) and its MMLU-Pro loss ($-2.2$, [$-4.3$, $-0.3$]) are significant.
Because the N-gram PLE model uses 4.5\% more active compute per token, we also stopped it at the all-expert model's training compute (step 47{,}146, with its decay compressed to end there). At equal compute its validation loss is 1.3425, 0.006 below the all-expert model and 0.002 above the equal-token run, and it keeps its downstream gain: its 11-task average is 0.6 points above the all-expert model ([$-0.2$, 1.3]) and within 0.1 points of the equal-token run ([$-0.7$, 0.6]).
At equal training compute, the advantage of trading a quarter of the experts for tables grows with scale: 0.26\%, 0.37\% and 0.46\% of the all-expert model's loss at 1B, 2B and 7B.
We also trained Engram with the same 1.6B of tables in place of the same experts, on the same 310B tokens. Its validation loss ties the all-expert model's (1.3485 vs.\ 1.3487) and is 0.008 behind N-gram PLE (1.3404), as at 1B and 2B.
Downstream, Engram is 2.1 points below the all-expert model and 2.6 points below N-gram PLE on the 11-task average (95\% intervals [$-2.8$, $-1.3$] and [$-3.4$, $-1.9$]).
\FloatBarrier
\subsection{Scaling Laws for N-gram PLE}
\label{sec:scaling-law}
We fit the dense models with $L(N) = E + A\,N^{-\alpha}$ ($E{=}1.087$, $A{=}0.436$, $\alpha{=}0.43$), where $N$ is the dense model size in billions of parameters. For a model with tables, we take its dense-equivalent size $N_{\mathrm{eq}}$ as the dense model size that reaches the same validation loss, $L_{\mathrm{dense}}(N_{\mathrm{eq}}) = L$. All our dense and N-gram PLE runs follow
\[
\frac{N_{\mathrm{eq}}}{N_{\mathrm{act}}} = 1 + 0.87\,N^{0.12}\,\frac{x^{0.63}}{x^{0.63} + 4.2^{0.63}}, \qquad x = \frac{T - N}{N},
\]
where $N_{\mathrm{act}}$ is the model's active parameters, $T$ its total parameters and $x$ its table parameters relative to the dense model size $N$. On MoE backbones we add a term of the same form for the inactive expert parameters (fit details in \cref{app:scaling}).
All our models train on about 280 tokens per parameter, so the law describes that ratio and does not separate the effects of parameters and data.

\begin{figure}[htbp]
\centering
\genfig[\linewidth]{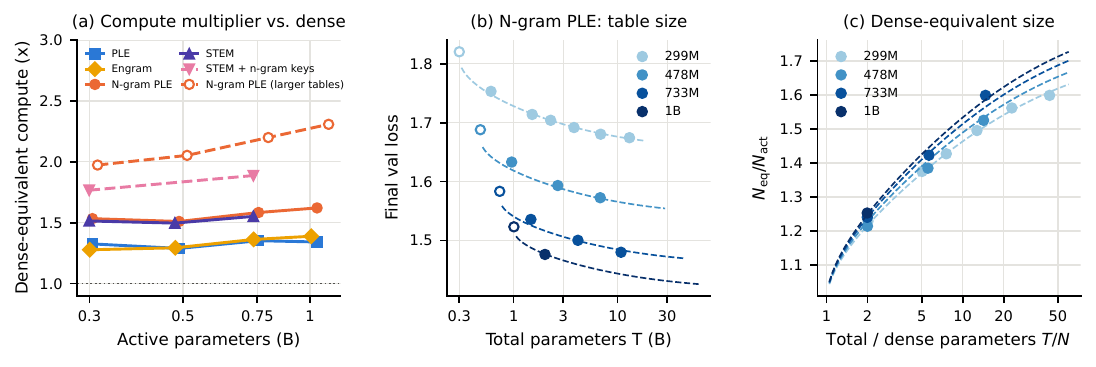}
\caption{(a) Training compute a dense model needs to match each method's loss, relative to the method's own compute, from a fit to the dense models. (b) N-gram PLE validation loss vs.\ total parameters at each dense model size; hollow circles are the dense models, dashed lines the fitted law. (c) The same runs as dense-equivalent size relative to active parameters, vs.\ the ratio of total to dense parameters.}
\label{fig:scaling-law}
\end{figure}

\paragraph{What are the tables worth in compute?}
For each model we report the training compute of its dense-equivalent model relative to the model's own (\cref{fig:scaling-law}a).
N-gram PLE with twice the dense model's total parameters is worth 1.53$\times$ the training compute at 299M and 1.62$\times$ at 1B. With larger tables (1.5B--5.1B total) this rises to 1.97$\times$ and 2.31$\times$.
At equal total parameters, Engram and PLE reach 1.28--1.39$\times$, and STEM at its larger total parameters 1.50--1.55$\times$, at every size.

\paragraph{Does the advantage survive scale?}
The compute multiplier is higher at 1B than at 299M at both table sizes, and with the larger tables it rises at every step (1.97, 2.05, 2.20 and 2.31$\times$); the absolute loss gap narrows only because the dense curve flattens. In the fitted law the maximum gain from tables grows with dense model size (as $N^{0.12}$).
The 7B MoE of \cref{sec:moe-7b} gained more than the law predicts (0.008 vs.\ 0.006), so the gain at 7B exceeds what the smaller models extrapolate to.

\paragraph{How large should the tables be?}
One law describes all 13 N-gram PLE runs from 299M to 1B, with tables from 1$\times$ to 42$\times$ the dense model's parameters, to a root-mean-square loss error of 0.0019 (\cref{fig:scaling-law}b,c). A 1B run with larger tables (5.1B total), trained after the fit, lands within 0.002 of its prediction (1.4425 vs.\ 1.4446).
The gain saturates. It reaches half its maximum when the tables hold about 4$\times$ the dense model's parameters, about 60\% at 10$\times$ and about 80\% at 40$\times$. At 1B the limit is a 1.87$\times$ dense-equivalent size, about 3.5$\times$ the training compute.
Engram's memory sweep covers a similar range of table sizes (about 0.3B to 13B parameters on a 568M-active MoE, roughly 0.6$\times$ to 23$\times$ its active parameters) and is log-linear over it~\cite{cheng2026engram}. Over that range our law is also close to log-linear; the saturation shows mainly beyond about 10$\times$, which only our 299M runs exceed (up to 42$\times$).

\begin{figure}[htbp]
\centering
\genfig[0.5\linewidth]{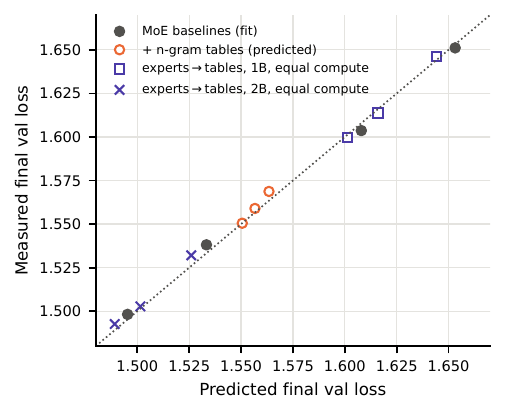}
\caption{Final validation loss of 1B and 2B MoE models vs.\ the law's prediction. Filled: the four models the expert term is fit on; hollow: predictions. The models that trade experts for tables (squares at 1B, crosses at 2B) stop at the all-expert model's training compute, 3.5--4.1\% fewer tokens; the law assumes equal tokens.}
\label{fig:moe-scaling-law}
\end{figure}

\paragraph{Experts or tables?}
On MoE backbones we add a term of the same form for the inactive expert parameters and fit only its two constants, on the four MoE models without tables (1B and 2B, 64 and 128 experts). Everything else is a prediction (\cref{fig:moe-scaling-law}). Adding 1--4B of n-gram tables to the 1B MoE is predicted within 0.005. Replacing 25--75\% of the experts with tables at the same total parameters and equal training compute is predicted within $-0.002$ to $+0.002$ at 1B and $+0.001$ to $+0.006$ at 2B.
The law also predicts the ordering of \cref{sec:abl-moe} at both sizes: of the three allocations, only keeping 75\% of the experts beats the all-expert model. This matches the optimum Engram found in its allocation sweep ($\rho\approx75$--80\%), although our law was fit on runs that did not vary the allocation.

\FloatBarrier
{}
\section{Why It Works: Ablations}
\label{sec:ablations}
We have shown that our particular configuration of N-gram PLE works well and is scalable. Here we try to elucidate why that is the case.
We systematically ablate each axis of our design, showing that all contribute to the overall improvement in validation loss.

We ablate three axes. The first is the number of sites at which the tables are read (\cref{sec:abl-many}). The second is the read-out: our per-channel gate against simpler forms such as Engram's, which scales one projected vector per token by a single scalar gate (\cref{sec:abl-readout}). The third is the keys: n-gram against token-only indexing, and how table parameters are split among orders, rows and width (\cref{sec:abl-keys-alloc}).

All runs use the 299M backbone unless stated.\footnote{The dense reference in this section, 1.8196, is an independent replicate of the main-table dense model (1.8205, \cref{tab:main_val_loss}) with the same seed.}

\subsection{Reading at Many Layers}
\label{sec:abl-many}
\subsubsection{How Many Sites? One Layer vs.\ Every Layer}
\label{sec:abl-sites}
Engram reads its memory at one or two layers, and the Qwen3.8-Flash-Next report finds that a single layer is sufficient~\cite{cheng2026engram,qwen2026qwen38next}.
We collapse the 22-site reference onto fewer layers while keeping the tables, the active parameters and the lookup bandwidth fixed: the per-site width grows so that width $\times$ sites stays constant (\cref{tab:sites}).
\begin{itemize}
\item One site, after the second layer (layer~1 in the table, which counts from 0), keeps 68\% of the gain over the dense model.
\item Two sites keep 86\%. Unlike in Qwen's report, a second site is not free: it improves loss by 0.019 at matched tables and active parameters.
\item Ten sites keep 96--98\%, within noise of all 22. This holds whether the ten sites are the ten MLP layers or ten of the twelve mixer layers (seven Mamba-2 and three attention), so the number of sites matters, not their placement.
\end{itemize}
An input-layer n-gram embedding, which has no site inside the network, recovers 46\% (\cref{sec:abl-site}).
\Cref{sec:abl-depth} shows the same saturation from the width side.

\begin{table}[t]
\centering
\small
\caption{Number of sites at 1.51B total parameters (299M); same tables and read-out, $\Delta$ vs.\ all 22 sites in parentheses.}
\label{tab:sites}
\begin{tabular}{clrrl}
\toprule
Sites & Layers & $D$ per site & Active & Val loss \\
\midrule
1 & \{1\} & 6080 & 313.6M & 1.7482 (+0.0342) \\
1 & \{1\} & 1536 & 303.1M & 1.7593 (+0.0453) \\
1 & \{1\} & 276 & 300.2M & 1.7695 (+0.0555) \\
2 & \{1, 10\} & 3040 & 313.6M & 1.7291 (+0.0151) \\
10 & MLP layers & 608 & 313.6M & 1.7158 (+0.0018) \\
10 & mixer layers (7 Mamba-2, 3 attention) & 608 & 313.6M & 1.7178 (+0.0038) \\
22 & all & 276 & 313.6M & 1.7140 \\
\bottomrule
\end{tabular}
\end{table}
{}

\subsubsection{Depth vs.\ Width of the PLE Read-out}
\label{sec:abl-depth}
\Cref{tab:depth_width} spreads the same 1.51B of parameters over fewer read-out sites in two ways.
\begin{itemize}
\item \textbf{Wider sites:} if each remaining site becomes wider, so that active parameters, lookup bandwidth and rows stay fixed, nothing is lost down to about ten sites. Eleven sites at twice the width match 22 sites within 0.001. Below ten the cost grows, to 0.015 at two sites and 0.034 at one.
\item \textbf{More rows:} if the sites keep their width and the freed parameters become hashed rows, sites at half the layers cost 0.010 and at a quarter of them 0.018. The extra rows do not buy back the lost per-key width.
\end{itemize}

\begin{table}[t]
\centering
\small
\caption{Depth vs.\ width of the PLE read-out at 1.51B total parameters (299M). Top: fewer sites, each wider, so active parameters and table rows stay fixed. Bottom: fewer sites at the same width, freed parameters moved to hashed rows. $\Delta$ vs.\ 22 sites in parentheses.}
\label{tab:depth_width}
\begin{tabular}{rlrlrl}
\toprule
Sites & Layers & $D$ per site & Rows & Active & Val loss \\
\midrule
\multicolumn{6}{l}{\emph{same active (width compensates)}} \\
22 & all & 276 & 1$\times$ & 313.6M & 1.7140 \\
11 & odd & 552 & 1$\times$ & 313.6M & 1.7146 (+0.0006) \\
10 & MLP & 608 & $\approx$1$\times$ & 313.6M & 1.7158 (+0.0018) \\
2 & \{1, 10\} & 3040 & $\approx$1$\times$ & 313.6M & 1.7291 (+0.0151) \\
1 & \{1\} & 6080 & 1$\times$ & 313.6M & 1.7482 (+0.0342) \\
\midrule
\multicolumn{6}{l}{\emph{fewer sites (rows compensate)}} \\
11 & odd & 276 & 2.6$\times$ & 306.6M & 1.7236 (+0.0095) \\
6 & 1,5,...,21 & 276 & 5.2$\times$ & 303.4M & 1.7325 (+0.0185) \\
\bottomrule
\end{tabular}
\end{table}
{}

\subsection{The Read-out}
\label{sec:abl-readout}
\subsubsection{Injection Form at Fixed Keys and Tables}
\label{sec:abl-form}
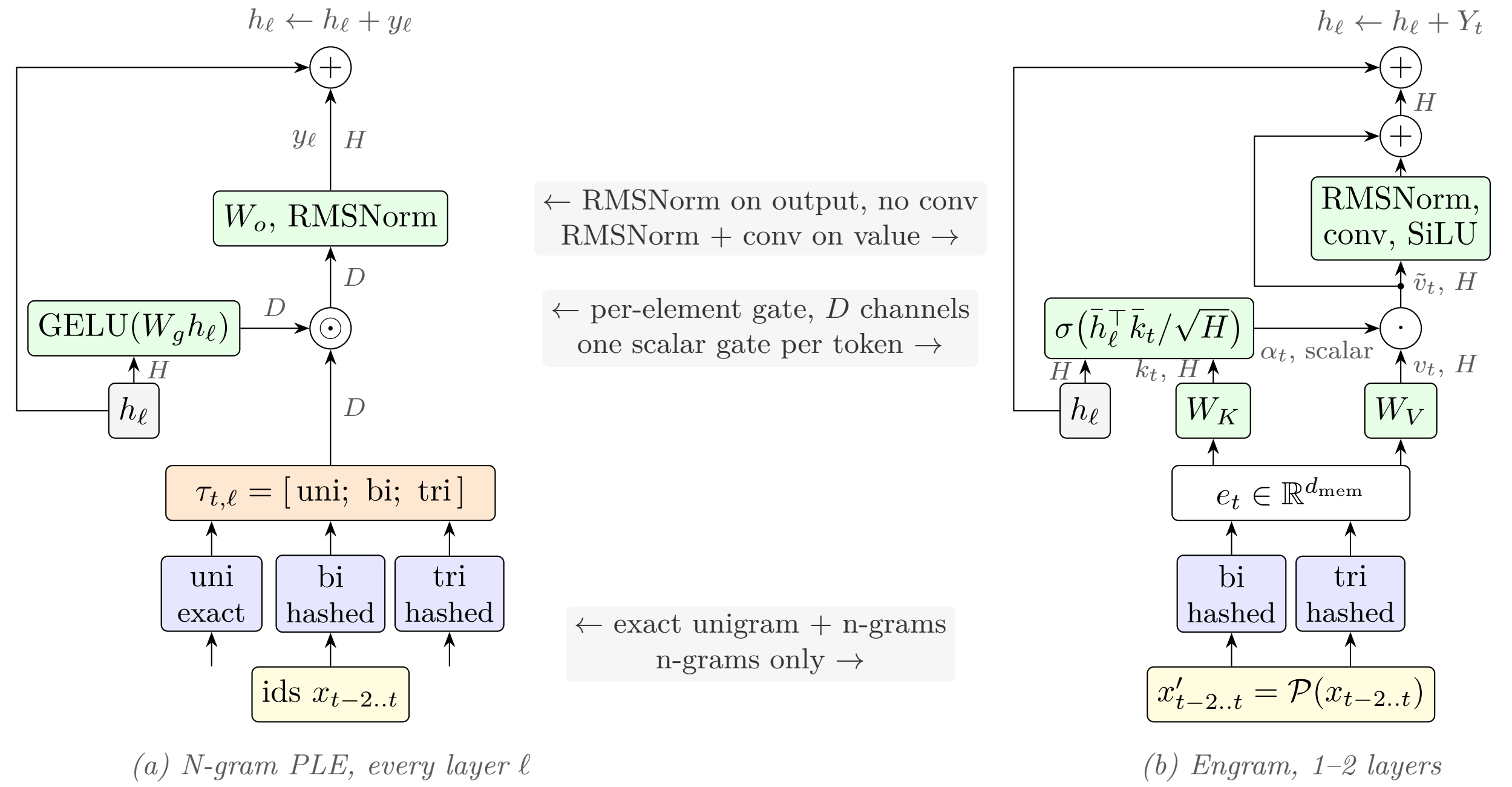
\begin{figure*}[t]
\centering
\begin{tikzpicture}[
  font=\small,
  >=Stealth,
  blk/.style={draw, rounded corners=2pt, minimum height=6mm, inner sep=3pt, align=center},
  tab/.style={blk, fill=blue!10, minimum width=11mm},
  op/.style={draw, circle, inner sep=0.5pt, minimum size=4.5mm},
  lin/.style={blk, fill=green!10},
  lab/.style={font=\footnotesize\itshape, text=gray!70!black},
  shp/.style={font=\scriptsize, text=gray!70!black},
  call/.style={font=\footnotesize, align=center, text=black!80, fill=gray!7, rounded corners=2pt, inner sep=2.5pt},
]
\node[blk, fill=yellow!15] (ltok) at (0.8,-1.0) {ids $x_{t-2..t}$};
\node[tab] (luni) at (-0.5,0.1) {uni\\[-1pt]{\footnotesize exact}};
\node[tab] (lbi) at (0.8,0.1) {bi\\[-1pt]{\footnotesize hashed}};
\node[tab] (ltri) at (2.1,0.1) {tri\\[-1pt]{\footnotesize hashed}};
\node[blk, fill=orange!18, minimum width=36mm] (lp) at (0.8,1.2) {$\tau_{t,\ell}=[\,\text{uni};\ \text{bi};\ \text{tri}\,]$};
\node[blk, fill=gray!8] (lh) at (-1.35,2.1) {$h_\ell$};
\node[lin] (lwg) at (-1.35,3.0) {$\mathrm{GELU}(W_g h_\ell)$};
\node[op] (lmul) at (0.8,3.0) {$\odot$};
\node[lin] (lwo) at (0.8,4.2) {$W_o$, RMSNorm};
\node[op] (lout) at (0.8,5.85) {$+$};
\node[lab, anchor=south] at (lout.north) {$h_\ell \leftarrow h_\ell + y_\ell$};
\draw[->] (ltok.north -| luni) -- (luni);
\draw[->] (ltok) -- (lbi);
\draw[->] (ltok.north -| ltri) -- (ltri);
\foreach \n in {luni,lbi,ltri} {\draw[->] (\n) -- (\n |- lp.south);}
\draw[->] (lp) -- node[shp, right] {$D$} (lmul);
\draw[->] (lh) -- node[shp, right] {$H$} (lwg);
\draw[->] (lwg) -- node[shp, above] {$D$} (lmul);
\draw[->] (lmul) -- node[shp, right] {$D$} (lwo);
\draw[->] (lwo) -- node[shp, right] {$H$} node[lab, left] {$y_\ell$} (lout);
\draw[->] (lh.west) -- ++(-1.0,0) |- (lout.west);
\node[lab, anchor=north] at (0.8,-1.5) {(a) N-gram PLE, every layer $\ell$};

\begin{scope}[xshift=5.5cm]
\node[call] at (0,-0.45) {$\leftarrow$ exact unigram + n-grams\\ n-grams only $\rightarrow$};
\node[call] at (0,3.0) {$\leftarrow$ per-element gate, $D$ channels\\ one scalar gate per token $\rightarrow$};
\node[call] at (0,4.2) {$\leftarrow$ RMSNorm on output, no conv\\ RMSNorm + conv on value $\rightarrow$};
\end{scope}

\begin{scope}[xshift=10.75cm]
\node[blk, fill=yellow!15] (rtok) at (0.55,-1.0) {$x'_{t-2..t}=\mathcal{P}(x_{t-2..t})$};
\node[tab] (rbi) at (-0.1,0.1) {bi\\[-1pt]{\footnotesize hashed}};
\node[tab] (rtri) at (1.2,0.1) {tri\\[-1pt]{\footnotesize hashed}};
\node[blk, minimum width=26mm] (re) at (0.55,1.2) {$e_t\in\mathbb{R}^{d_\mathrm{mem}}$};
\node[lin] (rwk) at (-0.3,2.1) {$W_K$};
\node[lin] (rwv) at (1.75,2.1) {$W_V$};
\node[blk, fill=gray!8] (rh) at (-1.7,2.1) {$h_\ell$};
\node[lin] (rg) at (-1.0,3.0) {$\sigma\big(\bar h_\ell^{\top}\bar k_t/\sqrt{H}\big)$};
\node[op] (rmul) at (1.75,3.0) {$\cdot$};
\node[lin] (rconv) at (1.75,4.2) {RMSNorm,\\[-1pt]conv, SiLU};
\node[op] (rskip) at (1.75,5.1) {$+$};
\node[op] (rout) at (1.75,5.85) {$+$};
\node[lab, anchor=south] at (rout.north) {$h_\ell \leftarrow h_\ell + Y_t$};
\draw[->] (rtok.north -| rbi) -- (rbi);
\draw[->] (rtok.north -| rtri) -- (rtri);
\foreach \n in {rbi,rtri} {\draw[->] (\n) -- (\n |- re.south);}
\draw[->] (re.north -| rwk) -- (rwk);
\draw[->] (re.north -| rwv) -- (rwv);
\draw[->] (rwk) -- node[shp, left] {$k_t$, $H$} (rwk |- rg.south);
\draw[->] (rh) -- node[shp, left] {$H$} (rh |- rg.south);
\draw[->] (rwv) -- node[shp, right] {$v_t$, $H$} (rmul);
\draw[->] (rg) -- node[shp, below] {$\alpha_t$, scalar} (rmul);
\coordinate (rbr) at ($(rmul.north)!0.45!(rconv.south)$);
\draw[->] (rmul) -- node[shp, right] {$\tilde v_t$, $H$} (rconv);
\draw[->] (rbr) -- ++(-1.6,0) |- (rskip.west);
\fill (rbr) circle (1pt);
\draw[->] (rconv) -- (rskip);
\draw[->] (rskip) -- node[shp, right] {$H$} (rout);
\draw[->] (rh.west) -- ++(-0.5,0) |- (rout.west);
\node[lab, anchor=north] at (0.55,-1.5) {(b) Engram, 1--2 layers};
\end{scope}
\end{tikzpicture}
\caption{Read-out at one site. (a) N-gram PLE gates the concatenated per-layer slice $\tau_{t,\ell}$ per channel with $\mathrm{GELU}(W_g h_\ell)$, projects it to the hidden width and normalizes the output. (b) Engram gates a value projection of its memory with one scalar per token, then applies RMSNorm, a short causal convolution and SiLU with a residual branch. $\bar x$ denotes $\mathrm{RMSNorm}(x)$. Both hash n-gram keys over the compressed vocabulary $\mathcal{P}$; N-gram PLE's unigram slot uses raw ids. The context path of N-gram PLE is omitted.}
\label{fig:readout_compare}
\end{figure*}

We hold the keys, the tables and the 22 sites fixed, turn the context path off, and move the read-out step by step from ours to Engram's (\cref{tab:readout}).
\Cref{fig:readout_compare} shows the two read-outs side by side.
\begin{itemize}
\item \textbf{Hidden-state gate:} removing it costs 0.029, about a quarter of N-gram PLE's gain over the dense model, and twice what the gate is worth without tables.
\item \textbf{Scalar gate:} Engram's similarity gate recovers only 0.004 of that loss.
\item \textbf{Output norm and convolution:} dropping the output RMSNorm helps Engram's form slightly ($-0.003$). Its short convolution has no effect, consistent with Engram calling it marginal~\cite{cheng2026engram}.
\end{itemize}
The full Engram read-out is 0.022 worse than ours at 22 sites and 0.026 worse at two sites (1.7555 vs.\ 1.7291 in \cref{tab:sites}, where our two-site read-out also keeps its context path), so read-out form and number of sites act roughly additively.

\begin{table}[t]
\centering
\small
\caption{Read-out ablation from N-gram PLE to Engram's form on identical tables (299M; context path off; $\Delta$ vs.\ the first row, our read-out without the context path, in parentheses). $\alpha$ is Engram's scalar similarity gate.}
\label{tab:readout}
\begin{tabular}{lcrl}
\toprule
Read-out & Sites & Active & Val loss \\
\midrule
$\mathrm{RMSNorm}(W_o[\mathrm{GELU}(W_g h)\odot \tau])$ (ours, without context path) & 22 & 308.9M & 1.7167 \\
$\mathrm{RMSNorm}(W_o \tau)$ (ungated) & 22 & 304.3M & 1.7457 (+0.0290) \\
$\alpha\,\mathrm{RMSNorm}(W_o \tau)$ (Engram scalar gate) & 22 & 309.0M & 1.7417 (+0.0250) \\
$\alpha\,W_o \tau$ (no output norm) & 22 & 309.0M & 1.7386 (+0.0219) \\
$\alpha\,W_o \tau$ + conv (Engram form) & 22 & 309.0M & 1.7391 (+0.0224) \\
$\alpha\,W_o \tau$ + conv (Engram form) & 2 & 308.9M & 1.7555 (+0.0388) \\
\bottomrule
\end{tabular}
\end{table}
{}
{}

\subsubsection{Where Should the N-gram Tables Enter the Network?}
\label{sec:abl-site}
We fix the keys and the table parameters and vary where the tables enter and how they are read (\cref{tab:injection_site}; 299M backbone, 300--315M active : 1.51B total).
Averaging the n-gram embeddings into the input embedding, as in LongCat's N-gram Embedding~\cite{liu2026longcat}, recovers 46\% of N-gram PLE's gain over the dense model.
LongCat's embedding amplification adds only 0.003 here.
LongCat's per-layer variant, which places the tables in the feed-forward up-projection at ten layers, is worse still (1.778 vs.\ 1.771).
This reproduces LongCat's observation that its per-layer variant does not beat the input-layer one.

A $2{\times}2$ factorial separates the two ways that variant differs from N-gram PLE: the unigram embedding and the injection form.
At ten sites, replacing the up-projection injection with our gated residual read-out removes 0.053 of the 0.062 gap, about 85\%.
Replacing LongCat's full-width per-layer unigram embedding with our exact unigram slot removes the rest.
Per-layer injection is not what holds LongCat's variant back; its read-out is.

\begin{table}[t]
\centering
\small
\caption{Where n-gram tables enter and how they are read out (299M; 1.51B total parameters; $\Delta$ vs.\ 22-site N-gram PLE in parentheses).}
\label{tab:injection_site}
\resizebox{\linewidth}{!}{
\begin{tabular}{lllcrl}
\toprule
Method & Unigram & Injection & Sites & Active & Val loss \\
\midrule
N-gram PLE (ours) & exact slot (concat) & gated residual & 22 & 313.6M & 1.7140 \\
N-gram PLE (ours) & exact slot (concat) & gated residual & 10 & 313.6M & 1.7158 (+0.0018) \\
LongCat unigram & full-width $E_0^{(\ell)}$ (averaged) & gated residual & 22 & 315.3M & 1.7315 (+0.0175) \\
LongCat injection & exact slot (concat) & FFN up-proj & 10 & 313.6M & 1.7687 (+0.0547) \\
LongCat PLNE & full-width $E_0^{(\ell)}$ (averaged) & FFN up-proj & 10 & 313.5M & 1.7775 (+0.0635) \\
Input-layer NE (LongCat) & shared $E_0$ (averaged) & input embedding + LN & 0 & 300.2M & 1.7712 (+0.0572) \\
Input-layer NE (LongCat) & shared $E_0$ (averaged) & input embedding & 0 & 300.2M & 1.7740 (+0.0600) \\
\midrule
Dense & -- & -- & -- & 299.6M & 1.8196 (+0.1056) \\
\bottomrule
\end{tabular}}
\end{table}
{}

\subsubsection{How Much of the Gain Is Re-injection Machinery?}
\label{sec:abl-machinery}
\begin{figure}[t]
\centering
\genfig{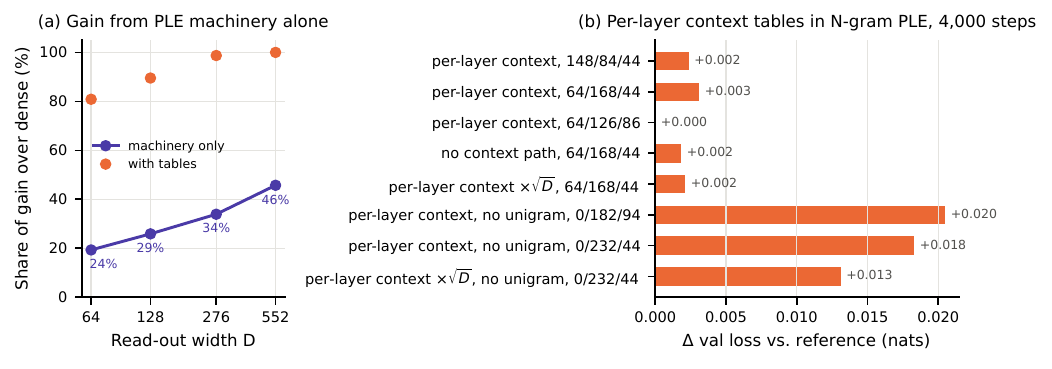}
\caption{Context-path ablations (299M). (b) Per-layer token tables in place of the shared context path, at 4{,}000 steps; numbers are the unigram/bigram/trigram slot widths, and $\Delta$ is vs.\ N-gram PLE with the shared context path. All runs in \cref{tab:ctx}.}
\label{fig:ctx}
\end{figure}

PLE's read-out adds dense projections $W_g$ and $W_o$, about $2HD$ parameters per layer ($3HD$ with the context projection $W_c$), so some of the gain could come from extra active compute rather than from the tables.
We separate the two by training the same read-out without tables, fed only by the context path, at widths $D=64$ to $552$ (\cref{fig:ctx}a).
\begin{itemize}
\item Without tables, loss falls by about 0.010 per doubling of $D$.
\item At the same width, the machinery alone provides 24, 29, 34 and 46\% of the gain that the model with tables achieves at $D=64$, 128, 276 and 552.
\item At our default $D=276$, two-thirds of the gain therefore comes from the tables.
\item The context path re-injects the input token embedding, a wide per-token signal shared by all layers. At $D=276$ it gains 0.036 on its own, the per-layer tables without it gain 0.104, and both together 0.106. On top of the tables, the context path adds only 0.001--0.002, so the narrow per-layer tables subsume almost all of what the wide embedding provides (\cref{tab:ctx}).
\item An MLP with the same parameters that reads the hidden state, without re-injecting a token embedding, is worth only its dense-parameter value. At $D=276$ (14M parameters) it gains 0.019, about as much as widening the dense model's MLPs by the same 14M parameters (0.017, mean of two seeds). At $D=64$ (3.3M parameters) it gains 0.004, against 0.021 for the table-free read-out of the same size fed by the token's context path, about 5$\times$ the value of the same number of dense parameters. Re-injecting a token-indexed signal is the mechanism, not the added parameters.
\end{itemize}
With tables, widening beyond $D=276$ buys little: 0.0014 for twice the width at fixed total parameters, which also leaves fewer hashed rows.

\subsection{Keys and Table Allocation}
\label{sec:abl-keys-alloc}
\subsubsection{Do N-gram Keys Matter, or Just Per-Layer Tables?}
\label{sec:abl-keys}
Per-layer tables keyed by the current token alone are already a scaling axis~\cite{gemma3n,yang2026jtok}.
At the same table parameters, keying them by n-grams lowers loss further at every dense scale (\cref{tab:main_val_loss}). At 299M with 305M active : 605M total, plain PLE reaches 1.7745 and N-gram PLE 1.7532.
The same holds on the MoE backbone of \cref{sec:moe-equal}: with 1B of tables added to the 128-expert model, n-gram keys are worth 0.011 over unigram keys (\cref{tab:moe_tables}).
Evaluation-time ablations show where the value sits (\cref{tab:per_order}). The bigram slot carries little norm but much of the loss reduction, while the trigram slot is limited by hash collisions.
N-gram keys also change how the tables can grow. A token-keyed table has one row per vocabulary entry, so it grows only by width, which adds active parameters and bytes read per token. Hashed n-gram tables grow by rows at fixed active parameters and fixed bytes per token; at 299M, 16$\times$ the rows lower loss by 0.040 (\cref{sec:abl-alloc}).

Growing the token-keyed tables instead does not close the gap: plain PLE widened to the same 1.51B total parameters reaches 1.7354, 0.020 behind an N-gram PLE reference trained in the same later batch (1.7151), and 0.031 behind when its active parameters are held fixed (\cref{sec:scaling299}).

\subsubsection{N-gram Orders, Hash Heads, and the Unigram Slot}
\label{sec:abl-orders}
Within the 299M configuration the defaults are hard to improve on (\cref{tab:misc}).
\begin{itemize}
\item Adding 4-grams at the same width and total parameters is neutral ($+0.0003$), matching Engram's observation that 4-grams do not help at a fixed budget.
\item Replacing the trigram with a skip-gram, $(t{-}2,t)$ or $(t{-}3,t{-}1,t)$, is slightly worse ($+0.002$ and $+0.003$).
\item Dropping the unigram slot and moving its parameters to bigram rows costs 0.003.
\item Dropping the sites in the first two layers, which the serving prototype leaves without PLE so the lookup can overlap them, costs 0.002 (1.7159 vs.\ 1.7140). Adding those two sites back with keys lagged by two tokens, whose rows could be fetched a step early, recovers none of it (1.7161).
\item The number of hash heads per order has a weak impact at the tested scale: with 1, 2, 4 or 8 heads at the same width and total parameters, loss stays within 0.002 (1.7142--1.7162).
\end{itemize}

Computing the n-gram keys over the compressed vocabulary (\cref{sec:method}) is worth 0.001--0.003 on the 1B MoE at the settings of \cref{tab:moe_alloc}, equal compute and $D{=}104$ (1.6137 vs.\ 1.6150 with raw token ids at $\rho=0.5$).

\subsubsection{Allocating Table Parameters: Rows, Width, and Sites}
\label{sec:abl-alloc}
\begin{figure}[t]
\centering
\genfig{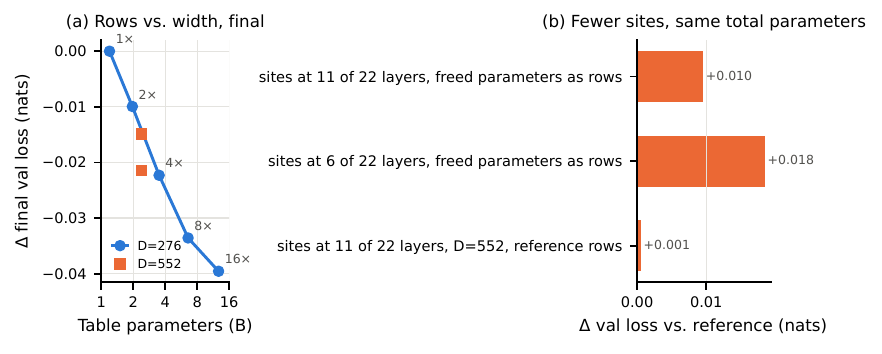}
\caption{Table-parameter allocation (299M, final loss). (a) Hashed rows at fixed width $D{=}276$ (circles; 1$\times$ to 16$\times$ the reference rows), and wider $D{=}552$ tables read out at rank 160 or 64 (squares). (b) The same total parameters spread over fewer sites. All runs in \cref{tab:width}.}
\label{fig:width}
\end{figure}

At fixed width $D=276$, multiplying the hashed rows by 2, 4, 8 and 16 lowers loss by 0.010, 0.022, 0.034 and 0.040 at 299M (\cref{fig:width}a). The gains flatten past about 8$\times$.
Wider tables are more parameter-efficient: a factored $D=552$ read-out (rank 160) reaches the quality of 4$\times$ rows with 0.68$\times$ the table parameters.
Spreading the same tables over fewer sites costs loss (\cref{fig:width}b), which \cref{sec:abl-depth} examines.

In shorter exploratory runs we also tried two ways to obtain a wider read-out without storing more per-key dimensions, and neither trended better than the narrower per-layer tables (\cref{tab:width}):
\begin{itemize}
\item \textbf{Up-projecting the table entry:} a learned per-layer matrix maps the $D=276$ entries to $D=552$ before the read-out. It stays well behind true $D=552$ tables: a linear map cannot add per-key information.
\item \textbf{One table shared by all layers:} a single wide table is read by all 22 sites, each with its own read-out, and the freed parameters become extra hashed rows. It is no better than the narrow per-layer tables, and well behind per-layer tables of the same width.
\end{itemize}

{}
\section{Inference Cost with Host-Tiered Tables}
\label{sec:inference}
Our embedding tables are large, and N-gram PLE reads more table data per token than Engram: 7.3\,KB vs.\ 0.5\,KB for a 1B dense model with the same total parameters (FP8 table rows). We therefore investigated whether I/O becomes a bottleneck for inference.
We added N-gram PLE modules to well-known public model architectures to get realistic performance numbers. We did not train N-gram PLE for these models: all weights, including the tables, are random, and we report throughput and I/O only, which do not depend on the weight values. Model quality is not measured in these runs.
The table lookups are driven by real text: each request reads its own window of the WikiText-103 training set, so cache hit rates and SSD reads reflect real token and n-gram statistics rather than repeated prompts. WikiText is encyclopedic text from a single domain, and hit rates on mixed chat or code traffic may differ.

We implemented N-gram PLE serving in vLLM. Our first model is Qwen3.5-27B (64 layers, W4A16) on one H100 with enterprise NVMe storage (RAID0).
N-gram PLE is applied at 62 layers ($D{=}698$, packed layout of \cref{sec:systems}). The first two layers have no PLE, which leaves time to fetch a step's rows before they are needed.
The tables have 27B (1:1) or 108B (1:4) parameters in FP8, either held entirely in CPU memory or served from SSD behind a 26\,GB DRAM page cache.
The lookup is either serial, before the forward pass, or pipelined: the host resolves the rows while the GPU runs the two PLE-free layers, and the first PLE layer waits for them inside the CUDA graph.
\Cref{tab:inference} compares each configuration with the same backbone without PLE.

\begin{table}[t]
\centering
\small
\caption{Serving cost of N-gram PLE on one H100 (Qwen3.5-27B, W4A16). Decode is steady-state time per step; changes vs.\ no PLE in parentheses. ``Compute only'' runs the PLE read-outs with no host traffic. The B=8 column varies by about $\pm$0.5\,ms between runs.}
\label{tab:inference}
\resizebox{\linewidth}{!}{
\begin{tabular}{lrrrr}
\toprule
 & & \multicolumn{3}{c}{Decode ms/step} \\
\cmidrule(lr){3-5}
Configuration & Prefill tok/s & B=1 & B=8 & B=32 \\
\midrule
No PLE & 11944 & 10.39 & 11.57 & 14.95 \\
PLE, compute only & 11676 ($-$2.2\%) & 11.61 (+1.22) & 12.79 (+1.22) & 16.25 (+1.30) \\
27B in CPU memory, serial lookup & 11439 ($-$4.2\%) & 11.81 (+1.42) & 13.18 (+1.61) & 16.75 (+1.80) \\
108B in CPU memory, serial lookup & 11467 ($-$4.0\%) & 11.81 (+1.42) & 12.55 (+0.98) & 16.91 (+1.96) \\
108B on SSD, serial lookup & 11409 ($-$4.5\%) & 12.09 (+1.70) & 13.23 (+1.66) & 16.90 (+1.95) \\
108B on SSD, pipelined lookup & 11586 ($-$3.0\%) & 11.64 (+1.25) & 12.89 (+1.32) & 16.27 (+1.32) \\
\bottomrule
\end{tabular}}
\end{table}

\begin{table}[tp]
\centering
\small
\caption{Serving cost of N-gram PLE for Nemotron~3 Super (120B total, 12B active, FP8) on 8$\times$H100 with tensor parallelism. Decode is steady-state time per step; changes vs.\ no PLE in parentheses. ``I/O only'' runs the full lookup path but skips the read-out compute; ``compute only'' runs the read-outs with no host traffic. All rows are from one run on the same node. Full results in \cref{tab:inference-super-full}.}
\label{tab:inference-super}
\resizebox{\linewidth}{!}{
\begin{tabular}{lrrrr}
\toprule
 & & \multicolumn{3}{c}{Decode ms/step} \\
\cmidrule(lr){3-5}
Configuration & Prefill tok/s & B=1 & B=32 & B=128 \\
\midrule
No PLE & 55212 & 5.92 & 10.42 & 15.32 \\
PLE, compute only & 46523 ($-$16\%) & 7.75 (+1.83) & 12.52 (+2.10) & 17.45 (+2.13) \\
51B in CPU memory, I/O only & 52429 ($-$5\%) & 5.88 ($-$0.04) & 10.62 (+0.20) & 15.88 (+0.56) \\
51B on SSD, I/O only & 48081 ($-$13\%) & 5.88 ($-$0.03) & 10.82 (+0.40) & 16.66 (+1.34) \\
51B in CPU memory, pipelined lookup & 44725 ($-$19\%) & 7.76 (+1.84) & 12.61 (+2.19) & 17.98 (+2.66) \\
51B on SSD, pipelined lookup & 41922 ($-$24\%) & 7.77 (+1.86) & 12.81 (+2.39) & 18.78 (+3.46) \\
\bottomrule
\end{tabular}}
\end{table}

\begin{itemize}
\item \textbf{The memory hierarchy can be hidden.} With the pipelined lookup, serving the 108B table from SSD costs 3.0\% prefill throughput and 1.25--1.32\,ms per decode step. Its decode time is within 0.1\,ms of the compute-only configuration at every batch size, so the SSD and DRAM lookup is fully overlapped with the first two layers.
\item \textbf{The remaining cost is GPU compute.} It comes from the read-outs at 62 layers, which we have not yet fused into the backbone's kernels. A serial lookup adds a further 0.2--0.7\,ms per step.
\item \textbf{The SSD traffic is small.} With the cache, the SSD serves 5.3 random 4\,KiB reads per prompt token (250\,MB/s, mostly prefetched when a request is admitted) and 5.0--5.2 per decoded token (1.8, 13 and 39\,MB/s at B=1, 8 and 32). That is 0.6\% and at most 0.1\% of the drives' rated 41\,GB/s.
\item \textbf{Low-end SSD performance.} On a Windows PC with an RTX~5090, the same 108B table on a consumer SATA SSD costs 13\% prefill throughput and 2.6\,ms per decode step at B=1 with the pipelined lookup, and 16\% prefill throughput with the serial lookup (\cref{app:inference}). The SSD reads 65--70\,MB/s during prefill and at most 15\,MB/s during decode (B$\le$32). Because of limitations of our prototype, which runs in WSL2 there, the host path is slower on this PC than on the Linux server, and our lookup threads oversubscribe its 12 CPU threads, so the overlap does not hold beyond B=1. Relative to a consumer PCIe Gen3 M.2 drive (about 3.5\,GB/s), this traffic is about 2\% of the bandwidth during prefill and 0.4\% during decode; the SATA drive measured here reads 0.52\,GB/s.
\end{itemize}
\paragraph{A server-class MoE on eight GPUs.}
We also serve Nemotron~3 Super (120B total, 12B active; hybrid Mamba-2 / attention / MoE, 88 blocks) in FP8 with 8-way tensor parallelism on one 8$\times$H100 node (\cref{tab:inference-super}).
N-gram PLE is applied at 86 blocks with $D{=}1092$, and the 51B-parameter table sits on NVMe behind a 12\,GB DRAM cache.
One host store per node serves all eight GPUs.
\begin{itemize}
\item \textbf{Decode:} with the table on SSD, decode costs 1.9--3.5\,ms per step over the model without PLE. Running only the lookups, without the read-outs, adds at most 0.1\,ms up to B=8 and 0.4 and 1.3\,ms at B=32 and 128, so nearly all of the decode cost is the GPU compute of the 86 unfused read-outs.
\item \textbf{Prefill:} throughput drops 24\% with the table on SSD and 19\% with it in CPU memory. Each GPU copies one eighth of the rows from the host and the GPUs exchange them over NVLink. The lookups alone cost 13\% (SSD) and 5\% (CPU memory) and the unfused read-outs alone 16\%; together they cost less than the sum, because the two partly overlap.
\item \textbf{SSD:} the 12\,GB cache, 23\% of the table, serves 96\% of page lookups during prefill. The SSD reads 1.3\,GB/s during prefill and 6--173\,MB/s during decode (B=1 to 128; \cref{app:inference}): 3\% and at most 0.4\% of the drives' rated 41\,GB/s.
\end{itemize}
Our tables are stored in FP8. Since 4-bit n-gram tables keep most of their gain~\cite{chung2026lowbit,han2026twobits}, quantizing the rows further would halve both the SSD traffic and the DRAM cache needed for the same hit rate.

Per-batch-size results, I/O characterization and device measurements are in \cref{app:inference}.
{}
\section{Analysis \& Future Work}
\label{sec:analysis}
 Our ablations have shown that PLE needs both per-token-id capacity (unigram width) and n-gram capacity. It can scale up further than prior embeddings, which were limited by few sites and their read-out.

 Why can per-layer embeddings scale further than prior approaches? An obvious angle is that per-layer tables incur some amount of redundancy and thus scaling is just another way of saying waste. Our analysis of trained tables (\cref{app:redundancy}) suggests values are not strongly redundant across layers.
 The experiments on the number of sites lead us to think that limitations in residual width or the dynamics across many layers might limit the gains seen with few but wide sites,
  although our data also makes it clear that not every single layer needs a site.

 The context path of the PLE block can be seen as a shared latent unigram embedding, which we show can be replaced with unigram width per layer. This costs very little in validation loss and removes the context projection $W_c$, a third of the PLE block's weights and matrix-multiply FLOPs. At 299M with $D=276$ that is 4.7M of 313.6M active parameters, about 2\% of the per-token matrix-multiply FLOPs (\cref{fig:arch_noctx}).

\paragraph{Where the gain comes from.}
A natural question is what type of tokens or contexts benefit from N-gram PLE. Our initial thesis was that rare tokens benefited from the unigram portion of the embedding due to sparse updates, and that tokens that appear in many different contexts benefited from the bigram and trigram hash tables.
To test this, we bucket 12.6M held-out validation positions of the 299M model by how often the target token, the input token and the bigram and trigram keys occur in the training data, and compare the per-token loss reduction against the dense model and against Engram.
The gain over the dense model is broad but relatively larger on rare contexts. At 299M the loss falls by 6.7\% for the rarest tenth of target tokens and by 4.0\% for the most frequent tenth, and trigrams never seen in training carry 26\% of the gain (\cref{app:gate-freq}). N-gram PLE's advantage over Engram is concentrated on rare input tokens, where it is 1.2--1.5$\times$ its average.
Thus we have surface-level evidence for the first half of our initial thesis, that rare tokens benefit most; this bucketing does not isolate the second half.

\paragraph{Future Work.}
While we have shown that N-gram PLE works well at sizes up to a 7B MoE model and that validation loss keeps improving up to tables about 40$\times$ the parameters of the base model (13B total parameters on the 299M model), we do not yet know how well it works at very large scales and how much of the benefit survives
supervised fine-tuning (SFT) and reinforcement learning (RL).

We made some attempts (not shown) at replacing n-gram indexing with indexing based on a simple embedding model. This did not prove fruitful, but might deserve further investigation. 

In general, the question of where the boundary between discrete token-based embeddings and ultra-fine-grained architectures like PEER~\cite{he2024peer} should be is unclear. Maybe the answer is that there is no clear boundary.
{}
\section{Related Work}
\label{sec:related}

N-gram PLE combines the read-out of per-layer embeddings with the keys of n-gram memories. \Cref{tab:design-space} compares the designs it builds on; the subsections below place them in the wider literature.

\begin{table}[t]
\centering
\small
\caption{Design space of token- and n-gram-indexed parameters. N-gram PLE keeps the Gemma 3n PLE read-out and changes only the keys. LongCat's PLE and PLNE instead substitute the embedding for the SwiGLU up-projection output (their Eq.~4--5), the same place where STEM injects its embeddings.}
\label{tab:design-space}
\begin{tabular}{lllll}
\toprule
Method & Keys & Unigram slot & Injection & Layers \\
\midrule
PLE (Gemma 3n) & token & per-layer table & gated residual & all \\
PLE as in LongCat & token & per-layer table & FFN up-proj & all \\
JTok & token & per-layer table & $\times$ MLP output & all \\
Over-Encoding / NE & 1--N-gram & shared $E_0$, averaged & input embedding & 0 \\
LongCat PLNE & 1--N-gram & per-layer, averaged & FFN up-proj & all \\
Engram & 2--3-gram & none & gated residual & 2 \\
STEM & token & per-layer table & FFN up-proj & subset \\
MeKi & token & per-layer table & gated residual & all \\
FactorEngram & 1--3-gram & exact slot & gated residual & 2 \\
\midrule
DeepSeek-V4.1-Flash & 2--4-gram & none & gated residual & 2 \\
LongCat-2.0 & 1--5-gram & shared $E_0$, averaged & input embedding & 0 \\
Qwen3.8-Flash-Next & n-gram & -- & gated residual & 1 \\
Gemma~4 (E2B/E4B) & token & per-layer table & gated residual & all \\
\midrule
N-gram PLE (ours) & 1--3-gram & exact slot, concat & gated residual & all \\
\bottomrule
\end{tabular}
\end{table}

\subsection{N-gram Language Models and Local Structure}
Modeling text through its local history goes back to Shannon's n-gram approximations of English~\cite{shannon1948}.
Count-based n-gram models dominated language modeling for decades. Their central difficulty was sparsity: most long n-grams are rare. That motivated backoff and smoothing~\cite{katz1987,kneser1995,chen1999smoothing}.
Scaled to web corpora, simple backoff models remained competitive in machine translation~\cite{brants2007}. Unbounded n-gram models over trillions of tokens are practical today~\cite{liu2024infinigram}, and much of a transformer's next-token behavior can be described by n-gram rules~\cite{nguyen2024ngram}.
Linguistically, a large share of text is formulaic: named entities, collocations and multiword expressions are largely retrieved whole rather than composed~\cite{erman2000idiom,constant2017mwe}.
N-gram frequencies are also heavily skewed~\cite{zipf1949,piantadosi2014zipf}.
Both properties matter for us. Local, stereotyped patterns are cheap to store as lookups, and Zipfian access makes such lookups cacheable (\cref{sec:systems}).

\subsection{Distributed, Subword and Hashed Embeddings}
Neural language models replaced counts with learned embeddings~\cite{bengio2003,mikolov2013word2vec}.
FastText represents a word as the sum of its character n-gram embeddings~\cite{bojanowski2017fasttext}. The n-gram vocabulary is unbounded, so it is hashed into a fixed number of buckets.
Feature hashing~\cite{weinberger2009hashing} and hash embeddings with several hash functions per key~\cite{svenstrup2017hash} make this trade between collisions and memory explicit.
Our hashed bigram and trigram tables use the same multi-head hashing.
Recommender systems face the same problem with categorical features of billions of IDs. Remedies there include multi-hash and compositional embeddings~\cite{shi2020compositional,coleman2023unified}, frequency-aware hashing~\cite{zhang2020doublehash}, table-free embedding generation~\cite{kang2021dhe} and shared memory layouts~\cite{desai2022robe}.

\subsection{Scaling the Vocabulary and the Input Embedding}
Larger vocabularies improve language models at fixed compute~\cite{tao2024vocab,takase2024vocab}. Several methods enlarge the effective vocabulary without growing the softmax:
\begin{itemize}
\item SuperBPE merges multi-word expressions into superword tokens~\cite{liu2025superbpe}.
\item Byte- and character-level models embed hashed local n-grams~\cite{clark2022canine,pagnoni2025blt}.
\item Speech recognizers have used n-gram lookup tables alongside a neural LM~\cite{huang2021lookup,feng2023lookup}.
\item N-Grammer adds n-gram embeddings built from a discrete latent representation~\cite{roy2022ngrammer}.
\item SCONE adds contextualized embeddings for frequent n-grams through an auxiliary model, aimed at inference~\cite{yu2025scone}.
\end{itemize}
Over-Encoding decouples the input vocabulary from the output vocabulary. It averages hashed n-gram embeddings into the token embedding and finds a log-linear gain with input vocabulary size~\cite{huang2025overtokenized}.
LongCat scales this input-layer n-gram embedding (NE) to over 30B parameters~\cite{liu2026longcat}. It identifies regimes where NE beats adding experts at equal total parameters, and finds that amplifying the embedding output (a $\sqrt{D}$ scale or LayerNorm, following~\cite{takase2023spike}) matters.
LongCat also tried a per-layer variant (PLNE), whose n-gram embedding replaces the FFN up-projection output in every layer. It was roughly on par with NE and was not adopted.
In \cref{sec:abl-site} we show that this outcome comes from the injection form, not from per-layer injection itself.

\subsection{Per-Layer Token-Indexed Parameters}
Per-Layer Embeddings (PLE) in Gemma~3n give every layer its own token-indexed table~\cite{gemma3n}. The table is read through a gated down-projection, element-wise mixing and an up-projection into the residual stream.
Our read-out is exactly this machinery. N-gram PLE changes the keys, not the read-out.
PLE has since shipped again in Gemma~4, whose small models keep 2.3--2.8B parameters in per-layer tables~\cite{gemma2026gemma4}, and those tables can be compressed sharply by sharing one code per token across layers~\cite{liu2026optic}.
STEM replaces the FFN up-projection with a token-indexed embedding in a subset of layers~\cite{sadhukhan2026stem}.
Large lookup layers~\cite{tseng2026l3} and RWKV-8's DeepEmbed~\cite{rwkv2025deepembed} likewise scale capacity through large token-indexed tables.
Mixture of Lookup Experts re-parameterizes trained experts into lookup tables for inference~\cite{jie2025mole}.
JTok gives each layer a normalized token-indexed vector that multiplies the MLP output, and JTok-M routes over several such tables~\cite{yang2026jtok}. It reports log-linear gains in table size and an iso-FLOP compute saving.
Several 2026 works revisit token-indexed tables at every layer:
\begin{itemize}
\item MeKi gives each layer a token table read through a gated projection, stores it in device ROM, and outperforms reproduced PLE and Engram baselines on-device~\cite{ding2026meki}.
\item TIDE mixes a few shared token banks into every layer through a per-layer router~\cite{jaiswal2026tide}.
\item MoVE and Memory Attention inject token-indexed vectors into the attention value stream~\cite{li2026move,kang2026memoryattention}.
\item X-GRAM hashes the token vocabulary by frequency, adds a short convolution, and finds injection at all layers clearly better than at any single layer~\cite{chen2026xgram}, in line with \cref{sec:abl-sites}.
\item STAPLE, from the authors of STEM, adds token embeddings to the FFN of pretrained models instead of replacing its up-projection, and serves the tables from host memory~\cite{sadhukhan2026staple}.
\end{itemize}
All of these index by the current token only. The exception is MoME's bigram baseline, a single hashed-bigram table shared across layers~\cite{li2026mome}. \Cref{sec:abl-keys} compares token-only with n-gram keys at matched table parameters.

\subsection{Conditional Memory: Engram and Memory Layers}
Product-key memories~\cite{lample2019pkm}, a million tiny experts~\cite{he2024peer}, ultra-sparse memories~\cite{huang2024ultramem,huang2025ultramemv2} and memory layers at scale~\cite{berges2025memory} all add large, sparsely accessed key--value stores whose retrieval depends on the hidden state.
Retrieval-augmented models instead consult an external, non-parametric store~\cite{guu2020realm,borgeaud2022retro}.
Engram~\cite{cheng2026engram} is closest to our work. It hashes the bigram and trigram ending at the current token (no unigram slot) with several heads per order and normalizes tokens before hashing. A scalar gate, computed from the similarity between the hidden state and a key projection of the memory, scales a value projection, followed by a short causal convolution.
Engram is inserted at one or two layers (layers 2 and 15 of 30 in its 27B model). At fixed total parameters it beats an MoE baseline, with a U-shaped optimum when trading experts for memory.
Because addresses depend only on input tokens, Engram prefetches its rows from host memory while the preceding layers compute. We use the same property with an SSD tier (\cref{sec:inference}).
We differ from Engram in four ways:
\begin{itemize}
\item we keep an exact unigram slot, as FactorEngram later did;
\item the read-out is a per-element gate inside a down/up projection rather than a scalar gate;
\item we inject at many layers instead of one or two (\cref{sec:abl-sites});
\item all layers share one hash, so a key's rows for every layer are stored, and prefetched, together.
\end{itemize}
\Cref{sec:abl-form} ablates the read-out step by step from our form to Engram's.
Follow-ups refine Engram's keys and read-out:
\begin{itemize}
\item FactorEngram adds an exact unigram slot and gates each component of a factorized memory separately, and finds that both changes matter~\cite{yang2026factorengram}.
\item TN-gram shares a low-rank factorization across the per-order tables~\cite{zhou2026tngram}.
\item Memory Grafting fills the table with hidden states of a frozen donor model~\cite{cheng2026grafting}.
\item A collision-free tier for frequent n-grams does not help at equal parameters~\cite{lin2026hottier}, consistent with our finding that the number of hash heads does not matter (\cref{sec:abl-orders}).
\item COUNT builds training-free n-gram tables from counts held in host memory~\cite{magnusson2026count}.
\end{itemize}

\subsection{N-gram Memory in Production Models}
Hashed n-gram memory has since shipped at frontier scale. DeepSeek-V4.1-Flash uses Engram modules at two layers~\cite{deepseek2026v41flash}, LongCat-2.0 an input-layer NE~\cite{longcat2026v2}, and Qwen3.8-Flash-Next a single Engram-style layer~\cite{qwen2026qwen38next}.
All three inject at one or two sites. Qwen reports that a single site at fixed table parameters is as good as two.\footnote{Qwen's released configuration and serving code call this single-site module ``PLE'' (\texttt{ple\_layer\_ids}). It follows Engram's design and is unrelated to Gemma's per-layer read-out, which N-gram PLE builds on.} X-GRAM reports the opposite trend for token-indexed tables~\cite{chen2026xgram}.
\Cref{sec:abl-sites} revisits this claim with many sites and finds a clear gain from more sites.

\subsection{Mixture-of-Experts and Sparsity Allocation}
MoE layers decouple parameters from compute by routing each token to a few experts~\cite{shazeer2017moe,lepikhin2021gshard,fedus2022switch,du2022glam}. Fine-grained and shared experts improve their efficiency~\cite{dai2024deepseekmoe,deepseek2024v3}.
Scaling laws for dense~\cite{kaplan2020scaling,hoffmann2022chinchilla} and sparse~\cite{krajewski2024finegrained,abnar2025sparsity} models show diminishing returns from added sparsity. That is one motivation for a second sparse axis indexed by the input.
Engram, LongCat and Qwen all study how to split a sparse budget between experts and lookup tables. \Cref{sec:abl-moe} repeats this allocation for N-gram PLE on an MoE backbone.

\subsection{Serving Token-Indexed Parameters from Host Memory and Storage}
Because their addresses are known from the input tokens, token-indexed tables can live below accelerator memory.
\begin{itemize}
\item Engram and DeepSeek-V4.1-Flash prefetch rows from host DRAM~\cite{cheng2026engram,deepseek2026v41flash}, and vLLM serves DeepSeek's and Qwen's tables from pinned host memory and, for Qwen, directly from disk~\cite{vllm2026engram}.
\item STAPLE trains and serves token tables from host DRAM with a small GPU cache of frequent rows~\cite{sadhukhan2026staple}. CXL memory pooling~\cite{ma2026cxl} and SSD-backed memory with predictive prefetch~\cite{ma2026tfengram} push the tables further down the hierarchy.
\item An industry analysis finds SSD offload of DeepSeek's Engram tables uneconomical compared with DRAM~\cite{semianalysis2026engram}. Our packed per-key layout (\cref{sec:systems}) targets exactly this case (\cref{sec:inference}).
\item The tables also compress well: 4-bit~\cite{chung2026lowbit} and 2-bit~\cite{han2026twobits} n-gram tables keep most of their gain, and gate-guided precision fetches extra bits only for heavily weighted lookups~\cite{chen2026gaterq}.
\end{itemize}

\subsection{Where Transformers Store Knowledge}
Feed-forward layers act as key--value memories~\cite{geva2021ffn}. Individual neurons and mid-layer MLPs can be located and edited to change stored facts~\cite{dai2022knowledge,meng2022rome,meng2023memit}.
Because they are addressed by the input, token-indexed tables are also a separately editable component: production n-gram memories have been used for knowledge editing~\cite{cai2026engramedit} and continual learning with little drift in the backbone~\cite{wu2026drift}, and conversely as a backdoor surface~\cite{fogel2026badengram}.
N-gram PLE can be read in these terms: the looked-up row sets per-key gains on $D$ gated neurons whose input and output directions are shared across keys (\cref{sec:readout}).
{}
\section{Conclusion}
\label{sec:conclusion}

We introduce N-gram per-layer embeddings and show that they can improve both validation loss and downstream benchmark results over prior embeddings, for models ranging from a dense 299M model to a 1B MoE model.
 We also show that in MoE models of up to 7B total parameters, moving 25\% of the expert
  parameters into tables gives downstream benchmark averages comparable to the all-expert model's.

 Our ablations show that models need both per-token-id and n-gram table capacity and that the gated read-out gives better results than the alternatives.

Our prototype inference results indicate that N-gram PLE can be served from SSD with only a very small hit to throughput. 

{}
\needspace{8\baselineskip}
\section{Use of AI Tools}
\label{sec:ai-use}
AI coding and writing assistants were used to revise the text, to write the code that generates the figures and tables, to implement and run the training, evaluation and serving experiments, and to analyze their results. The author reviewed and verified all text, numbers, code outputs and references, and takes full responsibility for the content of this paper.
{}

\clearpage
\appendix
\renewcommand{\topfraction}{0.9}\renewcommand{\bottomfraction}{0.8}\renewcommand{\textfraction}{0.07}\renewcommand{\floatpagefraction}{0.8}
\setcounter{topnumber}{3}\setcounter{bottomnumber}{2}\setcounter{totalnumber}{4}
\crefalias{section}{appendix}\crefalias{subsection}{subappendix}\crefalias{subsubsection}{subsubappendix}
\section{Model Configurations and Parameter Counts}
\label{app:configs}
\begin{table}[htbp]
\centering
\small
\caption{Active and total parameters, millions. Total counts every parameter once, including all table rows (\cref{sec:method}).}
\label{tab:params}
\begin{tabular}{llrr}
\toprule
Rung & Method & Active & Total \\
\midrule
299M & Dense & 299.6 & 299.6 \\
299M & PLE & 304.9 & 604.8 \\
299M & Engram & 300.4 & 604.8 \\
299M & N-gram PLE & 304.9 & 604.8 \\
299M & STEM & 299.6 & 1,507.6 \\
299M & STEM + n-gram keys & 299.6 & 1,507.6 \\
299M & N-gram PLE & 313.6 & 1,507.6 \\
\midrule
478M & Dense & 478.3 & 478.3 \\
478M & PLE & 489.3 & 956.4 \\
478M & Engram & 479.4 & 956.4 \\
478M & N-gram PLE & 489.3 & 956.4 \\
478M & STEM & 478.3 & 2,625.8 \\
478M & STEM + n-gram keys & 478.3 & 2,407.0 \\
478M & N-gram PLE & 511.2 & 2,658.7 \\
\midrule
733M & Dense & 734.0 & 734.0 \\
733M & PLE & 755.0 & 1,464.0 \\
733M & Engram & 735.0 & 1,466.0 \\
733M & N-gram PLE & 755.0 & 1,464.0 \\
733M & STEM & 734.0 & 4,089.0 \\
733M & STEM + n-gram keys & 734.0 & 4,089.0 \\
733M & N-gram PLE & 796.3 & 4,151.7 \\
\midrule
1B & Dense & 1,005.2 & 1,005.2 \\
1B & PLE & 1,039.1 & 2,001.7 \\
1B & Engram & 1,006.8 & 2,001.7 \\
1B & N-gram PLE & 1,039.1 & 2,001.7 \\
1B & N-gram PLE & 1,106.8 & 5,133.3 \\
\bottomrule
\end{tabular}
\end{table}
{}
{}
\clearpage
\section{Per-Task Downstream Results}
\label{app:benchmarks}
\begin{table}[htbp]
\centering
\scriptsize
\caption{Per-task downstream results, 299M (\%).}
\label{tab:bench_299}
\resizebox{\linewidth}{!}{
\begin{tabular}{lcccccccccccc}
\toprule
Method & \rotatebox{70}{ARC-Challenge} & \rotatebox{70}{GSM8K} & \rotatebox{70}{HellaSwag} & \rotatebox{70}{HumanEval} & \rotatebox{70}{HumanEval+} & \rotatebox{70}{MATH-500} & \rotatebox{70}{MBPP} & \rotatebox{70}{MMLU} & \rotatebox{70}{MMLU-Pro} & \rotatebox{70}{RACE} & \rotatebox{70}{WinoGrande} & Avg \\
\midrule
Dense (300M : 300M) & 25.3 & 1.7 & 38.6 & 6.3 & 4.9 & 4.6 & 6.7 & 25.7 & 8.9 & 29.0 & 52.6 & 18.57 \\
Engram (300M : 605M) & 24.3 & 3.4 & 40.6 & 7.9 & 6.9 & 4.6 & 9.0 & 25.2 & 6.7 & 25.7 & 50.9 & 18.65 \\
N-gram PLE (305M : 605M) & 25.7 & 2.9 & 41.3 & 8.7 & 6.9 & 3.4 & 10.0 & 26.0 & 10.1 & 27.8 & 52.3 & 19.55 \\
STEM (300M : 1.51B) & 25.7 & 2.7 & 41.2 & 8.2 & 6.4 & 2.6 & 10.5 & 25.8 & 9.1 & 27.9 & 53.9 & 19.46 \\
STEM + n-gram keys (300M : 1.51B) & 25.0 & 3.7 & 42.7 & 9.2 & 8.3 & 2.4 & 11.0 & 25.5 & 10.0 & 27.9 & 53.4 & 19.92 \\
N-gram PLE (314M : 1.51B) & 26.6 & 4.4 & 43.6 & 8.8 & 8.0 & 5.4 & 12.0 & 25.5 & 9.6 & 31.6 & 53.3 & 20.80 \\
\bottomrule
\end{tabular}}
\end{table}

\begin{table}[htbp]
\centering
\scriptsize
\caption{Per-task downstream results, 478M (\%).}
\label{tab:bench_478}
\resizebox{\linewidth}{!}{
\begin{tabular}{lcccccccccccc}
\toprule
Method & \rotatebox{70}{ARC-Challenge} & \rotatebox{70}{GSM8K} & \rotatebox{70}{HellaSwag} & \rotatebox{70}{HumanEval} & \rotatebox{70}{HumanEval+} & \rotatebox{70}{MATH-500} & \rotatebox{70}{MBPP} & \rotatebox{70}{MMLU} & \rotatebox{70}{MMLU-Pro} & \rotatebox{70}{RACE} & \rotatebox{70}{WinoGrande} & Avg \\
\midrule
Dense (478M : 478M) & 25.9 & 6.2 & 46.5 & 11.2 & 9.2 & 4.6 & 15.0 & 26.3 & 11.1 & 26.5 & 55.2 & 21.63 \\
PLE (489M : 956M) & 29.4 & 9.1 & 48.0 & 13.5 & 11.7 & 8.2 & 17.0 & 26.7 & 10.0 & 27.8 & 54.5 & 23.27 \\
Engram (479M : 956M) & 26.9 & 7.5 & 48.5 & 12.1 & 9.9 & 5.8 & 16.2 & 26.4 & 11.1 & 30.1 & 53.2 & 22.52 \\
N-gram PLE (489M : 956M) & 26.0 & 12.4 & 49.6 & 13.6 & 13.0 & 9.8 & 20.8 & 27.3 & 12.6 & 32.8 & 56.0 & 24.91 \\
STEM (478M : 2.63B) & 26.3 & 8.9 & 49.0 & 13.2 & 10.9 & 7.0 & 16.4 & 27.4 & 11.1 & 34.5 & 55.6 & 23.67 \\
N-gram PLE (511M : 2.66B) & 28.2 & 12.5 & 52.2 & 14.8 & 12.4 & 9.0 & 23.2 & 26.0 & 10.6 & 38.5 & 55.8 & 25.76 \\
\bottomrule
\end{tabular}}
\end{table}

\begin{table}[htbp]
\centering
\scriptsize
\caption{Per-task downstream results, 733M (\%).}
\label{tab:bench_733}
\resizebox{\linewidth}{!}{
\begin{tabular}{lcccccccccccc}
\toprule
Method & \rotatebox{70}{ARC-Challenge} & \rotatebox{70}{GSM8K} & \rotatebox{70}{HellaSwag} & \rotatebox{70}{HumanEval} & \rotatebox{70}{HumanEval+} & \rotatebox{70}{MATH-500} & \rotatebox{70}{MBPP} & \rotatebox{70}{MMLU} & \rotatebox{70}{MMLU-Pro} & \rotatebox{70}{RACE} & \rotatebox{70}{WinoGrande} & Avg \\
\midrule
Dense (734M : 734M) & 35.0 & 14.8 & 54.2 & 16.9 & 16.0 & 14.4 & 23.8 & 31.5 & 9.7 & 38.8 & 56.7 & 28.35 \\
PLE (755M : 1.46B) & 37.1 & 21.8 & 55.8 & 18.1 & 16.9 & 17.0 & 27.3 & 32.9 & 12.0 & 46.0 & 59.0 & 31.27 \\
Engram (735M : 1.47B) & 35.9 & 18.1 & 56.1 & 18.5 & 16.2 & 12.0 & 24.1 & 35.9 & 11.3 & 46.3 & 58.8 & 30.29 \\
N-gram PLE (755M : 1.46B) & 36.0 & 23.7 & 57.0 & 19.8 & 17.6 & 13.0 & 28.2 & 33.0 & 12.8 & 42.3 & 57.4 & 30.98 \\
STEM (734M : 4.09B) & 32.2 & 16.2 & 56.0 & 16.8 & 15.2 & 16.4 & 26.2 & 32.6 & 11.6 & 38.9 & 58.3 & 29.13 \\
STEM + n-gram keys (734M : 4.09B) & 33.9 & 21.0 & 57.5 & 18.6 & 17.9 & 17.0 & 30.5 & 33.2 & 12.0 & 41.5 & 57.9 & 31.00 \\
N-gram PLE (796M : 4.15B) & 38.3 & 24.9 & 58.8 & 21.2 & 18.9 & 16.2 & 30.2 & 35.8 & 12.3 & 46.5 & 60.1 & 33.01 \\
\bottomrule
\end{tabular}}
\end{table}

\begin{table}[htbp]
\centering
\scriptsize
\caption{Per-task downstream results, 1B (\%).}
\label{tab:bench_1b}
\resizebox{\linewidth}{!}{
\begin{tabular}{lcccccccccccc}
\toprule
Method & \rotatebox{70}{ARC-Challenge} & \rotatebox{70}{GSM8K} & \rotatebox{70}{HellaSwag} & \rotatebox{70}{HumanEval} & \rotatebox{70}{HumanEval+} & \rotatebox{70}{MATH-500} & \rotatebox{70}{MBPP} & \rotatebox{70}{MMLU} & \rotatebox{70}{MMLU-Pro} & \rotatebox{70}{RACE} & \rotatebox{70}{WinoGrande} & Avg \\
\midrule
Dense (1.01B : 1.01B) & 36.9 & 20.9 & 58.8 & 20.9 & 17.9 & 16.8 & 29.2 & 35.5 & 13.6 & 47.8 & 59.2 & 32.50 \\
PLE (1.04B : 2.00B) & 44.4 & 30.5 & 60.6 & 23.8 & 20.8 & 28.4 & 31.8 & 40.4 & 13.5 & 50.2 & 61.2 & 36.88 \\
Engram (1.01B : 2.00B) & 37.2 & 28.6 & 60.6 & 20.6 & 20.1 & 12.2 & 31.9 & 38.2 & 14.0 & 44.7 & 57.2 & 33.21 \\
N-gram PLE (1.04B : 2.00B) & 44.6 & 33.7 & 62.1 & 24.6 & 21.7 & 26.2 & 33.9 & 39.5 & 15.9 & 55.2 & 59.6 & 37.90 \\
N-gram PLE (1.11B : 5.13B) & 47.0 & 37.5 & 63.5 & 25.9 & 21.7 & 25.8 & 35.8 & 43.9 & 17.7 & 57.5 & 61.0 & 39.76 \\
\bottomrule
\end{tabular}}
\end{table}
{}
{}
\section{Ablation Details}
\label{app:ablations}

The full 299M ablation results behind \cref{sec:ablations} are in \cref{tab:width} (table-parameter allocation), \cref{tab:misc} (slots, hashing, site placement, extra gates, orders and hash heads), \cref{tab:per_order} (evaluation-time slot ablations) and \cref{tab:optimizers} (table optimizers); the context-path ablations are in \cref{tab:ctx} (\cref{app:context}). The subsections below add the analyses that go beyond these tables.
\begin{table}[htbp]
\centering
\small
\caption{Table optimizer ablations at 299M. Learning-rate multipliers apply to the hashed bigram and trigram tables; the exact unigram slot keeps the backbone settings. $\Delta$ is relative to the row marked ``reference'' in the same group, to the reference a group names, or else to the N-gram PLE reference ($D{=}276$, 314M active : 1.51B total, 1.7140).}
\label{tab:optimizers}
\begin{tabular}{>{\raggedright\arraybackslash}p{0.62\linewidth}rrr}
\toprule
Configuration & Steps & Val loss & $\Delta$ \\
\midrule
\multicolumn{4}{l}{\emph{Table optimizer (N-gram PLE, 314M active : 1.51B total)}} \\
Lion, 5$\times$ the backbone learning rate, no weight decay (reference) & 13{,}375 & 1.7140 & +0.0000 \\
Lion, 0.9$\times$ the backbone learning rate, no weight decay & 13{,}375 & 1.7132 & $-$0.0008 \\
Lion, rows not looked up are not updated & 13{,}375 & 1.7150 & +0.0010 \\
Sinkhorn optimizer, 1 normalization iteration & 13{,}375 & 1.7128 & $-$0.0012 \\
Sinkhorn optimizer, 11 normalization iterations & 13{,}375 & 1.7125 & $-$0.0015 \\
SGD, learning rate matched to Lion's update size & 13{,}375 & 1.7260 & +0.0120 \\
\bottomrule
\end{tabular}
\end{table}
{}
\begin{table}[htbp]
\centering
\small
\caption{Width allocation ablations at 299M. $\Delta$ is relative to the row marked ``reference'' in the same group, to the reference a group names, or else to the N-gram PLE reference ($D{=}276$, 314M active : 1.51B total, 1.7140).}
\label{tab:width}
\begin{tabular}{>{\raggedright\arraybackslash}p{0.62\linewidth}rrr}
\toprule
Configuration & Steps & Val loss & $\Delta$ \\
\midrule
\multicolumn{4}{l}{\emph{Rows at fixed width (D=276; 1$\times$ = 314M active : 1.51B total)}} \\
D=276, 1$\times$ rows (reference) & 13{,}375 & 1.7140 & +0.0000 \\
D=276, 2$\times$ rows & 13{,}375 & 1.7041 & $-$0.0099 \\
D=276, 4$\times$ rows & 13{,}375 & 1.6917 & $-$0.0223 \\
D=276, 8$\times$ rows & 13{,}375 & 1.6804 & $-$0.0336 \\
D=276, 16$\times$ rows & 13{,}375 & 1.6744 & $-$0.0396 \\
\midrule
\multicolumn{4}{l}{\emph{Wider tables with a factored read-out}} \\
D=552, rank-160 read-out, with context path & 13{,}375 & 1.6926 & $-$0.0214 \\
D=552, rank-64 read-out, with context path & 13{,}375 & 1.6991 & $-$0.0149 \\
\midrule
\multicolumn{4}{l}{\emph{Rows at fixed width (D=104; 1$\times$ = 305M active : 605M total)}} \\
D=104, 1$\times$ rows (reference) & 13{,}375 & 1.7532 & +0.0000 \\
D=104, 2$\times$ rows & 13{,}375 & 1.7488 & $-$0.0044 \\
\midrule
\multicolumn{4}{l}{\emph{Read-out width at 4,000 steps (no context path)}} \\
D=276, full rank (reference) & 4{,}000 & 1.8494 & +0.0000 \\
D=552, rank 160 & 4{,}000 & 1.8313 & $-$0.0182 \\
D=552, rank 256 & 4{,}000 & 1.8273 & $-$0.0221 \\
D=1104, rank 160 & 4{,}000 & 1.8144 & $-$0.0350 \\
D=1104, rank 320 & 4{,}000 & 1.8101 & $-$0.0393 \\
D=2208, rank 320 & 4{,}000 & 1.7944 & $-$0.0550 \\
\midrule
\multicolumn{4}{l}{\emph{Width vs. rows at the same table parameters, 4,000 steps (vs. D=552, rank 160)}} \\
D=808, half the hashed rows & 4{,}000 & 1.8353 & +0.0040 \\
D=1320, a quarter of the hashed rows & 4{,}000 & 1.8306 & $-$0.0007 \\
unigram slot widened from 296 to 592 (D=848) & 4{,}000 & 1.8243 & $-$0.0070 \\
wider bigram/trigram slots, D=692 & 4{,}000 & 1.8293 & $-$0.0020 \\
wider bigram/trigram slots, D=848, 0.72$\times$ the rows & 4{,}000 & 1.8260 & $-$0.0053 \\
\midrule
\multicolumn{4}{l}{\emph{Fewer sites at the same total parameters}} \\
sites at 11 of 22 layers, freed parameters as rows & 13{,}375 & 1.7236 & +0.0095 \\
sites at 6 of 22 layers, freed parameters as rows & 13{,}375 & 1.7325 & +0.0185 \\
sites at 11 of 22 layers, D=552, reference rows & 13{,}375 & 1.7146 & +0.0006 \\
\midrule
\multicolumn{4}{l}{\emph{Table structure, 4,000 steps (vs. D=276, full rank)}} \\
D=276 tables, per-layer up-projection to D=552 (rank 160) & 4{,}000 & 1.8519 & +0.0025 \\
one D=1104 table read by all 22 sites, 8$\times$ the rows, same total parameters & 4{,}000 & 1.8529 & +0.0035 \\
\bottomrule
\end{tabular}
\end{table}
{}
\begin{table}[htbp]
\centering
\small
\caption{Additional 299M ablations. $\Delta$ is relative to the row marked ``reference'' in the same group, to the reference a group names, or else to the N-gram PLE reference ($D{=}276$, 314M active : 1.51B total, 1.7140).}
\label{tab:misc}
\begin{tabular}{>{\raggedright\arraybackslash}p{0.62\linewidth}rrr}
\toprule
Configuration & Steps & Val loss & $\Delta$ \\
\midrule
\multicolumn{4}{l}{\emph{N-gram slots and hashing}} \\
no unigram slot, its parameters moved to bigram rows & 13{,}375 & 1.7167 & +0.0027 \\
one hash shared across layers & 13{,}375 & 1.7157 & +0.0017 \\
\midrule
\multicolumn{4}{l}{\emph{Layer placement}} \\
no sites at the first 2 layers & 13{,}375 & 1.7159 & +0.0019 \\
no sites at the first 4 layers & 13{,}375 & 1.7178 & +0.0038 \\
\midrule
\multicolumn{4}{l}{\emph{Extra gates (vs. a repeat of the reference run)}} \\
repeat of the reference run (reference) & 13{,}375 & 1.7141 & +0.0000 \\
learned per-row confidence gate & 13{,}375 & 1.7145 & +0.0004 \\
value gate (hidden state vs. looked-up row) & 13{,}375 & 1.7140 & $-$0.0001 \\
both gates & 13{,}375 & 1.7138 & $-$0.0003 \\
\midrule
\multicolumn{4}{l}{\emph{N-gram orders}} \\
4-grams added, widths 132/76/44/24 (D=276), same total parameters & 13{,}375 & 1.7143 & +0.0003 \\
trigram slot replaced by skip-gram ($t{-}2$, $t$) & 13{,}375 & 1.7159 & +0.0018 \\
trigram slot replaced by skip-gram ($t{-}3$, $t{-}1$, $t$) & 13{,}375 & 1.7172 & +0.0032 \\
\midrule
\multicolumn{4}{l}{\emph{Hash heads per order (bigram and trigram; same total parameters)}} \\
1 head (3 records per token and site) & 13{,}375 & 1.7162 & +0.0011 \\
2 heads (5 records) & 13{,}375 & 1.7142 & $-$0.0009 \\
4 heads (9 records; reference) & 13{,}375 & 1.7151 & +0.0000 \\
8 heads, bigram/trigram widths 88/40 (17 records) & 13{,}375 & 1.7152 & +0.0001 \\
\bottomrule
\end{tabular}
\end{table}
{}
\begin{table}[htbp]
\centering
\small
\caption{Evaluation-time slot ablations at 299M: $\Delta$ validation loss (14 batches) when a slot or the context path is zeroed, or a slot's rows are shuffled. Checkpoints are labeled by active : total parameters.}
\label{tab:per_order}
\resizebox{\linewidth}{!}{
\begin{tabular}{lrrrrrrrrrr}
\toprule
& & & \multicolumn{5}{c}{zero} & \multicolumn{3}{c}{shuffle} \\
\cmidrule(lr){4-8}\cmidrule(lr){9-11}
Checkpoint & Step & Base & unigram & bigram & trigram & bi.+tri. & context & unigram & bigram & trigram \\
\midrule
314M : 1.51B & 13{,}375 & 1.7135 & +0.990 & +0.132 & +0.039 & +0.207 & +0.137 & +3.498 & +0.198 & +0.054 \\
314M : 1.51B with 4$\times$ rows & 13{,}375 & 1.6912 & +0.881 & +0.174 & +0.052 & +0.296 & +0.295 & +2.893 & +0.252 & +0.071 \\
305M : 605M & 13{,}375 & 1.7526 & +1.047 & +0.083 & +0.026 & +0.123 & +0.083 & +3.260 & +0.125 & +0.037 \\
305M : 605M & 8{,}000 & 1.8384 & +0.857 & +0.079 & +0.025 & +0.118 & +0.043 & +3.315 & +0.117 & +0.034 \\
305M : 605M & 4{,}000 & 1.8788 & +0.699 & +0.078 & +0.023 & +0.120 & +0.023 & +3.426 & +0.112 & +0.033 \\
\bottomrule
\end{tabular}}
\end{table}
{}
\FloatBarrier

\FloatBarrier
\subsection{Context Path and Table-Free PLE}
\label{app:context}
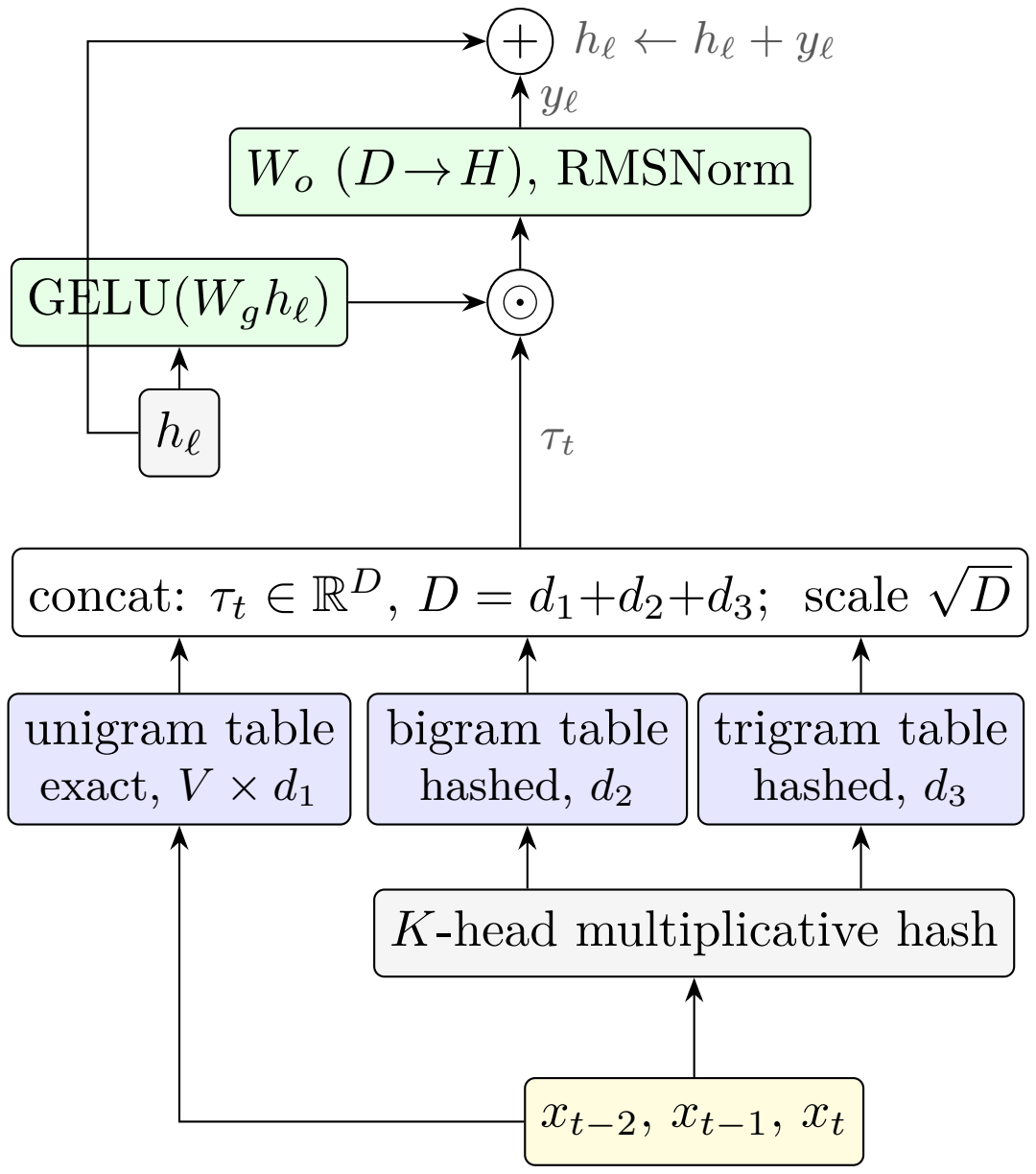
\begin{figure}[H]
\centering
\begin{tikzpicture}[
  font=\small,
  >=Stealth,
  blk/.style={draw, rounded corners=2pt, minimum height=6mm, inner sep=3pt, align=center},
  tab/.style={blk, fill=blue!10, minimum width=22mm},
  op/.style={draw, circle, inner sep=0.5pt, minimum size=4.5mm},
  lin/.style={blk, fill=green!10},
  lab/.style={font=\footnotesize\itshape, text=gray!70!black},
]
\node[blk, fill=yellow!15] (tok) at (2.15,-1.0) {$x_{t-2},\,x_{t-1},\,x_t$};
\node[blk, fill=gray!8, minimum width=34mm] (hash) at (2.15,0.3) {$K$-head multiplicative hash};
\node[tab] (uni) at (-1.4,1.5) {unigram table\\[-1pt]{\footnotesize exact, $V\times d_1$}};
\node[tab] (bi) at (1.0,1.5) {bigram table\\[-1pt]{\footnotesize hashed, $d_2$}};
\node[tab] (tri) at (3.3,1.5) {trigram table\\[-1pt]{\footnotesize hashed, $d_3$}};
\node[blk, minimum width=70mm] (cat) at (0.95,2.65) {concat: $\tau_t\in\mathbb{R}^{D}$,\ $D=d_1{+}d_2{+}d_3$;\ \ scale $\sqrt{D}$};
\node[blk, fill=gray!8] (h) at (-1.4,3.75) {$h_\ell$};
\node[lin] (wg) at (-1.4,4.65) {$\mathrm{GELU}(W_g h_\ell)$};
\node[op] (mul) at (0.95,4.65) {$\odot$};
\node[lin] (wo) at (0.95,5.55) {$W_o$\ ($D\!\to\!H$), RMSNorm};
\node[op] (out) at (0.95,6.45) {$+$};
\node[lab, anchor=west] at (out.east) {$h_\ell \leftarrow h_\ell + y_\ell$};
\draw[->] (tok.west) -| (uni.south);
\draw[->] (tok) -- (hash);
\draw[->] (hash.north -| bi) -- (bi);
\draw[->] (hash.north -| tri) -- (tri);
\draw[->] (uni) -- (uni |- cat.south);
\draw[->] (bi) -- (bi |- cat.south);
\draw[->] (tri) -- (tri |- cat.south);
\draw[->] (cat.north -| mul) -- node[lab, right] {$\tau_t$} (mul);
\draw[->] (h) -- (wg);
\draw[->] (h.west) -- ++(-0.35,0) |- (out.west);
\draw[->] (wg) -- (mul);
\draw[->] (mul) -- (wo);
\draw[->] (wo) -- node[lab, right] {$y_\ell$} (out);
\end{tikzpicture}
\caption{N-gram PLE module at layer $\ell$ without the context path. Compared with \cref{fig:arch}b, the projected input embedding $c_t$ is removed and the concatenated table slice $\tau_t$ is gated directly. At 299M this costs 0.002 in validation loss (\cref{app:context}).}
\label{fig:arch_noctx}
\end{figure}

\begin{figure}[h]
\centering
\genfig[0.5\linewidth]{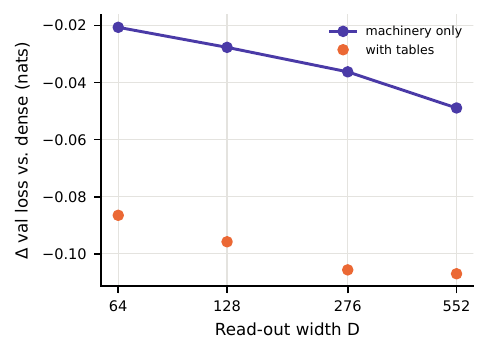}
\caption{PLE machinery without tables vs.\ with n-gram tables, absolute $\Delta$ final val loss vs.\ dense (299M).}
\label{fig:machinery-abs}
\end{figure}

\Cref{fig:arch_noctx} shows the N-gram PLE module without the context path. Removing it costs 0.002 at 299M with $D=276$ (1.7159 vs.\ 1.7140) and nothing measurable with a factored $D=552$ read-out at 4{,}000 steps (\cref{tab:ctx}). \Cref{fig:machinery-abs} compares the PLE machinery without tables with N-gram PLE, as absolute changes in final validation loss vs.\ the dense model.
{}
\begin{table}[htbp]
\centering
\small
\caption{Context-path ablations at 299M. The context path is PLE's shared projection of the input embedding (\cref{fig:arch}). $\Delta$ is relative to the row marked ``reference'' in the same group, to the reference a group names, or else to the N-gram PLE reference ($D{=}276$, 314M active : 1.51B total, 1.7140).}
\label{tab:ctx}
\begin{tabular}{>{\raggedright\arraybackslash}p{0.62\linewidth}rrr}
\toprule
Configuration & Steps & Val loss & $\Delta$ \\
\midrule
\multicolumn{4}{l}{\emph{Removing the context path}} \\
N-gram PLE, D=276, with context path (reference) & 13{,}375 & 1.7140 & +0.0000 \\
N-gram PLE, D=276, without context path & 13{,}375 & 1.7159 & +0.0019 \\
factored D=552 read-out (rank 160), with context path & 4{,}000 & 1.8323 & +0.0010 \\
factored D=552 read-out (rank 160), without context path (reference for the row above) & 4{,}000 & 1.8313 & +0.0000 \\
\midrule
\multicolumn{4}{l}{\emph{Context path only (PLE without tables)}} \\
dense model, no PLE (reference) & 13{,}375 & 1.8196 & +0.0000 \\
context path only, D=64 & 13{,}375 & 1.7990 & $-$0.0207 \\
context path only, D=128 & 13{,}375 & 1.7919 & $-$0.0277 \\
context path only, D=276 & 13{,}375 & 1.7834 & $-$0.0363 \\
context path only, D=552 & 13{,}375 & 1.7707 & $-$0.0489 \\
context path only, D=276, no hidden-state gate & 13{,}375 & 1.7973 & $-$0.0223 \\
D=276, gated MLP of the hidden state instead of the input embedding & 13{,}375 & 1.8009 & $-$0.0188 \\
D=276, context from a separate token embedding, not the input embedding & 13{,}375 & 1.7758 & $-$0.0439 \\
D=276, per-layer token tables instead of the shared context path & 13{,}375 & 1.7494 & $-$0.0702 \\
\midrule
\multicolumn{4}{l}{\emph{Per-layer token tables as the context path of N-gram PLE (4,000 steps; unigram/bigram/trigram widths)}} \\
shared context path (reference), 148/84/44 & 4{,}000 & 1.8472 & +0.0000 \\
per-layer context, 148/84/44 & 4{,}000 & 1.8495 & +0.0024 \\
per-layer context, 64/168/44 & 4{,}000 & 1.8503 & +0.0031 \\
per-layer context, 64/126/86 & 4{,}000 & 1.8472 & +0.0000 \\
no context path, 64/168/44 & 4{,}000 & 1.8490 & +0.0018 \\
per-layer context $\times\sqrt{D}$, 64/168/44 & 4{,}000 & 1.8493 & +0.0021 \\
per-layer context, no unigram, 0/182/94 & 4{,}000 & 1.8677 & +0.0205 \\
per-layer context, no unigram, 0/232/44 & 4{,}000 & 1.8655 & +0.0183 \\
per-layer context $\times\sqrt{D}$, no unigram, 0/232/44 & 4{,}000 & 1.8603 & +0.0131 \\
\midrule
\multicolumn{4}{l}{\emph{N-gram PLE at other read-out widths (same 1.51B total parameters; vs. the dense model)}} \\
D=64 (36/20/8), about 6.8$\times$ the reference's rows & 13{,}375 & 1.7331 & $-$0.0865 \\
D=128 (68/40/20), about 2.8$\times$ the reference's rows & 13{,}375 & 1.7238 & $-$0.0958 \\
D=552 (296/168/88), about 0.21$\times$ the reference's rows & 13{,}375 & 1.7126 & $-$0.1070 \\
\bottomrule
\end{tabular}
\end{table}
{}

\FloatBarrier
\subsection{Cross-Layer Redundancy of Trained Tables}
\label{app:redundancy}
If the per-layer tables stored largely the same information, they could be shared or compressed across layers.
We test this on trained N-gram PLE models from 299M to 1B parameters. Rows of different layers are aligned by key: unigram rows by token id, and bigram and trigram rows by the model's own hash over 100k validation occurrences.
We then measure linear CKA and held-out ridge-regression $R^2$ between the tables of two layers, as a function of layer distance, and compare against freshly initialized and permuted tables.
\begin{itemize}
\item \textbf{Unigram tables:} adjacent layers share little (CKA 0.10--0.12, $R^2$ 0.07--0.09), and layers far apart share almost nothing (CKA 0.003--0.010, $R^2\approx0$).
\item \textbf{Bigram and trigram tables:} at every scale, trained tables are indistinguishable from the random-initialization floor (bigram CKA 0.013--0.017 against a floor of 0.010--0.023; $R^2\le0.014$; trigram about 0.001).
\item \textbf{Joint spectrum:} concatenating all layers' tables, 99\% of the variance needs 95--98\% of the summed width, as for random tables.
\item \textbf{Scale:} none of these measures changes from 299M to 1B.
\end{itemize}
The per-layer tables are close to independent. This is consistent with the shared-table result in \cref{sec:abl-alloc}: sharing one table across layers discards per-site dimensions that the model uses.

\FloatBarrier
\subsection{Gating Variants}
\label{app:gating}
We tried two extra gates on top of the per-channel read-out (\cref{tab:misc}). The row-confidence gate multiplies each hashed row by a learned per-row scalar, $\sigma(c_{\mathrm{row}}+3)$. The value gate multiplies each order's slice by an Engram-style gate computed from the similarity between the projected hidden state and the looked-up row. Alone or together, neither changes the loss by more than 0.0004. Both act before the output RMSNorm, which fixes the magnitude of the write, so they can only reweight the orders against each other.

\FloatBarrier
\subsection{Where the Gain Comes From: Frequency and Gate Activity}
\label{app:gate-freq}
\begin{figure}[H]
\centering
\genfig[0.9\linewidth]{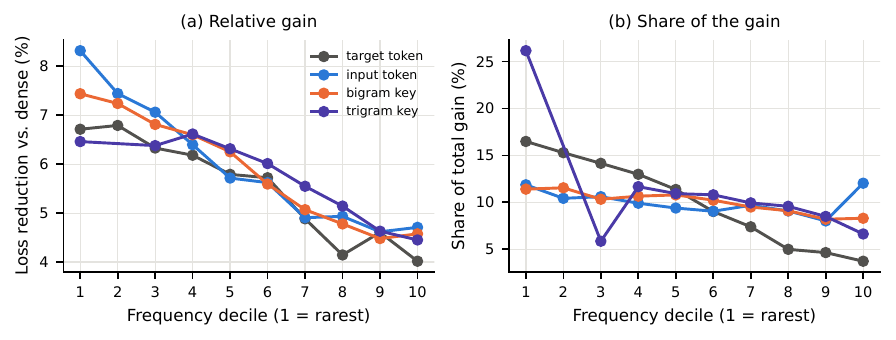}
\caption{Loss reduction of N-gram PLE over the dense model at 299M, by frequency decile of the target token, the input token, and the bigram and trigram keys (decile 1 = rarest). (a) Reduction relative to the dense model's loss in that decile. (b) Share of the total gain. Trigram deciles are uneven because a quarter of positions have trigrams never seen in training, which all fall in the first bin.}
\label{fig:gate-freq}
\end{figure}

We compare the 299M N-gram PLE model (314M active : 1.51B total) with the dense model on 12.6M held-out validation positions. N-gram PLE lowers the loss on this set by 0.106 nats (95\% interval [0.104, 0.108]). We bucket positions by deciles of four frequencies, all counted on the training data: the target token, the input token, and the bigram and trigram keys at that position (\cref{fig:gate-freq}).
\begin{itemize}
\item \textbf{The gain is broad.} Loss falls in every non-empty bin on every axis.
\item \textbf{Rare contexts gain more in relative terms.} For the rarest tenth of target tokens the loss falls by 6.7\%, against 4.0\% for the most frequent tenth; the rarest tenth also contributes 16.5\% of the total gain, against 3.7\%. The relative reduction falls with frequency on the other axes too: 8.3\% vs.\ 4.7\% for input tokens, 7.4\% vs.\ 4.6\% for bigram keys and 6.5\% vs.\ 4.5\% for trigram keys. Trigrams never seen in training, a quarter of all positions, carry 26\% of the gain.
\item \textbf{Gate magnitude does not track the gain.} Per token, the magnitude of the gate $\mathrm{GELU}(W_g h)$ is essentially uncorrelated with the loss reduction ($|r| \le 0.044$ in early, middle and late layers).
\item \textbf{The read-out weakens with depth.} The norm of the PLE output relative to the residual stream, $\lVert y_\ell \rVert / \lVert h_\ell \rVert$, is 0.36--0.56 in layers 1--7, 0.10--0.11 in layers 8--15 and 0.04--0.07 in layers 16--22.
\end{itemize}
These are observational measurements on one pair of models.

A second held-out set, scored per token for several 299M models, adds a comparison with Engram. Input tokens are bucketed by their count in a 2B-token sample of the training data.
\begin{itemize}
\item \textbf{N-gram PLE's advantage over Engram is concentrated on rare input tokens.} For inputs seen fewer than 1{,}000 times, the gain of N-gram PLE over Engram at the same total parameters is 1.2--1.5$\times$ its average over all tokens. Over the dense model, the PLE family gains 1.08--1.12$\times$ its average on rare inputs, while Engram's gain is flat in input frequency.
\item \textbf{Engram's own gain is largest on rare contexts, not frequent ones.} Over the dense model, Engram gains 1.16--1.18$\times$ its average where the input bigram was seen fewer than 10 times, and 0.71--0.81$\times$ where it was seen 100k--1M times.
\item \textbf{Replacing our gate with Engram's scalar gate} (same sites, keys and tables) costs 0.026 nats on this set, again weighted towards rare inputs (1.19$\times$ the average).
\end{itemize}

\FloatBarrier
\subsection{MoE Backbone}
\label{app:moe}
The MoE validation-loss results are in \cref{tab:moe_alloc,tab:moe_tables,tab:moe_2b} (\cref{sec:moe-equal,sec:abl-moe}); \cref{tab:moe_2b_growing} gives 2B runs whose read-out width grows with the tables.
Per-task downstream results are in \cref{tab:moe-bench-tables} for tables added on top of all experts (\cref{sec:moe-equal,sec:scaling299}), in \cref{tab:moe-bench-alloc-1b,tab:moe-bench-alloc-2b,tab:moe-bench-alloc-1b-engram} for experts vs.\ tables at fixed total parameters (\cref{sec:abl-moe}), and in \cref{tab:moe-7b-bench} for the 7B MoE (\cref{sec:moe-7b}).
\begin{table}[htbp]
\centering
\footnotesize
\caption{Downstream results (\%) for tables added on top of all 128 experts of the 1B MoE (315M active : 1.27B total without tables), at equal tokens; the data behind \cref{fig:moe}b. PLE keys its tables by the current token only. These are the runs of \cref{tab:moe_tables}. $\Delta$ average: change vs.\ no tables with its paired-bootstrap 95\% interval below.}
\label{tab:moe-bench-tables}
\setlength{\tabcolsep}{2pt}
\begin{tabular}{lrrrrrrrr}
\toprule
 & No tables & PLE & \multicolumn{3}{c}{N-gram PLE} & \multicolumn{3}{c}{Engram} \\
\cmidrule(lr){4-6}\cmidrule(lr){7-9}
Table parameters & -- & 1B & 1B & 2B & 4B & 1B & 2B & 4B \\
\midrule
MMLU & 28.4 & 28.9 & 31.3 & 31.8 & 31.2 & 29.9 & 30.5 & 31.1 \\
MMLU-Pro & 9.6 & 12.5 & 11.6 & 12.5 & 11.3 & 12.1 & 10.6 & 10.7 \\
ARC-Challenge & 30.1 & 30.3 & 28.5 & 31.3 & 30.1 & 30.8 & 30.8 & 30.5 \\
HellaSwag & 52.7 & 53.8 & 55.0 & 55.1 & 55.6 & 54.3 & 55.0 & 55.1 \\
WinoGrande & 54.2 & 53.9 & 54.9 & 57.5 & 56.1 & 56.5 & 53.4 & 56.8 \\
RACE & 32.2 & 33.1 & 37.7 & 36.6 & 39.2 & 35.9 & 37.6 & 31.4 \\
GSM8K & 12.7 & 19.4 & 16.0 & 18.2 & 20.0 & 12.7 & 11.3 & 14.9 \\
MATH-500 & 15.0 & 17.8 & 16.6 & 14.4 & 17.8 & 13.6 & 11.2 & 12.2 \\
HumanEval & 17.4 & 17.8 & 18.3 & 19.1 & 19.4 & 15.3 & 18.1 & 18.3 \\
HumanEval+ & 15.1 & 15.2 & 16.7 & 16.2 & 17.5 & 14.1 & 15.4 & 16.9 \\
MBPP & 21.3 & 26.2 & 28.4 & 26.0 & 29.4 & 26.7 & 26.0 & 25.4 \\
MBPP+$^\dagger$ & 14.0 & 21.2 & 21.5 & 18.6 & 15.9 & 14.7 & 20.7 & 15.2 \\
\midrule
Average (11 tasks) & 26.24 & 28.09 & 28.63 & 28.97 & 29.79 & 27.44 & 27.26 & 27.58 \\
$\Delta$ average & -- & $+$1.85 & $+$2.39 & $+$2.72 & $+$3.54 & $+$1.20 & $+$1.02 & $+$1.33 \\
 &  & \scriptsize [$+$1.1, $+$2.6] & \scriptsize [$+$1.7, $+$3.1] & \scriptsize [$+$2.0, $+$3.5] & \scriptsize [$+$2.8, $+$4.3] & \scriptsize [$+$0.5, $+$1.9] & \scriptsize [$+$0.3, $+$1.7] & \scriptsize [$+$0.6, $+$2.1] \\
\bottomrule
\end{tabular}
\par\smallskip{\footnotesize $^\dagger$MBPP+ is excluded from the average (\cref{sec:eval}). }
\end{table}
{}
\begin{table}[htbp]
\centering
\footnotesize
\caption{Downstream results (\%) for experts vs.\ tables on the 1B MoE (315M active : 1.27B total): a fraction $\rho$ of the routed-expert parameters is kept and the rest is moved into N-gram PLE tables, with the runs of \cref{tab:moe_alloc}; the data behind \cref{fig:moe_scale}b. $\Delta$ average: change vs.\ all experts with its paired-bootstrap 95\% interval below.}
\label{tab:moe-bench-alloc-1b}
\setlength{\tabcolsep}{2pt}
\begin{tabular}{lrrrr}
\toprule
 & All experts & \multicolumn{3}{c}{N-gram PLE} \\
\cmidrule(lr){3-5}
$\rho$ & 1 & 0.75 & 0.5 & 0.25 \\
\midrule
MMLU & 28.3 & 27.6 & 28.9 & 25.5 \\
MMLU-Pro & 9.5 & 13.0 & 11.6 & 8.6 \\
ARC-Challenge & 29.7 & 28.3 & 28.9 & 25.8 \\
HellaSwag & 52.6 & 52.8 & 51.5 & 48.5 \\
WinoGrande & 54.5 & 54.9 & 53.9 & 55.6 \\
RACE & 32.4 & 33.8 & 35.9 & 23.3 \\
GSM8K & 12.7 & 14.4 & 12.1 & 9.2 \\
MATH-500 & 14.4 & 15.4 & 7.8 & 9.2 \\
HumanEval & 16.9 & 18.8 & 15.8 & 14.9 \\
HumanEval+ & 15.2 & 16.5 & 14.9 & 13.5 \\
MBPP & 21.0 & 25.2 & 22.2 & 18.3 \\
MBPP+$^\dagger$ & 14.0 & 10.3 & 16.3 & 13.0 \\
\midrule
Average (11 tasks) & 26.10 & 27.33 & 25.77 & 22.95 \\
$\Delta$ average & -- & $+$1.23 & $-$0.33 & $-$3.15 \\
 &  & \scriptsize [$+$0.5, $+$2.0] & \scriptsize [$-$1.1, $+$0.4] & \scriptsize [$-$3.9, $-$2.4] \\
\bottomrule
\end{tabular}
\par\smallskip{\footnotesize $^\dagger$MBPP+ is excluded from the average (\cref{sec:eval}).}
\end{table}
{}
\begin{table}[htbp]
\centering
\small
\caption{Experts vs.\ tables on the 2B MoE at equal training compute, with a read-out width that grows as experts are removed and n-gram keys over raw token ids. $\Delta$ vs.\ all experts in parentheses.}
\label{tab:moe_2b_growing}
\begin{tabular}{rlrrl}
\toprule
$\rho$ & Experts & $D$ & Step & Val loss \\
\midrule
1 & 128 & -- & 22{,}252 & 1.4982 \\
0.75 & 96 & 144 & 21{,}289 & 1.4940 ($-$0.0042) \\
0.5 & 64 & 280 & 20{,}457 & 1.5069 (+0.0087) \\
0.25 & 32 & 416 & 19{,}688 & 1.5353 (+0.0371) \\
\midrule
-- & 64 & -- & 22{,}252 & 1.5381 (+0.0399) \\
\bottomrule
\end{tabular}
\end{table}
{}
\begin{table}[htbp]
\centering
\footnotesize
\caption{Downstream results (\%) for Engram in place of experts on the 1B MoE (315M active : 1.27B total), and for a 64-expert model without tables; the Engram data behind \cref{fig:moe_scale}b. All runs use equal tokens; Engram has $d_\mathrm{mem}{=}384$ and compressed keys. These runs were evaluated together with their own all-expert reference, so its column differs slightly from \cref{tab:moe-bench-alloc-1b}. $\Delta$ average: change vs.\ all experts with its paired-bootstrap 95\% interval below.}
\label{tab:moe-bench-alloc-1b-engram}
\setlength{\tabcolsep}{2pt}
\begin{tabular}{lrrrrr}
\toprule
 & All experts & \multicolumn{3}{c}{Engram} & 64 experts, \\
\cmidrule(lr){3-5}
$\rho$ & 1 & 0.75 & 0.5 & 0.25 & no tables \\
\midrule
MMLU & 28.4 & 30.2 & 28.1 & 26.4 & 27.1 \\
MMLU-Pro & 9.6 & 11.7 & 10.5 & 8.8 & 10.3 \\
ARC-Challenge & 30.1 & 30.0 & 29.6 & 25.3 & 27.6 \\
HellaSwag & 52.7 & 52.2 & 50.7 & 48.1 & 49.4 \\
WinoGrande & 54.2 & 54.2 & 54.2 & 52.6 & 53.8 \\
RACE & 32.2 & 28.8 & 34.5 & 26.7 & 30.2 \\
GSM8K & 12.7 & 11.1 & 7.9 & 7.4 & 7.3 \\
MATH-500 & 15.0 & 13.2 & 6.4 & 6.0 & 11.6 \\
HumanEval & 17.4 & 16.6 & 14.2 & 12.9 & 14.1 \\
HumanEval+ & 15.1 & 13.8 & 12.9 & 10.9 & 13.1 \\
MBPP & 21.3 & 24.5 & 22.6 & 14.6 & 19.9 \\
MBPP+$^\dagger$ & 14.0 & 18.8 & 11.2 & 8.7 & 12.6 \\
\midrule
Average (11 tasks) & 26.24 & 26.04 & 24.69 & 21.79 & 24.03 \\
$\Delta$ average & -- & $-$0.20 & $-$1.55 & $-$4.46 & $-$2.22 \\
 &  & \scriptsize [$-$0.9, $+$0.5] & \scriptsize [$-$2.3, $-$0.8] & \scriptsize [$-$5.2, $-$3.7] & \scriptsize [$-$2.9, $-$1.5] \\
\bottomrule
\end{tabular}
\par\smallskip{\footnotesize $^\dagger$MBPP+ is excluded from the average (\cref{sec:eval}).}
\end{table}
{}
\begin{table}[htbp]
\centering
\footnotesize
\caption{Downstream results (\%) for experts vs.\ tables on the 2B MoE (505M active : 2.42B total): a fraction $\rho$ of the routed-expert parameters is kept and the rest is moved into N-gram PLE tables, with the runs of \cref{tab:moe_2b}; the data behind \cref{fig:moe_scale}b. $\Delta$ average: change vs.\ all experts with its paired-bootstrap 95\% interval below.}
\label{tab:moe-bench-alloc-2b}
\setlength{\tabcolsep}{2pt}
\begin{tabular}{lrrrr}
\toprule
 & All experts & \multicolumn{3}{c}{N-gram PLE} \\
\cmidrule(lr){3-5}
$\rho$ & 1 & 0.75 & 0.5 & 0.25 \\
\midrule
MMLU & 35.3 & 32.6 & 35.6 & 33.0 \\
MMLU-Pro & 13.9 & 14.8 & 13.1 & 12.6 \\
ARC-Challenge & 35.7 & 36.5 & 37.1 & 34.5 \\
HellaSwag & 61.0 & 61.2 & 59.6 & 57.4 \\
WinoGrande & 60.3 & 58.7 & 58.6 & 58.0 \\
RACE & 44.4 & 44.5 & 42.5 & 39.5 \\
GSM8K & 27.2 & 27.4 & 30.3 & 21.6 \\
MATH-500 & 26.6 & 28.4 & 25.2 & 18.0 \\
HumanEval & 22.6 & 23.8 & 20.3 & 19.0 \\
HumanEval+ & 20.2 & 22.6 & 19.0 & 17.2 \\
MBPP & 32.9 & 35.6 & 32.6 & 29.3 \\
MBPP+$^\dagger$ & 10.7 & 29.1 & 26.8 & 9.2 \\
\midrule
Average (11 tasks) & 34.54 & 35.10 & 33.99 & 30.93 \\
$\Delta$ average & -- & $+$0.55 & $-$0.55 & $-$3.61 \\
 &  & \scriptsize [$-$0.2, $+$1.3] & \scriptsize [$-$1.3, $+$0.2] & \scriptsize [$-$4.4, $-$2.8] \\
\bottomrule
\end{tabular}
\par\smallskip{\footnotesize $^\dagger$MBPP+ is excluded from the average (\cref{sec:eval}).}
\end{table}
{}
\begin{table}[htbp]
\centering
\small
\caption{7B MoE (1.1B active : 7.2B total; \cref{sec:moe-7b}). The models with tables keep a quarter fewer routed-expert parameters ($\rho=0.75$) at the same total parameters and move the rest into N-gram PLE or Engram tables. All models are trained to the end of their learning-rate decay. Downstream scores in \%. $\Delta$ average: change vs.\ the all-expert model, with its paired-bootstrap 95\% interval below.}
\label{tab:moe-7b-bench}
\begin{tabular}{lrrrr}
\toprule
 & All experts & \makecell{N-gram PLE,\\ equal tokens} & \makecell{N-gram PLE,\\ equal compute$^\ddagger$} & \makecell{Engram,\\ equal tokens} \\
\midrule
Training tokens & 310B & 310B & 297B & 310B \\
Validation loss & 1.3487 & 1.3404 & 1.3425 & 1.3485 \\
\midrule
MMLU & 52.0 & 51.8 & 51.8 & 50.8 \\
MMLU-Pro & 24.2 & 21.6 & 21.9 & 20.1 \\
ARC-Challenge & 63.0 & 62.6 & 62.9 & 59.6 \\
HellaSwag & 71.5 & 72.0 & 72.2 & 72.0 \\
WinoGrande & 64.2 & 65.0 & 65.2 & 64.2 \\
RACE & 66.8 & 67.8 & 67.2 & 65.1 \\
GSM8K & 57.7 & 59.5 & 60.3 & 51.6 \\
MATH-500 & 48.6 & 51.8 & 50.0 & 43.8 \\
HumanEval & 34.6 & 35.3 & 35.5 & 34.1 \\
HumanEval+ & 31.5 & 32.9 & 32.7 & 29.9 \\
MBPP & 47.9 & 47.9 & 48.2 & 47.7 \\
MBPP+$^\dagger$ & 35.9 & 42.3 & 40.0 & 39.4 \\
\midrule
Average (11 tasks) & 51.08 & 51.66 & 51.63 & 49.01 \\
$\Delta$ average & -- & $+$0.57 & $+$0.55 & $-$2.07 \\
 &  & \scriptsize [$-$0.2, $+$1.3] & \scriptsize [$-$0.2, $+$1.3] & \scriptsize [$-$2.8, $-$1.3] \\
\bottomrule
\end{tabular}
\par\smallskip{\footnotesize $^\dagger$MBPP+ is excluded from the average (\cref{sec:eval}). $^\ddagger$Stopped at the all-expert model's training compute (step 47{,}146), with its decay compressed to end there.}
\end{table}
{}
\FloatBarrier

{}
\section{Scaling-Law Fit}
\label{app:scaling}

This appendix gives the fit details behind the laws of \cref{sec:scaling-law}.

\paragraph{Dense models.}
$N$ counts the whole dense model, including its input embedding and output head (0.2996 at 299M). The dense law fits all four dense models with residuals of at most 0.002.

\paragraph{Tables.}
The table law is fit on 13 N-gram PLE runs: 299M with 0.6B--13B total parameters, 478M with 1.0B--6.8B, 733M with 1.5B--10.8B, and 1B. Its root-mean-square loss error is 0.0019. Without tables ($x=0$) the law reduces to the dense model, and the table term reaches half its maximum at $x\approx4.2$.

\paragraph{MoE backbones.}
The 1B and 2B MoE models train on the same 280 tokens per active parameter, so the dense law applies to them with their active parameters as $N$. We add a term of the same form for the inactive expert parameters $X$, giving $1 + f_e(X/N) + f_t(x)$, where $f_t$ is the table term of \cref{sec:scaling-law}, and fit only the two constants of $f_e$ on the four MoE models without tables. The 128-expert models reach 2.1--2.3$\times$ the dense-equivalent size of their active parameters. Adding the expert and table terms works; multiplying them overpredicts the tables' gain on the MoE by 0.03.
{}
\section{Inference and I/O Details}
\label{app:inference}

\FloatBarrier
\subsection{Setup}
\label{app:inference-setup}
\begin{itemize}
\item \textbf{Platforms:} one H100 node, and a Windows PC with an RTX~5090 and a consumer SATA SSD, running the prototype under WSL2.
\item \textbf{Backbone:} Qwen3.5-27B text model (64 layers, hidden 5120), W4A16 with dummy weights. FP8 weights do not fit the 32\,GB RTX~5090, so both platforms use W4A16.
\item \textbf{N-gram PLE:} applied at layers 2--63 (62 sites), $D{=}698$ (unigram, bigram and trigram widths 374, 220 and 104; four hash heads per order), padded to 704 for the GEMMs, with FP8 table rows.
\item \textbf{Tables:} capacity scales by rows only.
  \begin{itemize}
  \item 1:1 is 27.0B parameters (30.0\,GiB packed);
  \item 1:4 is 108B (122.9\,GiB);
  \item the unigram slot is 5.76B in both.
  \end{itemize}
\item \textbf{Host store:} a C/OpenMP store keeps 4\,KiB pages in a DRAM page cache with CLOCK eviction. It reads misses with O\_DIRECT, using either pread worker threads or io\_uring, gathers rows into pinned staging, and does one H2D copy per step.
\item \textbf{Storage:} the H100 nodes use six Samsung PM9A3 7.68\,TB U.2 drives (PCIe Gen4 x4 each) in Linux md RAID0: 41.4\,GB/s rated sequential read; we measured 23\,GB/s sequential and 2.48M random 4\,KiB IOPS. The Windows PC uses a Samsung 850 EVO SATA SSD: 0.52\,GB/s sequential and 53k random 4\,KiB IOPS measured under WSL2.
\item \textbf{Prefetch:} prompt pages are prefetched when a request is admitted.
\item \textbf{Keys:} the model's own (random-weight) tokens are not used as keys. Instead each request reads a window of the first 60M tokens of the WikiText-103 training set, tokenized with the served model's tokenizer, at a pseudo-random offset derived from its request ID; prefill and decode continue the same window. Windows of different requests overlap only by chance (probability about $10^{-4}$ per pair), and every configuration sees the same windows. Each decode step still waits for the sampled token before resolving its keys.
\item \textbf{Benchmark:} prefill is 8$\times$4096-token prompts. Decode uses a 64-token prompt plus 256 new tokens at B=1/8/32. We report medians of 3 runs.
\end{itemize}

\begin{table}[h]
\centering
\small
\caption{Full serving results (prefill tok/s; decode ms/step). B=32 is reported for the H100 only.}
\label{tab:inference-full}
\begin{tabular}{llrrrr}
\toprule
Platform & Configuration & Prefill & B=1 & B=8 & B=32 \\
\midrule
RTX 5090 + SATA & no PLE & 3782 & 14.46 & 15.55 & -- \\
 & PLE, compute only & 3721 & 15.57 & 16.84 & -- \\
 & 1:1 in CPU memory, serial & 3481 & 19.26 & 20.50 & -- \\
 & 1:4 on SSD, 26\,GB cache, serial & 3166 & 19.67 & 23.13 & -- \\
 & 1:4 on SSD, 26\,GB cache, pipelined & 3286 & 17.09 & 23.77 & -- \\
\midrule
H100 + NVMe RAID0 & no PLE & 11944 & 10.39 & 11.57 & 14.95 \\
 & PLE, compute only & 11676 & 11.61 & 12.79 & 16.25 \\
 & 1:1 in CPU memory, serial & 11439 & 11.81 & 13.18 & 16.75 \\
 & 1:4 in CPU memory, serial & 11467 & 11.81 & 12.55 & 16.91 \\
 & 1:4 on SSD, 26\,GB cache, serial & 11409 & 12.09 & 13.23 & 16.90 \\
 & 1:4 on SSD, 26\,GB cache, pipelined & 11586 & 11.64 & 12.89 & 16.27 \\
\bottomrule
\end{tabular}
\end{table}
In \cref{tab:inference-full}, each platform's rows come from a single session, with PLE at 62 layers and steady-state decode timing. The Windows PC cannot hold the 123\,GiB 1:4 table on disk, so its 108B logical table is folded onto a 48\,GiB file; cache hits and read counts are counted per logical page and are unaffected.
On the Windows PC, WSL2 limits CPU memory to 47\,GB, so the 1:4 table cannot be held in memory there.

\FloatBarrier
\subsection{Nemotron~3 Super on 8$\times$H100}
\begin{itemize}
\item \textbf{Model:} Nemotron~3 Super 120B-A12B, FP8, 88 blocks (Mamba-2, attention and MoE with 512 experts, top-22), $H{=}4096$; dummy weights with uniform-random expert routing; 8-way tensor parallelism on one node.
\item \textbf{N-gram PLE:} 86 sites (blocks 2--87), $D{=}1092$ (27\% of $H$: the read-out width is scaled up in proportion to this model's wider hidden state), shared-hash packed tables: 1:1 is 12.8B parameters (13\,GiB), 1:4 is 51B (53\,GiB), on node-local NVMe RAID0.
\item \textbf{Host store:} one per node. Tensor-parallel rank 0 runs the DRAM cache and io\_uring reads and writes the rows to shared pinned memory, from which every rank copies them; the cache is not replicated per GPU.
\item \textbf{Checks:} with the pipelined lookup, the rows used on every rank matched the host reference on all 234 probed steps, and all eight ranks saw identical rows on every step.
\end{itemize}

\begin{table}[h]
\centering
\small
\caption{Nemotron~3 Super serving results on 8$\times$H100 (prefill tok/s; steady-state decode ms/step).}
\label{tab:inference-super-full}
\begin{tabular}{lrrrrr}
\toprule
Configuration & Prefill & B=1 & B=8 & B=32 & B=128 \\
\midrule
\multicolumn{6}{l}{\emph{First run: every GPU copies all rows from the host}} \\
No PLE & 55157 & 5.93 & 7.11 & 10.43 & 15.35 \\
PLE, compute only & 46643 & 7.73 & 8.93 & 12.47 & 17.50 \\
1:1 in CPU memory, serial & 36802 & 7.90 & 9.21 & 12.99 & 19.03 \\
1:4 in CPU memory, serial & 37182 & 7.92 & 9.21 & 13.00 & 19.05 \\
1:4 in CPU memory, pipelined & 38331 & 7.77 & 8.99 & 12.62 & 18.05 \\
1:4 on SSD, 12\,GB cache, serial & 34949 & 8.00 & 9.46 & 13.48 & 20.51 \\
1:4 on SSD, 12\,GB cache, pipelined & 36532 & 7.77 & 9.03 & 12.93 & 18.85 \\
\midrule
\multicolumn{6}{l}{\emph{Second run: rows split across GPUs, NVLink all-gather}} \\
No PLE & 55102 & 5.86 & 7.11 & 10.43 & 15.37 \\
PLE, compute only & 46570 & -- & -- & -- & -- \\
1:4 in CPU memory, pipelined & 45007 & 7.65 & 8.99 & 12.63 & 18.03 \\
1:4 on SSD, 12\,GB cache, pipelined & 42885 & 7.66 & 9.02 & 12.87 & 19.06 \\
\midrule
\multicolumn{6}{l}{\emph{Third run, one node (main-text table): adds lookups without read-outs (I/O only)}} \\
No PLE & 55212 & 5.92 & 7.10 & 10.42 & 15.32 \\
PLE, compute only & 46523 & 7.75 & 8.94 & 12.52 & 17.45 \\
1:4 in CPU memory, I/O only & 52429 & 5.88 & 7.16 & 10.62 & 15.88 \\
1:4 on SSD, 12\,GB cache, I/O only & 48081 & 5.88 & 7.21 & 10.82 & 16.66 \\
1:4 in CPU memory, pipelined & 44725 & 7.76 & 8.99 & 12.61 & 17.98 \\
1:4 on SSD, 12\,GB cache, pipelined & 41922 & 7.77 & 9.04 & 12.81 & 18.78 \\
\bottomrule
\end{tabular}
\end{table}
\Cref{tab:inference-super-full} gives all three runs. In the first run every GPU copied all rows from the host, about 92\,KB per token, which cost about 20\% of prefill throughput on top of the 15\% for the read-outs themselves. In the second run each GPU copies one eighth of the rows and the GPUs exchange them over NVLink, and prompt-only steps resolve their rows without waiting for the GPU.
\Cref{tab:super-ssd} gives the SSD traffic in the second run, with the 1:4 table on SSD behind the 12\,GB cache (96.4\% of page lookups hit the cache during prefill).

\begin{table}[h]
\centering
\small
\caption{SSD traffic for Nemotron~3 Super with the 1:4 table on SSD behind a 12\,GB DRAM cache (8$\times$H100).}
\label{tab:super-ssd}
\begin{tabular}{lrrrr}
\toprule
 & SSD reads/token & MB/s & IOPS & \% of rated 41\,GB/s \\
\midrule
prefill (incl.\ admission prefetch) & 7.1 & 1251 & 305k & 3.0 \\
decode B=1 & 9.3 & 6.2 & 1.5k & 0.02 \\
decode B=8 & 7.4 & 33 & 8.0k & 0.08 \\
decode B=32 & 6.3 & 79 & 19k & 0.19 \\
decode B=128 & 5.1 & 173 & 42k & 0.42 \\
\bottomrule
\end{tabular}
\end{table}

Records are larger than for the 27B model (86 sites at $D{=}1092$: 25 page lookups per token, against 14), so the traffic per token is higher.

\FloatBarrier
\subsection{I/O Characterization}
\begin{table}[h]
\centering
\small
\caption{1:4 table with a 26\,GB DRAM cache, steady state, from a host-side benchmark replaying the same keys (earlier 64-layer configuration). The serving runs above measure 5.0--5.2 SSD reads per token.}
\label{tab:io-char}
\begin{tabular}{lrrrr}
\toprule
 & lookups/token & SSD reads/token & row hit rate & useful bytes (overfetch) \\
\midrule
prefill, 4096 tok/step & 14 & 4.46 & 67\% & 59\% (1.68$\times$) \\
decode B=1 & 14 & 6.70 & 52\% & 64\% (1.57$\times$) \\
decode B=8 & 14 & 5.33 & 62\% & 63\% (1.60$\times$) \\
decode B=32 & 14 & 5.32 & 62\% & 62\% (1.61$\times$) \\
\bottomrule
\end{tabular}
\end{table}
\begin{itemize}
\item \textbf{Overfetch by slot} (\cref{tab:io-char}).
  \begin{itemize}
  \item Unigram: 1.03$\times$.
  \item Bigram: 1.16$\times$.
  \item Trigram: 2.46$\times$, since two trigram records share a page and only one is needed.
  \end{itemize}
  A per-layer hash layout would read 576 pages for 44.7\,KB of rows per token, about 53$\times$ overfetch.
\item \textbf{SSD bandwidth with a low-end SSD.} On the Windows PC's consumer SATA SSD, with the cache, the SSD reads 65--70\,MB/s during prefill and 1.5, 8.3 and 13.7\,MB/s during decode at B=1, 8 and 32 with the pipelined lookup (1.4, 9.1 and 15.1\,MB/s with the serial lookup), at 5.0--5.5 reads per decoded token.
\end{itemize}

\begin{table}[h]
\centering
\small
\caption{Host-side lookup time per step for the 1:4 table with a 26\,GB cache (hash, cache, SSD and gather), and raw device random 4\,KiB read rates. The SATA drive is the Windows PC's. The Micron drive is in a CPU-only server and the two AWS Nitro instance-store drives in a second GPU server; these two rows replay the lookups outside the model, on the earlier 64-layer table (119\,GiB). The PM9A3 array is the H100 node's (\cref{app:inference-setup}), measured inside vLLM serving like the CPU-memory row; its prefill time$^*$ is with admission prefetch on, so it is not comparable with the replayed rows.}
\label{tab:io-devices}
\resizebox{\linewidth}{!}{
\begin{tabular}{lrrrrrr}
\toprule
 & & & & \multicolumn{3}{c}{Decode (ms/step)} \\
\cmidrule(lr){5-7}
Device & QD1 IOPS & Peak IOPS & Prefill (ms/4096 tok) & B=1 & B=8 & B=32 \\
\midrule
Samsung 850 EVO SATA (WSL) & 2.4k & $\sim$55k & 336 & 0.75 & 2.53 & 5.91 \\
Micron 7450 PRO NVMe, io\_uring & 14.4k & 1.01M & 48.6 & 0.12 & 0.27 & 0.61 \\
2$\times$ AWS Nitro NVMe RAID0 & 14.1k & 1.14M & 45.6 & 0.18 & 0.29 & 0.64 \\
6$\times$ Samsung PM9A3 RAID0 (H100 node), io\_uring & 13.5k & 2.48M & 6.4$^*$ & 0.15 & 0.28 & 0.51 \\
1:4 entirely in CPU memory (H100 node) & -- & -- & 4.1 & 0.05 & 0.16 & 0.17 \\
\bottomrule
\end{tabular}}
\end{table}
With admission prefetch, the prefill lookup moves off the critical path: 6.4\,ms per 4096-token chunk remains on the H100 node.
Enterprise NVMe lookups take 0.1--0.6\,ms (\cref{tab:io-devices}), at most about 4\% of a 10.4--16.9\,ms H100 decode step (0.64\,ms against 16.3\,ms at B=32).

{}

\begin{thebibliography}{111}
\providecommand{\natexlab}[1]{#1}
\providecommand{\url}[1]{\texttt{#1}}
\expandafter\ifx\csname urlstyle\endcsname\relax
  \providecommand{\doi}[1]{doi: #1}\else
  \providecommand{\doi}{doi: \begingroup \urlstyle{rm}\Url}\fi

\bibitem[Abnar et~al.(2025)Abnar, Shah, Busbridge, El-Nouby, Susskind, and
  Thilak]{abnar2025sparsity}
Samira Abnar, Harshay Shah, Dan Busbridge, Alaaeldin El-Nouby, Joshua~M.
  Susskind, and Vimal Thilak.
\newblock {Parameters vs {FLOPs}: Scaling Laws for Optimal Sparsity for
  Mixture-of-Experts Language Models}.
\newblock In \emph{International Conference on Machine Learning (ICML)}, pages
  204--230, 2025.

\bibitem[Amsel et~al.(2026)Amsel, Persson, Musco, and Gower]{amsel2025polar}
Noah Amsel, David Persson, Christopher Musco, and Robert~M. Gower.
\newblock {The Polar Express: Optimal Matrix Sign Methods and Their Application
  to the {M}uon Algorithm}.
\newblock In \emph{International Conference on Learning Representations
  (ICLR)}, 2026.
\newblock arXiv:2505.16932.

\bibitem[Austin et~al.(2021)Austin, Odena, Nye, et~al.]{austin2021mbpp}
Jacob Austin, Augustus Odena, Maxwell Nye, et~al.
\newblock {Program Synthesis with Large Language Models}.
\newblock \emph{arXiv preprint arXiv:2108.07732}, 2021.

\bibitem[Bengio et~al.(2003)Bengio, Ducharme, Vincent, and Jauvin]{bengio2003}
Yoshua Bengio, R{\'e}jean Ducharme, Pascal Vincent, and Christian Jauvin.
\newblock {A Neural Probabilistic Language Model}.
\newblock \emph{Journal of Machine Learning Research}, 3:\penalty0 1137--1155,
  2003.

\bibitem[Berges et~al.(2025)Berges, O{\u{g}}uz, Haziza, Yih, Zettlemoyer, and
  Ghosh]{berges2025memory}
Vincent-Pierre Berges, Barlas O{\u{g}}uz, Daniel Haziza, Wen-tau Yih, Luke
  Zettlemoyer, and Gargi Ghosh.
\newblock {Memory Layers at Scale}.
\newblock In \emph{International Conference on Machine Learning (ICML)}, 2025.

\bibitem[Bojanowski et~al.(2017)Bojanowski, Grave, Joulin, and
  Mikolov]{bojanowski2017fasttext}
Piotr Bojanowski, Edouard Grave, Armand Joulin, and Tomas Mikolov.
\newblock {Enriching Word Vectors with Subword Information}.
\newblock \emph{Transactions of the Association for Computational Linguistics},
  5:\penalty0 135--146, 2017.

\bibitem[Borgeaud et~al.(2022)Borgeaud, Mensch, Hoffmann,
  et~al.]{borgeaud2022retro}
Sebastian Borgeaud, Arthur Mensch, Jordan Hoffmann, et~al.
\newblock {Improving Language Models by Retrieving from Trillions of Tokens}.
\newblock In \emph{International Conference on Machine Learning (ICML)}, 2022.

\bibitem[Brants et~al.(2007)Brants, Popat, Xu, Och, and Dean]{brants2007}
Thorsten Brants, Ashok~C. Popat, Peng Xu, Franz~J. Och, and Jeffrey Dean.
\newblock {Large Language Models in Machine Translation}.
\newblock In \emph{Proceedings of EMNLP-CoNLL}, pages 858--867, 2007.

\bibitem[Cai et~al.(2026)Cai, Wei, Wang, Wu, Song, Li, and
  Li]{cai2026engramedit}
Hongru Cai, Ran Wei, Wenjie Wang, Chengfa Wu, Ning Song, Yongqi Li, and Wenjie
  Li.
\newblock {{EngramEdit}: Decoupled Knowledge Updates in {LLMs} through
  Conditional Memory}.
\newblock \emph{arXiv preprint arXiv:2610.10533}, 2026.

\bibitem[Chen et~al.(2021)Chen, Tworek, Jun, et~al.]{chen2021codex}
Mark Chen, Jerry Tworek, Heewoo Jun, et~al.
\newblock {Evaluating Large Language Models Trained on Code}.
\newblock \emph{arXiv preprint arXiv:2107.03374}, 2021.

\bibitem[Chen and Goodman(1999)]{chen1999smoothing}
Stanley~F. Chen and Joshua Goodman.
\newblock {An Empirical Study of Smoothing Techniques for Language Modeling}.
\newblock \emph{Computer Speech \& Language}, 13\penalty0 (4):\penalty0
  359--393, 1999.

\bibitem[Chen et~al.(2026{\natexlab{a}})Chen, Li, Xie, Yu, Zhu, Wang, and
  Cheng]{chen2026gaterq}
Tianqi Chen, Xunchao Li, Linchuan Xie, Guanghua Yu, Jianchen Zhu, Peisong Wang,
  and Jian Cheng.
\newblock {Let the Gate Decide: Per-Lookup Precision for Quantized Conditional
  Memory in {LLMs}}.
\newblock \emph{arXiv preprint arXiv:2610.35985}, 2026{\natexlab{a}}.

\bibitem[Chen et~al.(2023)Chen, Liang, Huang, et~al.]{chen2023lion}
Xiangning Chen, Chen Liang, Da~Huang, et~al.
\newblock {Symbolic Discovery of Optimization Algorithms}.
\newblock In \emph{Advances in Neural Information Processing Systems
  (NeurIPS)}, 2023.

\bibitem[Chen et~al.(2026{\natexlab{b}})Chen, Xie, Gao, et~al.]{chen2026xgram}
Yilong Chen, Yanxi Xie, Zitian Gao, et~al.
\newblock {Beyond N-gram: Data-Aware {X-GRAM} Extraction for Efficient
  Embedding Parameter Scaling}.
\newblock \emph{arXiv preprint arXiv:2604.21724}, 2026{\natexlab{b}}.

\bibitem[Cheng et~al.(2026{\natexlab{a}})Cheng, Guan, Wei, Sun, Li, Du, Xiong,
  Yuan, Lu, and Gong]{cheng2026grafting}
Runxi Cheng, Yuchen Guan, Yongxian Wei, Qianpu Sun, Qixiu Li, Sinan Du, Feng
  Xiong, Chun Yuan, Yan Lu, and Yeyun Gong.
\newblock {Memory Grafting: Scaling Language Model Pre-training via Offline
  Conditional Memory}.
\newblock In \emph{Advances in Neural Information Processing Systems},
  2026{\natexlab{a}}.
\newblock arXiv:2605.20948.

\bibitem[Cheng et~al.(2026{\natexlab{b}})Cheng, Tian, Zeng,
  et~al.]{cheng2026engram}
Xin Cheng, Rui Tian, Wangding Zeng, et~al.
\newblock {Conditional Memory via Scalable Lookup: A New Axis of Sparsity for
  Large Language Models}.
\newblock \emph{arXiv preprint arXiv:2601.07372}, 2026{\natexlab{b}}.

\bibitem[Chung and Du(2026)]{chung2026lowbit}
Stephen Chung and Wenyu Du.
\newblock {Low-Bit N-Gram Embeddings for Language Models}.
\newblock \emph{arXiv preprint arXiv:2610.31646}, 2026.

\bibitem[Clark et~al.(2022)Clark, Garrette, Turc, and Wieting]{clark2022canine}
Jonathan~H. Clark, Dan Garrette, Iulia Turc, and John Wieting.
\newblock {{CANINE}: Pre-training an Efficient Tokenization-Free Encoder for
  Language Representation}.
\newblock \emph{Transactions of the Association for Computational Linguistics},
  10:\penalty0 73--91, 2022.

\bibitem[Clark et~al.(2018)Clark, Cowhey, Etzioni, Khot, Sabharwal, Schoenick,
  and Tafjord]{clark2018arc}
Peter Clark, Isaac Cowhey, Oren Etzioni, Tushar Khot, Ashish Sabharwal, Carissa
  Schoenick, and Oyvind Tafjord.
\newblock {Think you have Solved Question Answering? Try {ARC}, the {AI2}
  Reasoning Challenge}.
\newblock \emph{arXiv preprint arXiv:1803.05457}, 2018.

\bibitem[Cobbe et~al.(2021)Cobbe, Kosaraju, Bavarian, et~al.]{cobbe2021gsm8k}
Karl Cobbe, Vineet Kosaraju, Mohammad Bavarian, et~al.
\newblock {Training Verifiers to Solve Math Word Problems}.
\newblock \emph{arXiv preprint arXiv:2110.14168}, 2021.

\bibitem[Coleman et~al.(2023)Coleman, Kang, Fahrbach, Wang, Hong, Chi, and
  Cheng]{coleman2023unified}
Benjamin Coleman, Wang-Cheng Kang, Matthew Fahrbach, Ruoxi Wang, Lichan Hong,
  Ed~Chi, and Derek Cheng.
\newblock {Unified Embedding: Battle-Tested Feature Representations for
  Web-Scale {ML} Systems}.
\newblock In \emph{Advances in Neural Information Processing Systems}, 2023.

\bibitem[Constant et~al.(2017)Constant, Eryi{\u{g}}it, Monti, van~der Plas,
  Ramisch, Rosner, and Todirascu]{constant2017mwe}
Mathieu Constant, G{\"u}l{\c{s}}en Eryi{\u{g}}it, Johanna Monti, Lonneke
  van~der Plas, Carlos Ramisch, Michael Rosner, and Amalia Todirascu.
\newblock {Multiword Expression Processing: A Survey}.
\newblock \emph{Computational Linguistics}, 43\penalty0 (4):\penalty0 837--892,
  2017.

\bibitem[Dai et~al.(2022)Dai, Dong, Hao, Sui, Chang, and Wei]{dai2022knowledge}
Damai Dai, Li~Dong, Yaru Hao, Zhifang Sui, Baobao Chang, and Furu Wei.
\newblock {Knowledge Neurons in Pretrained Transformers}.
\newblock In \emph{Proceedings of ACL}, pages 8493--8502, 2022.

\bibitem[Dai et~al.(2024)Dai, Deng, Zhao, et~al.]{dai2024deepseekmoe}
Damai Dai, Chengqi Deng, Chenggang Zhao, et~al.
\newblock {{DeepSeekMoE}: Towards Ultimate Expert Specialization in
  Mixture-of-Experts Language Models}.
\newblock In \emph{Proceedings of the Annual Meeting of the Association for
  Computational Linguistics (ACL)}, pages 1280--1297, 2024.

\bibitem[Dao and Gu(2024)]{dao2024mamba2}
Tri Dao and Albert Gu.
\newblock {Transformers are {SSM}s: Generalized Models and Efficient Algorithms
  Through Structured State Space Duality}.
\newblock In \emph{International Conference on Machine Learning (ICML)}, 2024.

\bibitem[{DeepSeek-AI}(2024)]{deepseek2024v3}
{DeepSeek-AI}.
\newblock {{DeepSeek-V3} Technical Report}.
\newblock \emph{arXiv preprint arXiv:2412.19437}, 2024.

\bibitem[{DeepSeek-AI}(2026)]{deepseek2026v41flash}
{DeepSeek-AI}.
\newblock {{DeepSeek-V4.1-Flash}: Pushing the Limits of {KV} Cache
  Compression}.
\newblock \emph{arXiv preprint arXiv:2609.19969}, 2026.

\bibitem[Desai et~al.(2022)Desai, Chou, and Shrivastava]{desai2022robe}
Aditya Desai, Li~Chou, and Anshumali Shrivastava.
\newblock {Random Offset Block Embedding ({ROBE}) for Compressed Embedding
  Tables in Deep Learning Recommendation Systems}.
\newblock In \emph{Proceedings of Machine Learning and Systems (MLSys)}, 2022.

\bibitem[Ding et~al.(2026)Ding, Liu, Kim, Hao, Lee, Ko, and Tang]{ding2026meki}
Ning Ding, Fangcheng Liu, Kyungrae Kim, Linji Hao, Kyeng-Hun Lee, Hyeonmok Ko,
  and Yehui Tang.
\newblock {{MeKi}: Memory-based Expert Knowledge Injection for Efficient {LLM}
  Scaling}.
\newblock \emph{arXiv preprint arXiv:2602.03359}, 2026.

\bibitem[Du et~al.(2022)Du, Huang, Dai, et~al.]{du2022glam}
Nan Du, Yanping Huang, Andrew~M. Dai, et~al.
\newblock {{GLaM}: Efficient Scaling of Language Models with
  Mixture-of-Experts}.
\newblock In \emph{International Conference on Machine Learning (ICML)}, 2022.

\bibitem[Erman and Warren(2000)]{erman2000idiom}
Britt Erman and Beatrice Warren.
\newblock {The Idiom Principle and the Open Choice Principle}.
\newblock \emph{Text -- Interdisciplinary Journal for the Study of Discourse},
  20\penalty0 (1):\penalty0 29--62, 2000.

\bibitem[Fedus et~al.(2022)Fedus, Zoph, and Shazeer]{fedus2022switch}
William Fedus, Barret Zoph, and Noam Shazeer.
\newblock {Switch Transformers: Scaling to Trillion Parameter Models with
  Simple and Efficient Sparsity}.
\newblock \emph{Journal of Machine Learning Research}, 23\penalty0
  (120):\penalty0 1--39, 2022.

\bibitem[Feng et~al.(2023)Feng, Tu, Xia, Huang, and Wang]{feng2023lookup}
Yukun Feng, Ming Tu, Rui Xia, Chuanzeng Huang, and Yuxuan Wang.
\newblock {Memory Augmented Lookup Dictionary Based Language Modeling for
  Automatic Speech Recognition}.
\newblock In \emph{Interspeech}, pages 481--485, 2023.

\bibitem[Fogel et~al.(2026)Fogel, Hofman, Cohen, and
  Vainshtein]{fogel2026badengram}
Ariel Fogel, Omer Hofman, Eilon Cohen, and Roman Vainshtein.
\newblock {{BadEngram}: Backdoor Attack on Gated Memory Components in {LLMs}}.
\newblock \emph{arXiv preprint arXiv:2609.13478}, 2026.

\bibitem[Gao et~al.(2024)Gao, Tow, Abbasi, et~al.]{gao2024lmeval}
Leo Gao, Jonathan Tow, Baber Abbasi, et~al.
\newblock {The Language Model Evaluation Harness}.
\newblock \url{https://zenodo.org/records/12608602}, July 2024.

\bibitem[{Gemma Team}(2026)]{gemma2026gemma4}
{Gemma Team}.
\newblock {Gemma 4 Technical Report}.
\newblock \emph{arXiv preprint arXiv:2607.02770}, 2026.

\bibitem[Geva et~al.(2021)Geva, Schuster, Berant, and Levy]{geva2021ffn}
Mor Geva, Roei Schuster, Jonathan Berant, and Omer Levy.
\newblock {Transformer Feed-Forward Layers Are Key-Value Memories}.
\newblock In \emph{Proceedings of EMNLP}, pages 5484--5495, 2021.

\bibitem[{Google DeepMind}(2025)]{gemma3n}
{Google DeepMind}.
\newblock {Gemma 3n Model Overview}.
\newblock \url{https://gemma.ai/models/gemma-3n/}, 2025.

\bibitem[Guu et~al.(2020)Guu, Lee, Tung, Pasupat, and Chang]{guu2020realm}
Kelvin Guu, Kenton Lee, Zora Tung, Panupong Pasupat, and Ming-Wei Chang.
\newblock {Retrieval Augmented Language Model Pre-Training}.
\newblock In \emph{International Conference on Machine Learning (ICML)}, 2020.

\bibitem[H{\"a}gele et~al.(2024)H{\"a}gele, Bakouch, Kosson, Ben~Allal,
  Von~Werra, and Jaggi]{hagele2024scaling}
Alexander H{\"a}gele, Elie Bakouch, Atli Kosson, Loubna Ben~Allal, Leandro
  Von~Werra, and Martin Jaggi.
\newblock {Scaling Laws and Compute-Optimal Training Beyond Fixed Training
  Durations}.
\newblock In \emph{Advances in Neural Information Processing Systems
  (NeurIPS)}, 2024.

\bibitem[Han et~al.(2026)Han, Jung, Kwak, Lee, and Lee]{han2026twobits}
Donghoon Han, Minseop Jung, Dong~Woo Kwak, SeungJae Lee, and Junhoo Lee.
\newblock {N-Gram Memories at Two Bits: Quantizing Lookup Tables in Large
  Language Models}.
\newblock \emph{arXiv preprint arXiv:2610.21810}, 2026.

\bibitem[He(2024)]{he2024peer}
Xu~Owen He.
\newblock {Mixture of A Million Experts}.
\newblock \emph{arXiv preprint arXiv:2407.04153}, 2024.

\bibitem[Hendrycks et~al.(2021{\natexlab{a}})Hendrycks, Burns, Basart, Zou,
  Mazeika, Song, and Steinhardt]{hendrycks2021mmlu}
Dan Hendrycks, Collin Burns, Steven Basart, Andy Zou, Mantas Mazeika, Dawn
  Song, and Jacob Steinhardt.
\newblock {Measuring Massive Multitask Language Understanding}.
\newblock In \emph{International Conference on Learning Representations
  (ICLR)}, 2021{\natexlab{a}}.

\bibitem[Hendrycks et~al.(2021{\natexlab{b}})Hendrycks, Burns, Kadavath, Arora,
  Basart, Tang, Song, and Steinhardt]{hendrycks2021math}
Dan Hendrycks, Collin Burns, Saurav Kadavath, Akul Arora, Steven Basart, Eric
  Tang, Dawn Song, and Jacob Steinhardt.
\newblock {Measuring Mathematical Problem Solving With the {MATH} Dataset}.
\newblock In \emph{Advances in Neural Information Processing Systems (NeurIPS)
  Datasets and Benchmarks Track}, 2021{\natexlab{b}}.

\bibitem[Hoffmann et~al.(2022)Hoffmann, Borgeaud, Mensch,
  et~al.]{hoffmann2022chinchilla}
Jordan Hoffmann, Sebastian Borgeaud, Arthur Mensch, et~al.
\newblock {An Empirical Analysis of Compute-Optimal Large Language Model
  Training}.
\newblock In \emph{Advances in Neural Information Processing Systems}, 2022.

\bibitem[Hu et~al.(2024)Hu, Tu, Han, et~al.]{hu2024minicpm}
Shengding Hu, Yuge Tu, Xu~Han, et~al.
\newblock {{MiniCPM}: Unveiling the Potential of Small Language Models with
  Scalable Training Strategies}.
\newblock \emph{arXiv preprint arXiv:2404.06395}, 2024.

\bibitem[Huang et~al.(2025{\natexlab{a}})Huang, Zhu, Wu, Zeng, Wang, Min, and
  Zhou]{huang2025overtokenized}
Hongzhi Huang, Defa Zhu, Banggu Wu, Yutao Zeng, Ya~Wang, Qiyang Min, and Xun
  Zhou.
\newblock {Over-Tokenized Transformer: Vocabulary is Generally Worth Scaling}.
\newblock In \emph{International Conference on Machine Learning (ICML)},
  2025{\natexlab{a}}.

\bibitem[Huang et~al.(2021)Huang, Sainath, Peyser, Kumar, Rybach, and
  Strohman]{huang2021lookup}
W.~Ronny Huang, Tara~N. Sainath, Cal Peyser, Shankar Kumar, David Rybach, and
  Trevor Strohman.
\newblock {Lookup-Table Recurrent Language Models for Long Tail Speech
  Recognition}.
\newblock In \emph{Interspeech}, pages 2002--2006, 2021.

\bibitem[Huang et~al.(2025{\natexlab{b}})Huang, Min, Huang, Zhu, Zeng, Guo, and
  Zhou]{huang2024ultramem}
Zihao Huang, Qiyang Min, Hongzhi Huang, Defa Zhu, Yutao Zeng, Ran Guo, and Xun
  Zhou.
\newblock {Ultra-Sparse Memory Network}.
\newblock In \emph{International Conference on Learning Representations
  (ICLR)}, 2025{\natexlab{b}}.
\newblock arXiv:2411.12364.

\bibitem[Huang et~al.(2026)Huang, Bao, Min, et~al.]{huang2025ultramemv2}
Zihao Huang, Yu~Bao, Qiyang Min, et~al.
\newblock {{UltraMemV2}: Memory Networks Scaling to 120B Parameters with
  Superior Long-Context Learning}.
\newblock In \emph{International Conference on Learning Representations
  (ICLR)}, 2026.
\newblock arXiv:2508.18756.

\bibitem[Jaiswal et~al.(2026)Jaiswal, Hannah, Kim, Hoang, Farajtabar, and
  Cho]{jaiswal2026tide}
Ajay Jaiswal, Lauren Hannah, Han-Byul Kim, Duc Hoang, Mehrdad Farajtabar, and
  Minsik Cho.
\newblock {{TIDE}: Every Layer Knows the Token Beneath the Context}.
\newblock \emph{arXiv preprint arXiv:2605.06216}, 2026.

\bibitem[Jie et~al.(2025)Jie, Tang, Han, Li, Tang, Deng, and Wang]{jie2025mole}
Shibo Jie, Yehui Tang, Kai Han, Yitong Li, Duyu Tang, Zhi-Hong Deng, and Yunhe
  Wang.
\newblock {Mixture of Lookup Experts}.
\newblock In \emph{International Conference on Machine Learning (ICML)}, pages
  27929--27940, 2025.

\bibitem[Jordan et~al.(2024)Jordan, Jin, Boza, You, Cesista, Newhouse, and
  Bernstein]{jordan2024muon}
Keller Jordan, Yuchen Jin, Vlado Boza, Jiacheng You, Franz Cesista, Laker
  Newhouse, and Jeremy Bernstein.
\newblock {Muon: An optimizer for hidden layers in neural networks}.
\newblock https://kellerjordan.github.io/posts/muon/, 2024.

\bibitem[Kang(2026)]{kang2026memoryattention}
Jiale Kang.
\newblock {Memory Attention}.
\newblock \emph{arXiv preprint arXiv:2609.28399}, 2026.

\bibitem[Kang et~al.(2021)Kang, Cheng, Yao, Yi, Chen, Hong, and
  Chi]{kang2021dhe}
Wang-Cheng Kang, Derek~Zhiyuan Cheng, Tiansheng Yao, Xinyang Yi, Ting Chen,
  Lichan Hong, and Ed~H. Chi.
\newblock {Learning to Embed Categorical Features without Embedding Tables for
  Recommendation}.
\newblock In \emph{ACM SIGKDD International Conference on Knowledge Discovery
  \& Data Mining}, 2021.

\bibitem[Kaplan et~al.(2020)Kaplan, McCandlish, Henighan, Brown, Chess, Child,
  Gray, Radford, Wu, and Amodei]{kaplan2020scaling}
Jared Kaplan, Sam McCandlish, Tom Henighan, Tom~B. Brown, Benjamin Chess, Rewon
  Child, Scott Gray, Alec Radford, Jeffrey Wu, and Dario Amodei.
\newblock {Scaling Laws for Neural Language Models}.
\newblock \emph{arXiv preprint arXiv:2001.08361}, 2020.

\bibitem[Katz(1987)]{katz1987}
Slava~M. Katz.
\newblock {Estimation of Probabilities from Sparse Data for the Language Model
  Component of a Speech Recognizer}.
\newblock \emph{IEEE Transactions on Acoustics, Speech, and Signal Processing},
  35\penalty0 (3):\penalty0 400--401, 1987.

\bibitem[Kneser and Ney(1995)]{kneser1995}
Reinhard Kneser and Hermann Ney.
\newblock {Improved Backing-off for m-gram Language Modeling}.
\newblock In \emph{International Conference on Acoustics, Speech, and Signal
  Processing (ICASSP)}, pages 181--184, 1995.

\bibitem[Lai et~al.(2017)Lai, Xie, Liu, Yang, and Hovy]{lai2017race}
Guokun Lai, Qizhe Xie, Hanxiao Liu, Yiming Yang, and Eduard Hovy.
\newblock {{RACE}: Large-scale {ReAding} Comprehension Dataset From
  Examinations}.
\newblock In \emph{Proceedings of the 2017 Conference on Empirical Methods in
  Natural Language Processing (EMNLP)}, 2017.

\bibitem[Lample et~al.(2019)Lample, Sablayrolles, Ranzato, Denoyer, and
  J{\'e}gou]{lample2019pkm}
Guillaume Lample, Alexandre Sablayrolles, Marc'Aurelio Ranzato, Ludovic
  Denoyer, and Herv{\'e} J{\'e}gou.
\newblock {Large Memory Layers with Product Keys}.
\newblock In \emph{Advances in Neural Information Processing Systems}, 2019.

\bibitem[Lepikhin et~al.(2021)Lepikhin, Lee, Xu, Chen, Firat, Huang, Krikun,
  Shazeer, and Chen]{lepikhin2021gshard}
Dmitry Lepikhin, HyoukJoong Lee, Yuanzhong Xu, Dehao Chen, Orhan Firat, Yanping
  Huang, Maxim Krikun, Noam Shazeer, and Zhifeng Chen.
\newblock {{GShard}: Scaling Giant Models with Conditional Computation and
  Automatic Sharding}.
\newblock In \emph{International Conference on Learning Representations
  (ICLR)}, 2021.

\bibitem[Li et~al.(2026)Li, Sigal, and Liao]{li2026mome}
Muchen Li, Leonid Sigal, and Renjie Liao.
\newblock {Mixture-of-Memory Embeddings for Context-Aware Sparse Lookup}.
\newblock In \emph{Advances in Neural Information Processing Systems}, 2026.
\newblock arXiv:2609.15126.

\bibitem[Li(2026)]{li2026move}
Yangyan Li.
\newblock {{MoVE}: Mixture of Value Embeddings -- A New Axis for Scaling
  Parametric Memory in Autoregressive Models}.
\newblock \emph{arXiv preprint arXiv:2601.22887}, 2026.

\bibitem[Lightman et~al.(2024)Lightman, Kosaraju, Burda, Edwards, Baker, Lee,
  Leike, Schulman, Sutskever, and Cobbe]{lightman2024verify}
Hunter Lightman, Vineet Kosaraju, Yura Burda, Harri Edwards, Bowen Baker, Teddy
  Lee, Jan Leike, John Schulman, Ilya Sutskever, and Karl Cobbe.
\newblock {Let's Verify Step by Step}.
\newblock In \emph{International Conference on Learning Representations
  (ICLR)}, 2024.

\bibitem[Lin(2026)]{lin2026hottier}
Tao Lin.
\newblock {A Collision-Free Hot-Tier Extension for {Engram}-Style Conditional
  Memory: A Controlled Study of Training Dynamics}.
\newblock \emph{arXiv preprint arXiv:2601.16531}, 2026.

\bibitem[Liu et~al.(2025{\natexlab{a}})Liu, Hayase, Hofmann, Oh, Smith, and
  Choi]{liu2025superbpe}
Alisa Liu, Jonathan Hayase, Valentin Hofmann, Sewoong Oh, Noah~A. Smith, and
  Yejin Choi.
\newblock {{SuperBPE}: Space Travel for Language Models}.
\newblock In \emph{Conference on Language Modeling (COLM)}, 2025{\natexlab{a}}.

\bibitem[Liu et~al.(2026{\natexlab{a}})Liu, Zhang, Wang,
  et~al.]{liu2026longcat}
Hong Liu, Jiaqi Zhang, Chao Wang, et~al.
\newblock {Scaling Embeddings Outperforms Scaling Experts in Language Models}.
\newblock \emph{arXiv preprint arXiv:2601.21204}, 2026{\natexlab{a}}.

\bibitem[Liu et~al.(2024)Liu, Min, Zettlemoyer, Choi, and
  Hajishirzi]{liu2024infinigram}
Jiacheng Liu, Sewon Min, Luke Zettlemoyer, Yejin Choi, and Hannaneh Hajishirzi.
\newblock {Infini-gram: Scaling Unbounded n-gram Language Models to a Trillion
  Tokens}.
\newblock In \emph{Conference on Language Modeling (COLM)}, 2024.

\bibitem[Liu et~al.(2026{\natexlab{b}})Liu, Luo, Zhao, Sun, Shang, Cui, Eldar,
  and Shen]{liu2026optic}
Jiacheng Liu, Yaxin Luo, Xiaohan Zhao, Peng Sun, Xinyi Shang, Jiacheng Cui,
  Yonina~C. Eldar, and Zhiqiang Shen.
\newblock {Extreme Compression of Per-Layer Embeddings via Cross-Layer Latent
  Vector Quantization}.
\newblock \emph{arXiv preprint arXiv:2610.31309}, 2026{\natexlab{b}}.

\bibitem[Liu et~al.(2023)Liu, Xia, Wang, and Zhang]{liu2023evalplus}
Jiawei Liu, Chunqiu~Steven Xia, Yuyao Wang, and Lingming Zhang.
\newblock {Is Your Code Generated by {ChatGPT} Really Correct? Rigorous
  Evaluation of Large Language Models for Code Generation}.
\newblock In \emph{Advances in Neural Information Processing Systems
  (NeurIPS)}, 2023.

\bibitem[Liu et~al.(2025{\natexlab{b}})Liu, Su, Yao, et~al.]{liu2025muon}
Jingyuan Liu, Jianlin Su, Xingcheng Yao, et~al.
\newblock {Muon is Scalable for {LLM} Training}.
\newblock \emph{arXiv preprint arXiv:2502.16982}, 2025{\natexlab{b}}.

\bibitem[Ludziejewski et~al.(2024)Ludziejewski, Krajewski, Adamczewski,
  et~al.]{krajewski2024finegrained}
Jan Ludziejewski, Jakub Krajewski, Kamil Adamczewski, et~al.
\newblock {Scaling Laws for Fine-Grained Mixture of Experts}.
\newblock In \emph{International Conference on Machine Learning (ICML)}, pages
  33270--33288, 2024.

\bibitem[Ma et~al.(2026{\natexlab{a}})Ma, Ma, Su, et~al.]{ma2026cxl}
Ruiyang Ma, Teng Ma, Zhiyuan Su, et~al.
\newblock {Pooling {Engram} Conditional Memory in Large Language Models using
  {CXL}}.
\newblock In \emph{Workshop on Machine Learning and Systems (EuroMLSys)},
  2026{\natexlab{a}}.
\newblock arXiv:2603.10087.

\bibitem[Ma et~al.(2026{\natexlab{b}})Ma, Huang, Jiang, and
  Shao]{ma2026tfengram}
Yutang Ma, Kecheng Huang, Xikun Jiang, and Zili Shao.
\newblock {{TF-Engram}: A Train-Free {Engram} with {SSD}-Backed Memory for
  Large Language Models}.
\newblock \emph{arXiv preprint arXiv:2607.07388}, 2026{\natexlab{b}}.

\bibitem[Magnusson et~al.(2026)Magnusson, Smith, and Koh]{magnusson2026count}
Ian Magnusson, Noah~A. Smith, and Pang~Wei Koh.
\newblock {The {COUNT}: Counting N-grams Unlocks Scaling on Host Memory and
  Training-Free Adaptation}.
\newblock \emph{arXiv preprint arXiv:2610.20456}, 2026.

\bibitem[{Meituan LongCat Team}(2026)]{longcat2026v2}
{Meituan LongCat Team}.
\newblock {{LongCat-2.0}}.
\newblock Model card and blog,
  \url{https://huggingface.co/meituan-longcat/LongCat-2.0}, 2026.

\bibitem[Meng et~al.(2022)Meng, Bau, Andonian, and Belinkov]{meng2022rome}
Kevin Meng, David Bau, Alex Andonian, and Yonatan Belinkov.
\newblock {Locating and Editing Factual Associations in {GPT}}.
\newblock In \emph{Advances in Neural Information Processing Systems}, 2022.

\bibitem[Meng et~al.(2023)Meng, Sharma, Andonian, Belinkov, and
  Bau]{meng2023memit}
Kevin Meng, Arnab~Sen Sharma, Alex~J. Andonian, Yonatan Belinkov, and David
  Bau.
\newblock {Mass-Editing Memory in a Transformer}.
\newblock In \emph{International Conference on Learning Representations
  (ICLR)}, 2023.

\bibitem[Mikolov et~al.(2013)Mikolov, Sutskever, Chen, Corrado, and
  Dean]{mikolov2013word2vec}
Tomas Mikolov, Ilya Sutskever, Kai Chen, Greg Corrado, and Jeffrey Dean.
\newblock {Distributed Representations of Words and Phrases and their
  Compositionality}.
\newblock In \emph{Advances in Neural Information Processing Systems}, 2013.

\bibitem[Nguyen(2024)]{nguyen2024ngram}
Timothy Nguyen.
\newblock {Understanding Transformers via N-Gram Statistics}.
\newblock In \emph{Advances in Neural Information Processing Systems}, 2024.

\bibitem[Pagnoni et~al.(2025)Pagnoni, Pasunuru, Rodriguez,
  et~al.]{pagnoni2025blt}
Artidoro Pagnoni, Ramakanth Pasunuru, Pedro Rodriguez, et~al.
\newblock {Byte Latent Transformer: Patches Scale Better Than Tokens}.
\newblock In \emph{Proceedings of the Annual Meeting of the Association for
  Computational Linguistics (ACL)}, 2025.

\bibitem[Piantadosi(2014)]{piantadosi2014zipf}
Steven~T. Piantadosi.
\newblock {Zipf's Word Frequency Law in Natural Language: A Critical Review and
  Future Directions}.
\newblock \emph{Psychonomic Bulletin \& Review}, 21\penalty0 (5):\penalty0
  1112--1130, 2014.

\bibitem[Qiu et~al.(2026)Qiu, Wang, Li, et~al.]{qwen2026qwen38next}
Zihan Qiu, Zekun Wang, Xiao Li, et~al.
\newblock {On the Design of {Qwen3.8-Next} Architecture: Evaluation,
  Efficiency, and Training Stability}.
\newblock \emph{arXiv preprint arXiv:2608.30320}, 2026.

\bibitem[Roy et~al.(2022)Roy, Anil, Lai, et~al.]{roy2022ngrammer}
Aurko Roy, Rohan Anil, Guangda Lai, et~al.
\newblock {{N-Grammer}: Augmenting Transformers with Latent n-grams}.
\newblock \emph{arXiv preprint arXiv:2207.06366}, 2022.

\bibitem[{RWKV Team}(2025)]{rwkv2025deepembed}
{RWKV Team}.
\newblock {{RWKV} Architecture History: {RWKV-V8} {DeepEmbed}}.
\newblock \url{https://wiki.rwkv.com/basic/architecture.html}, 2025.

\bibitem[Sadhukhan et~al.(2026{\natexlab{a}})Sadhukhan, Cao, Dong, Zhao,
  Purpura-Pontoniere, Tian, Liu, and Chen]{sadhukhan2026stem}
Ranajoy Sadhukhan, Sheng Cao, Harry Dong, Changsheng Zhao, Attiano
  Purpura-Pontoniere, Yuandong Tian, Zechun Liu, and Beidi Chen.
\newblock {STEM: Scaling Transformers with Embedding Modules}.
\newblock In \emph{International Conference on Learning Representations
  (ICLR)}, 2026{\natexlab{a}}.
\newblock arXiv:2601.10639.

\bibitem[Sadhukhan et~al.(2026{\natexlab{b}})Sadhukhan, Hong, Cao,
  et~al.]{sadhukhan2026staple}
Ranajoy Sadhukhan, Euijin Hong, Sheng Cao, et~al.
\newblock {{STAPLE}: Static Sparse Upcycling of Pretrained Checkpoints via
  Embedding Modules}.
\newblock \emph{arXiv preprint arXiv:2610.12599}, 2026{\natexlab{b}}.

\bibitem[Sakaguchi et~al.(2020)Sakaguchi, Le~Bras, Bhagavatula, and
  Choi]{sakaguchi2020winogrande}
Keisuke Sakaguchi, Ronan Le~Bras, Chandra Bhagavatula, and Yejin Choi.
\newblock {{WinoGrande}: An Adversarial Winograd Schema Challenge at Scale}.
\newblock In \emph{Proceedings of the AAAI Conference on Artificial
  Intelligence}, 2020.

\bibitem[Shan et~al.(2026)Shan, Quilici, Ibarra, Chen, Xie, and
  Patel]{semianalysis2026engram}
Bryan Shan, Cam Quilici, Alec Ibarra, Kimbo Chen, Myron Xie, and Dylan Patel.
\newblock {Engrams Embedding Entendre: Codesign for Efficient {DRAM}/{SSD}
  Offloading}.
\newblock SemiAnalysis newsletter,
  \url{https://newsletter.semianalysis.com/p/engrams-embedding-entendre-codesign},
  September 2026.

\bibitem[Shannon(1948)]{shannon1948}
Claude~E. Shannon.
\newblock {A Mathematical Theory of Communication}.
\newblock \emph{Bell System Technical Journal}, 27\penalty0 (3):\penalty0
  379--423, 1948.

\bibitem[Shazeer et~al.(2017)Shazeer, Mirhoseini, Maziarz, Davis, Le, Hinton,
  and Dean]{shazeer2017moe}
Noam Shazeer, Azalia Mirhoseini, Krzysztof Maziarz, Andy Davis, Quoc Le,
  Geoffrey Hinton, and Jeff Dean.
\newblock {Outrageously Large Neural Networks: The Sparsely-Gated
  Mixture-of-Experts Layer}.
\newblock In \emph{International Conference on Learning Representations
  (ICLR)}, 2017.

\bibitem[Shi et~al.(2020)Shi, Mudigere, Naumov, and Yang]{shi2020compositional}
Hao-Jun~Michael Shi, Dheevatsa Mudigere, Maxim Naumov, and Jiyan Yang.
\newblock {Compositional Embeddings Using Complementary Partitions for
  Memory-Efficient Recommendation Systems}.
\newblock In \emph{ACM SIGKDD International Conference on Knowledge Discovery
  \& Data Mining}, 2020.

\bibitem[Shoeybi et~al.(2019)Shoeybi, Patwary, Puri, LeGresley, Casper, and
  Catanzaro]{shoeybi2019megatron}
Mohammad Shoeybi, Mostofa Patwary, Raul Puri, Patrick LeGresley, Jared Casper,
  and Bryan Catanzaro.
\newblock {Megatron-{LM}: Training Multi-Billion Parameter Language Models
  Using Model Parallelism}.
\newblock \emph{arXiv preprint arXiv:1909.08053}, 2019.

\bibitem[So et~al.(2021)So, Ma{\'n}ke, Liu, Dai, Shazeer, and Le]{so2021primer}
David~R. So, Wojciech Ma{\'n}ke, Hanxiao Liu, Zihang Dai, Noam Shazeer, and
  Quoc~V. Le.
\newblock {Primer: Searching for Efficient Transformers for Language Modeling}.
\newblock In \emph{Advances in Neural Information Processing Systems
  (NeurIPS)}, 2021.

\bibitem[Svenstrup et~al.(2017)Svenstrup, Hansen, and
  Winther]{svenstrup2017hash}
Dan Svenstrup, Jonas~Meinertz Hansen, and Ole Winther.
\newblock {Hash Embeddings for Efficient Word Representations}.
\newblock In \emph{Advances in Neural Information Processing Systems}, 2017.

\bibitem[Takase et~al.(2025{\natexlab{a}})Takase, Kiyono, Kobayashi, and
  Suzuki]{takase2023spike}
Sho Takase, Shun Kiyono, Sosuke Kobayashi, and Jun Suzuki.
\newblock {Spike No More: Stabilizing the Pre-training of Large Language
  Models}.
\newblock In \emph{Conference on Language Modeling (COLM)}, 2025{\natexlab{a}}.
\newblock arXiv:2312.16903.

\bibitem[Takase et~al.(2025{\natexlab{b}})Takase, Ri, Kiyono, and
  Kato]{takase2024vocab}
Sho Takase, Ryokan Ri, Shun Kiyono, and Takuya Kato.
\newblock {Large Vocabulary Size Improves Large Language Models}.
\newblock In \emph{Findings of the Association for Computational Linguistics:
  ACL 2025}, pages 1015--1026, 2025{\natexlab{b}}.
\newblock arXiv:2406.16508.

\bibitem[Tao et~al.(2024)Tao, Liu, Dou, Muennighoff, Wan, Luo, Lin, and
  Wong]{tao2024vocab}
Chaofan Tao, Qian Liu, Longxu Dou, Niklas Muennighoff, Zhongwei Wan, Ping Luo,
  Min Lin, and Ngai Wong.
\newblock {Scaling Laws with Vocabulary: Larger Models Deserve Larger
  Vocabularies}.
\newblock In \emph{Advances in Neural Information Processing Systems}, 2024.

\bibitem[Tseng and De~Sa(2026)]{tseng2026l3}
Albert Tseng and Christopher De~Sa.
\newblock {{L$^3$}: Large Lookup Layers}.
\newblock In \emph{International Conference on Machine Learning (ICML)}, 2026.
\newblock arXiv:2601.21461.

\bibitem[{vLLM Team}(2026)]{vllm2026engram}
{vLLM Team}.
\newblock {Engram: Conditional Memory via N-gram Lookups ({vLLM}
  documentation)}.
\newblock \url{https://docs.vllm.ai/en/latest/features/engram/}, 2026.

\bibitem[Wang et~al.(2024)Wang, Ma, Zhang, et~al.]{wang2024mmlupro}
Yubo Wang, Xueguang Ma, Ge~Zhang, et~al.
\newblock {{MMLU-Pro}: A More Robust and Challenging Multi-Task Language
  Understanding Benchmark}.
\newblock In \emph{Advances in Neural Information Processing Systems (NeurIPS)
  Datasets and Benchmarks Track}, 2024.

\bibitem[Weinberger et~al.(2009)Weinberger, Dasgupta, Langford, Smola, and
  Attenberg]{weinberger2009hashing}
Kilian Weinberger, Anirban Dasgupta, John Langford, Alex Smola, and Josh
  Attenberg.
\newblock {Feature Hashing for Large Scale Multitask Learning}.
\newblock In \emph{International Conference on Machine Learning (ICML)}, pages
  1113--1120, 2009.

\bibitem[Wu(2026)]{wu2026drift}
Hao Wu.
\newblock {Representation Drift in Continual Learning: {LoRA} versus N-gram
  Memory}.
\newblock \emph{arXiv preprint arXiv:2610.14921}, 2026.

\bibitem[Xie et~al.(2026)Xie, Wei, Cao, et~al.]{xie2025mhc}
Zhenda Xie, Yixuan Wei, Huanqi Cao, et~al.
\newblock {{mHC}: Manifold-Constrained Hyper-Connections}.
\newblock In \emph{International Conference on Machine Learning (ICML)}, 2026.
\newblock arXiv:2512.24880.

\bibitem[Yang et~al.(2026{\natexlab{a}})Yang, Zhou, Miao, and
  Wu]{yang2026factorengram}
Bowen Yang, Jingbo Zhou, Qinghong Miao, and Hua Wu.
\newblock {{FactorEngram}: Factorized N-gram Memory with Basis-Level Gating for
  Language Models}.
\newblock \emph{arXiv preprint arXiv:2609.35578}, 2026{\natexlab{a}}.

\bibitem[Yang et~al.(2026{\natexlab{b}})Yang, Wu, Guo, Yao, Qin, Wang, Zhang,
  and Yan]{yang2026jtok}
Yebin Yang, Huaijin Wu, Fu~Guo, Lin Yao, Xiaohan Qin, Jingzhi Wang, Debing
  Zhang, and Junchi Yan.
\newblock {JTok: On Token Embedding as another Axis of Scaling Law via Joint
  Token Self-modulation}.
\newblock \emph{arXiv preprint arXiv:2602.00800}, 2026{\natexlab{b}}.

\bibitem[Yu et~al.(2025)Yu, Cohen, Ghazi, Huang, Kamath, Kumar, Liu, and
  Zhang]{yu2025scone}
Da~Yu, Edith Cohen, Badih Ghazi, Yangsibo Huang, Pritish Kamath, Ravi Kumar,
  Daogao Liu, and Chiyuan Zhang.
\newblock {Scaling Embedding Layers in Language Models}.
\newblock In \emph{Advances in Neural Information Processing Systems}, 2025.
\newblock arXiv:2502.01637.

\bibitem[Zellers et~al.(2019)Zellers, Holtzman, Bisk, Farhadi, and
  Choi]{zellers2019hellaswag}
Rowan Zellers, Ari Holtzman, Yonatan Bisk, Ali Farhadi, and Yejin Choi.
\newblock {{HellaSwag}: Can a Machine Really Finish Your Sentence?}
\newblock In \emph{Proceedings of the 57th Annual Meeting of the Association
  for Computational Linguistics (ACL)}, 2019.

\bibitem[Zhang et~al.(2020)Zhang, Liu, Xie, et~al.]{zhang2020doublehash}
Caojin Zhang, Yicun Liu, Yuanpu Xie, et~al.
\newblock {Model Size Reduction Using Frequency Based Double Hashing for
  Recommender Systems}.
\newblock In \emph{ACM Conference on Recommender Systems (RecSys)}, 2020.

\bibitem[Zhou et~al.(2026)Zhou, Gu, Iacovides, Qiu, Zhao, and
  Mandic]{zhou2026tngram}
Wuyang Zhou, Yuxuan Gu, Giorgos Iacovides, Yuning Qiu, Qibin Zhao, and Danilo
  Mandic.
\newblock {Tensorizing Engram: Sharing Latents Across N-Gram Embeddings is
  Beneficial in {LLMs}}.
\newblock \emph{arXiv preprint arXiv:2606.08347}, 2026.

\bibitem[Zipf(1949)]{zipf1949}
George~Kingsley Zipf.
\newblock \emph{{Human Behavior and the Principle of Least Effort}}.
\newblock Addison-Wesley Press, Cambridge, MA, 1949.

\end{thebibliography}
\end{document}